%% file: main.tex
\documentclass[11pt]{article}

\title{The Dynamics of Tsallis-INF in Stochastic Bandits:\\ Characterizing Logarithmic Regret via a Markov Process Limit}
\date{}

\usepackage[margin=1in]{geometry}
\usepackage{amsmath}
\usepackage{amssymb}
\usepackage{natbib}
\usepackage{graphicx}
\usepackage{url}
\usepackage{xcolor}
\usepackage[algo2e,ruled]{algorithm2e}
\bibpunct{(}{)}{;}{a}{,}{,} %

\newtheorem{theorem}{Theorem}
\newtheorem{lemma}[theorem]{Lemma}
\newtheorem{proposition}[theorem]{Proposition}

\newtheorem{corollary}[theorem]{Corollary}
\newtheorem{definition}[theorem]{Definition}
\newtheorem{conjecture}[theorem]{Conjecture}

\newcommand{\BlackBox}{\rule{1.5ex}{1.5ex}}
\newenvironment{proof}{\par\noindent{\bfseries\upshape Proof\ }}{\hfill\BlackBox\par\bigskip}

\newenvironment{keywords}
{\bgroup\leftskip 20pt\rightskip 20pt\small\noindent{\bfseries Keywords:}\ \ignorespaces}
{\par\egroup\vskip 0.25ex}

\newcommand{\altauthor}[1]{\author{#1}}
\newcommand{\Name}[1]{#1}
\newcommand{\Email}[1]{\\\texttt{#1}}
\newcommand{\addr}{\small} %
\newcommand{\AND}{\and}

\usepackage{times}
\usepackage{bm}
\usepackage{mathtools}
\usepackage{comment}
\usepackage{booktabs} %
\usepackage{tikz} %
\usepackage{hyperref}
\hypersetup{colorlinks,linkcolor=blue,citecolor=blue,urlcolor=magenta}
\defcitealias{meyn1993stability}{MT93} %

\altauthor{%
 \Name{Charles Riou} \Email{}\\
 \addr 
 \AND
 \Name{Junya Honda} \Email{honda@i.kyoto-u.ac.jp}\\
 \addr Kyoto University \& RIKEN%
}

\newenvironment{proofof}[1]{\par\noindent{\bf #1\ }}{\hfill\BlackBox\\[2mm]}

\newenvironment{lemma2}[1]{\par\noindent{\bf #1\ }\it}{\par}
\let\origenumerate\enumerate
\let\endorigenumerate\endenumerate
\renewenvironment{enumerate}{\origenumerate\def\makelabel##1{\hss\llap{\normalfont ##1}}}{\endorigenumerate}

\DeclareMathOperator*{\argmin}{\mathrm{argmin}}

\newcommand{\E}{\mathbb{E}}
\newcommand{\Ex}[1]{\mathbb{E}\left[#1\right]}
\renewcommand{\Pr}{\mathbb{P}}
\newcommand{\Prx}[1]{\mathbb{P}\left[#1\right]}

\newcommand{\id}{\mbox{\normalfont 1}\hspace{-0.63em}\mbox{\normalfont\small 1\,}} %

\newcommand{\dto}{\xrightarrow{\mathrm{d}}} %

\newcommand*{\e}{\mathrm{e}}
\newcommand{\rd}{\mathrm{d}}

\newcommand{\so}{\mathrm{o}}

\newcommand{\pax}[1]{\left(#1\right)}
\newcommand{\sqx}[1]{\left[#1\right]}
\newcommand{\brx}[1]{\left\{#1\right\}}
\newcommand{\abx}[1]{\left|#1\right|}
\newcommand{\normx}[1]{\left\Vert#1\right\Vert}
\newcommand{\linner}{\left\langle}
\newcommand{\rinner}{\right\rangle}
\newcommand{\ceiling}[1]{\left\lceil#1\right\rceil}
\newcommand{\floor}[1]{\left\lfloor#1\right\rfloor}

\newcommand{\bbR}{\mathbb{R}}
\newcommand{\bbN}{\mathbb{N}}

\newcommand{\calB}{\mathcal{B}}
\newcommand{\calF}{\mathcal{F}}
\newcommand{\calM}{\mathcal{M}}

\newcommand{\calP}{\mathcal{P}}
\newcommand{\calN}{\mathcal{N}}
\newcommand{\calX}{\mathcal{X}}

\newcommand{\nn}{\nonumber\\}
\newcommand{\n}{\nonumber}

\newcommand{\hl}{\hat{\ell}}            %
\newcommand{\hloss}{\hat{L}}            %
\newcommand{\gap}{\Delta_2}         %
\newcommand{\dhl}{\Delta\hl}       %
\newcommand{\Regret}[1]{\mathrm{Reg}_{#1}} %

\newcommand{\gen}{\mathcal{A}}          %
\newcommand{\Zinf}{Z_{\infty}}          %

\newcommand{\Wpoly}{W_{\mathrm{poly}}}  %
\newcommand{\Wexp}{W_{\exp}}            %

\begin{document}

\maketitle

\begin{abstract}%
Follow-the-regularized-leader policies such as Tsallis-INF are near-optimal
in both adversarial and stochastic bandits,
but their behavior in stochastic environments is not well understood beyond regret upper bounds.
In this paper we study Tsallis-INF with the importance-weighted estimator for two-armed stochastic bandits.
We show that the difference of the cumulative loss estimates per round
is asymptotically described by a piecewise-deterministic Markov process on the logarithmic time scale,
and converges in distribution to the stationary distribution of this process.
Furthermore, by showing that the behavior before the convergence does not affect the leading term of the regret,
we derive the exact asymptotic form of the regret,
whose leading constant is determined by this stationary distribution.
\end{abstract}


\allowdisplaybreaks[4]

\input{1_introduction.tex}

\input{2_setting.tex}
\input{3_results.tex}

\input{4_limit.tex}

\input{5_3_near_zero_general_c}

\input{5_1_convergence_general_c}

\input{6_regret.tex}

\input{9_multiarm}
\section{Conclusion}\label{sec_conclusion}
In this paper we studied how the importance-weighted estimates in Tsallis-INF behave
in stochastic environments with two arms.
We showed that the difference $X_n$ of the cumulative loss estimates per round
is asymptotically described by a piecewise-deterministic Markov process (PDMP) on the logarithmic time scale,
and that $X_n$ converges in distribution to the stationary distribution of this PDMP.
Furthermore, we obtained the exact asymptotic form of the regret,
whose leading constant is completely determined by the stationary distribution.

An important direction for future work is to extend this analysis to more than two arms,
for which the limit is expected to take the form in Conjecture~\ref{conj_multiarm},
and to other FTRL-based policies,
such as those with different regularizers or learning rates
and those with generalizations of the importance-weighted estimator,
including the reduced-variance estimator \citep{zimmert2021tsallis}.
As long as the approach of this paper is applicable,
the asymptotic performance of such a policy in stochastic environments is determined by
the stationary distribution of the corresponding limit process,
whose dynamics is simply expressed in terms of the loss distributions of the arms.
This viewpoint may lead to the design of policies with better performance in stochastic environments.

\paragraph{Use of AI tools.}
The authors used an AI tool (Claude, Anthropic) for developing the proofs,
for numerical checks of the inequalities,
and for drafting the manuscript.
The outline of the analysis of the limit process was derived by the authors in early 2025.
For the analysis of the discrete-time process $X_n$,
the overall strategy, such as how to decompose the analysis, was considered by the authors around the same time,
while the specific Lyapunov functions and their analysis were proposed by the AI tool.
All the proofs in this paper have been checked by the authors,
who take full responsibility for the content.
The proof of Conjecture~\ref{conj_multiarm} produced by the AI tool has not been verified by the authors,
and the result is therefore stated as a conjecture.

\input{8_appendix.tex}

\end{document}

%% file: 1_introduction.tex
\section{Introduction}\label{sec_intro}
Follow-the-regularized-leader (FTRL) is a framework of online learning algorithms
that achieves strong performance in a wide range of online learning problems.
In multi-armed bandit problems,
FTRL with an appropriate regularizer achieves the best-of-both-worlds (BOBW) guarantee:
it is near-optimal simultaneously in adversarial and stochastic environments
without knowing which type of environment it faces \citep{zimmert2021tsallis}.
On the other hand, in stochastic environments,
the leading constants of the known logarithmic regret bounds of these algorithms are considerably larger than
those of policies designed specifically for stochastic bandits,
such as KL-UCB \citep{cappe2013kullback} and Thompson sampling \citep{kaufmann2012thompson,agrawal2013further},
which attain the asymptotic lower bound of \citet{lai1985asymptotically}.

A major difference of typical FTRL-based policies from those designed for stochastic bandits lies in how the losses are estimated.
Policies for stochastic bandits are based on statistics of the observed losses of each arm,
such as the empirical means and the posterior distributions,
which concentrate around the true means by the law of large numbers.
On the other hand, FTRL-based policies for bandits usually replace the unobserved losses
with importance-weighted estimators or their generalizations.
However, little is known about how the importance-weighted estimates behave in stochastic environments.

\subsection{Contributions}\label{sec_contributions}
In this paper we consider Tsallis-INF \citep{zimmert2021tsallis},
a representative FTRL-type algorithm achieving the BOBW guarantee,
for the case of two arms,
and study the dynamics of the difference of the cumulative loss estimates per round,
$X_n=(\hloss_{n,2}-\hloss_{n,1})/n$,
where $\hloss_{n,i}$ is the importance-weighted estimate of the cumulative loss of arm $i$ up to round $n$.
Our contributions are summarized as follows.
\begin{itemize}
\item We show that $X_n$ does not converge to the true gap $\gap=\mu_2-\mu_1$ of the expected losses,
although $X_n$ is an unbiased estimator of $\gap$.
Instead, the evolution of $X_n$ is asymptotically described by a piecewise-deterministic Markov process (PDMP) $Z_t$
with the correspondence $t=\log n$,
where a PDMP is a continuous-time process that moves deterministically between random jumps
(Theorem~\ref{thm_conv}).
We also show that this PDMP converges to a stationary distribution supported over $(0,\infty)$ (Theorem~\ref{thm_limit}),
and that $X_n$ converges in distribution to this stationary distribution.
This result implies that, for any $\epsilon>0$, $X_n$ visits the interval $(0,\epsilon)$ infinitely often, where
the algorithm can hardly distinguish the better arm.

\item We show that the leading constant of the logarithmic regret is completely determined by the stationary distribution:
the regret is $(\gap/c)\,\E[1/\Zinf^2]\log N+\so(\log N)$,
where $\Zinf$ follows the stationary distribution
and $c$ is the parameter of the learning rate (Theorem~\ref{thm_regret}).
This constant is strictly larger than the value $1/(c\gap)$ that would be obtained if $X_n$ converged to $\gap$.
The result means that,
although the algorithm nearly loses the better arm infinitely often,
neither the discrepancy between $X_n$ and the PDMP
nor the behavior of the PDMP before reaching the stationary distribution
affects the leading constant of the logarithmic regret.
\end{itemize}

The rest of this paper is organized as follows.
Section~\ref{sec_setting} formulates the problem.
Section~\ref{sec_results} explains the intuition behind the results, introduces the limit process and states the main results.
Section~\ref{sec_limit} analyzes the limit process and proves Theorem~\ref{thm_limit}.
Sections~\ref{sec_zero_general} and \ref{sec_convergence_general} prove the results on the process $X_n$,
Theorems~\ref{thm_zero} and \ref{thm_conv}, respectively,
and Section~\ref{sec_regret} proves Theorem~\ref{thm_regret} on the regret.
Section~\ref{sec_multiarm} discusses a conjecture for more than two arms,
and Section~\ref{sec_conclusion} concludes the paper.
Appendix~\ref{append_markov} summarizes the notions and results on probability and stochastic processes used in this paper.

\input{1_1_related}

%% file: 1_1_related.tex
\subsection{Related Work}\label{sec_related}
The regret of Tsallis-INF in stochastic environments has been studied
through finite-time upper bounds \citep{zimmert2021tsallis,masoudian2021improved}.
More recently, \citet{zhan2025last,zhan2026does} analyzed the last iterate and the misidentification probability of Tsallis-INF
by Lyapunov functions of the difference of the cumulative loss estimates,
which is close to the approach of our analysis of the process $X_n$.
In particular, \citet{zhan2025last} showed that the probability of choosing a suboptimal arm at round $n$ is $\Theta(1/n)$.
Both works consider learning rates $\eta_n=\alpha/\sqrt{n}$ with $\alpha<1$,
which corresponds to $c<1/4$ in our notation.
None of these works identifies a limit distribution or the exact leading constant of the regret.

There are several studies that analyze the dynamics of bandit algorithms based on stochastic processes.
When the suboptimality gaps are $\Delta_i=O(1/\sqrt{N})$ for the time horizon $N$,
diffusion limits have been derived for Thompson sampling \citep{kuang2024weak,fan2021diffusion}
and for the reward and regret processes of UCB \citep{kalvit2021closer},
where the unit time of the diffusion corresponds to $N$ rounds.
Unlike these studies, we consider the regime where the gap $\gap$ does not depend on $N$.
Moreover, owing to the importance-weighted estimator, our limit process is driven by jumps rather than by a Brownian motion.
Indeed, the framework of \citet{kuang2024weak} requires the sampling probabilities to be functions of
the numbers of pulls and the sums of the rewards of the arms,
which excludes policies based on importance-weighted estimators.

%% file: 2_setting.tex
\section{Problem Setup}\label{sec_setting}
In this section
we formulate the two-armed stochastic bandit problem and
explain Tsallis-INF, the policy analyzed in this paper.
We then rewrite the policy as a one-dimensional stochastic recursion,
which is the main object of the analysis in the rest of the paper.

\subsection{Stochastic Two-armed Bandit}
We consider the stochastic bandit problem with $K=2$ arms.
At each round $n=1,2,\dots$,
the environment determines a loss vector
$\ell_n=(\ell_{n,1},\ell_{n,2})^\top\in[0,1]^2$ and
the player pulls an arm $I_n\in\{1,2\}$.
The player then observes only the loss $\ell_{n,I_n}$ of the pulled arm.
The loss vectors $\ell_1,\ell_2,\dots$ are i.i.d.~from an unknown but fixed distribution over $[0,1]^2$.
We denote the marginal distribution of $\ell_{n,i}$ by $F_i$ and its expectation by $\mu_i=\E_{\ell\sim F_i}[\ell]$.
Without loss of generality we assume that arm $1$ is the unique optimal arm, that is,
\begin{align}
\mu_1<\mu_2,\qquad \gap:=\mu_2-\mu_1>0,\n
\end{align}
where $\gap$ is called the suboptimality gap.\footnote{The subscript of $\gap$ is redundant for two arms,
but we keep it to avoid confusion with the symbol $\Delta$ for differences,
such as $\dhl_n=\hl_{n,2}-\hl_{n,1}$ for the loss estimates introduced below.}

The performance of the player is evaluated in terms of the pseudo-regret
\begin{align}
\Regret{N}=\Ex{\sum_{n=1}^N(\ell_{n,I_n}-\ell_{n,1})}.\label{def_regret}
\end{align}

\subsection{Tsallis-INF}
We consider Tsallis-INF \citep{zimmert2021tsallis} with the importance-weighted (IW) estimator,
which is given in Algorithm~\ref{alg_tsallis}.
\LinesNumbered
\SetAlgoVlined
\begin{algorithm2e}[t]
\DontPrintSemicolon
\SetKwInput{Parameter}{Parameter}
\Parameter{$c>0$.}
$\hloss_0:=(0,0)^\top$.\;
\For{$n=1,2,\dots$}{
 Compute $p_n=(p_{n,1},p_{n,2})^\top$ by \eqref{def_ftrl} with $\eta_n=2\sqrt{c/n}$.\;
 Pull arm $I_n\in\{1,2\}$ with $\Pr[I_n=i]=p_{n,i}$ and observe $\ell_{n,I_n}$.\;
 Set $\hl_{n,i}:=\ell_{n,i}\id[I_n=i]/p_{n,i}$ for $i=1,2$ and $\hloss_n:=\hloss_{n-1}+\hl_n$.\;
}
\caption{Tsallis-INF with the IW estimator for two arms.}\label{alg_tsallis}
\end{algorithm2e}
This policy is an instance of Follow-The-Regularized-Leader (FTRL)
with the $1/2$-Tsallis entropy as the regularizer.
At each round $n$, it computes the arm-selection probability
\begin{align}
p_n=\argmin_{p\in\calP_2}\left\{\linner p,\hloss_{n-1}\rinner-\frac{4}{\eta_n}\sum_{i=1}^2\sqrt{p_i}\right\},\label{def_ftrl}
\end{align}
where $\calP_2=\{p\in[0,1]^2: p_1+p_2=1\}$ is the probability simplex and
$\hloss_{n}=\sum_{s=1}^{n}\hl_s$ is the cumulative estimated loss.
Here $\hl_n=(\hl_{n,1},\hl_{n,2})^\top$ is the IW estimator of the loss vector $\ell_n$,
which is unbiased in the sense that its conditional expectation given the past history is $\mu_i$.
The learning rate is $\eta_n=2\sqrt{c/n}$ for a parameter $c>0$,
and the case $c=1$ is the one used for the IW estimator in \citet{zimmert2021tsallis},
for which Tsallis-INF achieves both the optimal $O(\sqrt{KN})$ adversarial regret and an $O(\log N)$ stochastic regret.

\subsection{Reduction to a One-dimensional Process}\label{sec_reduction}
For two arms, the behavior of Tsallis-INF is completely described
by the normalized difference of the cumulative estimated losses
\begin{align}
X_n:=\frac{\hloss_{n,2}-\hloss_{n,1}}{n},\qquad X_0:=0,\n
\end{align}
which is a time-inhomogeneous Markov chain on $\bbR$.
To see this, first note that a direct calculation of the optimality condition of \eqref{def_ftrl} shows
that the probability $p_n:=p_{n,2}$ of pulling the suboptimal arm is given by
\begin{align}
p_n=\psi^{-1}\pax{\frac{\sqrt{c}\,(n-1)}{\sqrt{n}}X_{n-1}},\qquad
\psi(p):=\frac{1}{\sqrt{p}}-\frac{1}{\sqrt{1-p}},\label{p_psi}
\end{align}
where $\psi$ is a strictly decreasing bijection from $(0,1)$ to $\bbR$.
Next, by the definition of the IW estimator, $X_n$ follows the recursion
\begin{align}
X_n=\pax{1-\frac{1}{n}}X_{n-1}+
\begin{cases}
\dfrac{\ell_{n,2}}{n\,p_n}, & \mbox{if $I_n=2$},\\[2mm]
-\dfrac{\ell_{n,1}}{n\,(1-p_n)}, & \mbox{if $I_n=1$}.
\end{cases}\label{recursion}
\end{align}
Since $p_n$ is a function of $X_{n-1}$ and $\ell_n$ is independent of the past,
the conditional distribution of $X_n$ given the past depends only on $X_{n-1}$.
Note also that $\E[X_n]=\gap$ for all $n\ge1$ since the IW estimator is unbiased.
Finally, since $\E[\ell_{n,I_n}-\ell_{n,1}]=\gap\,\E[p_n]$, the pseudo-regret \eqref{def_regret} is expressed as
\begin{align}
\Regret{N}=\gap\sum_{n=1}^N\E[p_n].\label{regret_p}
\end{align}
Therefore, the regret is determined by the law of the Markov chain $(X_n)_{n\ge 0}$,
which is the main object of the rest of the paper.

The relation between $X_n$ and the regret can be seen more directly as follows.
Since $\psi(p)=p^{-1/2}(1+\so(1))$ as $p\downarrow 0$, \eqref{p_psi} implies that
$p_n\approx 1/(c\,nX_{n-1}^2)$ when $\sqrt{n}X_{n-1}$ is large.
Thus, the regret is logarithmic if $X_n$ stays away from zero,
and its leading constant is determined by the distribution of $X_n$ for large $n$.

%% file: 3_results.tex
\section{Main Results}\label{sec_results}
In this section we present the main results of this paper.
Before stating them, we explain in Section~\ref{sec_intuition}
how the process $X_n$ behaves for large $n$,
which is qualitatively different from the behavior of the statistics used in most policies for stochastic bandits,
and introduce in Section~\ref{sec_sde} the continuous-time process describing this behavior.

\subsection{Intuition: the Estimated Gap Never Settles Down}\label{sec_intuition}
Most policies designed for stochastic bandits,
such as UCB \citep{auer2002finite}, KL-UCB \citep{cappe2013kullback},
Thompson sampling \citep{kaufmann2012thompson,agrawal2013further}
and IMED \citep{honda2015non},
choose arms based on the empirical means of the observed losses.
Since every arm is pulled infinitely often (the suboptimal arms are pulled about $\log n$ times),
the empirical means converge almost surely to the true means by the law of large numbers.

In Tsallis-INF, the counterpart of the estimated gap is $X_n=(\hloss_{n,2}-\hloss_{n,1})/n$.
This is an unbiased estimator of the gap in the strong sense that $\E[X_n]=\gap$ holds exactly for all $n\ge 1$.
Nevertheless, $X_n$ does \emph{not} converge to $\gap$, nor to any other constant.
To see this, let us look at the two cases of the recursion \eqref{recursion}
using the approximation $p_n\approx 1/(c\,nX_{n-1}^2)$ from Section~\ref{sec_reduction}.
\begin{itemize}
\item When the suboptimal arm is pulled, which happens with probability $p_n\approx 1/(c\,nX_{n-1}^2)$,
$X_n$ jumps upward by $\ell_{n,2}/(n\,p_n)\approx c\,\ell_{n,2}X_{n-1}^2$.
This jump does not vanish as $n\to\infty$,
since the importance weight $1/p_n$ grows linearly in $n$ and cancels the factor $1/n$.
\item Otherwise, $X_n$ decreases by $(X_{n-1}+\ell_{n,1}/(1-p_n))/n\approx(X_{n-1}+\ell_{n,1})/n$.
\end{itemize}
These changes are balanced on the logarithmic time scale $t=\log n$,
on which one round corresponds to the time increment $\log n-\log(n-1)\approx 1/n$.
On this time scale, $X_n$ decreases deterministically at speed $X_n+\mu_1$ on average,
and jumps of size $c\,\ell X_n^2$ with $\ell\sim F_2$ occur at rate $1/(cX_n^2)$.
Both effects are of constant order,
and therefore $X_n$ keeps fluctuating at a constant scale forever.
The average effect of the jumps, $(1/(cX_n^2))\cdot c\,\mu_2X_n^2=\mu_2$,
together with the deterministic decrease gives the mean drift $\gap-X_n$,
which pulls $X_n$ back toward $\gap$ and is consistent with $\E[X_n]=\gap$.
However, the jumps prevent $X_n$ from settling down at $\gap$.
In Section~\ref{sec_main} we formalize this picture by showing that,
on the logarithmic time scale,
$X_n$ is approximated by a continuous-time Markov process
and converges in distribution to its stationary distribution,
which is not a point mass.

This fluctuation is essential for the regret.
Since \eqref{regret_p} and $p_n\approx 1/(c\,nX_{n-1}^2)$ give
\begin{align}
\Regret{N}\approx\frac{\gap}{c}\sum_{n=1}^N\frac{1}{n}\,\E\sqx{\frac{1}{X_{n-1}^2}},\label{regret_heuristic}
\end{align}
the leading constant of the regret is determined by $\E[1/X_n^2]$ for large $n$, not by $1/\E[X_n]^2=1/\gap^2$.
If $X_n$ converged to $\gap$, the regret would be $(1/(c\gap))\log N$ to the first order.
Since the limit distribution is not a point mass,
Jensen's inequality shows that the actual constant is strictly larger than this naive value.

Another important difference is the behavior near zero.
Between the jumps, $X_n$ moves toward $-\mu_1\le 0$,
and what keeps $X_n$ positive is that the jump rate $1/(cX_n^2)$ diverges as $X_n\downarrow 0$.
As a result, $X_n$ returns to every neighborhood of zero again and again,
and the stationary distribution assigns positive probability to every interval $(0,\epsilon)$, $\epsilon>0$
(Theorem~\ref{thm_limit}(iii)).
In other words, Tsallis-INF repeatedly estimates the gap to be arbitrarily close to zero,
and pulls the suboptimal arm much more often than in the typical state $X_n\approx\gap$ while this happens.
Since $1/z^2$ diverges at $z=0$,
the finiteness of the regret constant, the expectation of $1/z^2$ under the stationary distribution, is not obvious
and depends on how small the stationary probability near zero is.
We will see that this probability decays exponentially fast as $z\downarrow 0$,
which is the key to the finiteness of the constant.

\subsection{Limit Process}\label{sec_sde}
In this subsection we introduce the continuous-time process that describes the behavior of $X_n$ for large $n$
on the logarithmic time scale $t=\log n$.
For an initial state $z_0>0$, let $Z=(Z_t)_{t\ge 0}$ be the process on $(0,\infty)$ with the following dynamics,
which is an instance of piecewise-deterministic Markov processes (PDMPs; see Appendix~\ref{append_pdmp}):
\begin{itemize}
\item Between jumps, $Z_t$ follows the ordinary differential equation $\rd Z_t/\rd t=-(Z_t+\mu_1)$,
that is, it decreases deterministically toward $-\mu_1$.
\item When the current state is $z$, a jump occurs at rate (or intensity) $1/(cz^2)$,
that is, with probability $\rd t/(cz^2)+\so(\rd t)$ in a short time interval of length $\rd t$,
and at each jump the state moves from $z$ to $z+c\,\ell z^2$,
where $\ell\sim F_2$ is drawn independently of the past.
\end{itemize}
We call $\ell$ the loss of the jump,\footnote{In the context of PDMPs,
such a random variable attached to each jump is often called a \emph{mark}.}
since it corresponds to the loss $\ell_{n,2}$ of the suboptimal arm when it is pulled.

This process can also be expressed by a stochastic differential equation using the point process of its jumps.
Let $\calN$ be the point process of the jumps of $Z$,
regarded as a random measure on $[0,\infty)\times[0,1]$
that puts a unit mass at $(r,\ell)$ whenever a jump with the loss $\ell$ occurs at time $r$.
Formally, $\calN$ is an integer-valued random measure on $[0,\infty)\times[0,1]$ such that,
for all $t,h\ge0$ and every Borel set $A\subset[0,1]$,
\begin{align}
\E\sqx{\calN((t,t+h]\times A)\,\middle|\,\calF_t}
=\E\sqx{\int_t^{t+h}\frac{F_2(A)}{cZ_{r-}^2}\,\rd r\,\middle|\,\calF_t}\qquad\mbox{a.s.},\nonumber
\end{align}
where $(\calF_t)_{t\ge0}$ is the filtration generated by $Z$ and $\calN$.
Then $Z$ satisfies
\begin{align}
Z_t=z_0-\int_0^t(Z_r+\mu_1)\,\rd r+\int_{[0,t]\times[0,1]}c\,\ell Z_{r-}^2\,\calN(\rd r,\rd\ell),
\label{sde}
\end{align}
where $Z_{r-}$ is the state just before time $r$.\footnote{Since the jump rate $1/(cz^2)$ is bounded on every compact subset of $(0,\infty)$,
only finitely many jumps can occur in a bounded time interval while the process stays in such a subset,
and the solution of \eqref{sde} is uniquely determined up to the exit from the subset
by following the flow between the jumps,
as in the construction of solutions of stochastic differential equations with respect to Poisson point processes
in \citet[Section~IV.9]{ikeda1981stochastic}.
That the solution is defined for all times is shown in Corollary~\ref{cor_wellposed}.}

The equation \eqref{sde} shows how $Z$ moves on average.
Given $Z_t$, in a short time interval of length $\rd t$,
the drift term changes $Z$ by $-(Z_t+\mu_1)\,\rd t$,
and a jump occurs with probability $\rd t/(cZ_t^2)$ and has the expected size $c\,\E[\ell]Z_t^2=c\mu_2Z_t^2$.
Therefore, informally,
\begin{align}
\E\sqx{Z_{t+\rd t}-Z_t\,\middle|\,\calF_t}=-(Z_t+\mu_1)\,\rd t+\frac{\rd t}{cZ_t^2}\cdot c\mu_2Z_t^2=(\gap-Z_t)\,\rd t,\label{drift_informal}
\end{align}
which shows that the process is pulled back toward $\gap$ on average.
Since the jump rate diverges as $z\downarrow 0$, the process is kept away from zero.
In Section~\ref{sec_limit} we construct this process explicitly from a Poisson random measure,
which is convenient for the analysis,
and show that it is well defined for all times,
that is, it reaches neither $0$ nor $\infty$ in finite time.

Each term of \eqref{sde} corresponds to one of the two cases of the recursion \eqref{recursion}.
Consider the rounds $n\in(\e^t,\e^{t+\rd t}]$, which correspond to the time interval $(t,t+\rd t]$
and consist of about $n\,\rd t$ rounds.
\begin{itemize}
\item In most of these rounds the optimal arm is pulled, and $X_n$ decreases by about $(X_{n-1}+\ell_{n,1})/n$.
By the law of large numbers, the total decrease is about $(X_n+\mu_1)\,\rd t$,
which gives the drift term of \eqref{sde}.
\item The suboptimal arm is pulled with probability $p_n\approx 1/(c\,nX_{n-1}^2)$ in each round,
and hence about $\rd t/(cX_n^2)$ times in this interval.
At each pull, $X_n$ jumps by $\ell_{n,2}/(n\,p_n)\approx c\,\ell_{n,2}X_{n-1}^2$,
which gives the jump term of \eqref{sde}.
\end{itemize}
In this way, the time-inhomogeneous Markov chain $X_n$ becomes
a time-homogeneous Markov process on the logarithmic time scale.
Note that the losses of the optimal arm are averaged out by the law of large numbers,
whereas each loss of the suboptimal arm affects the process through the jump size.
Therefore, the limit process depends on the whole distribution $F_2$ but on $F_1$ only through its mean $\mu_1$.
Note also that \eqref{sde} has no Brownian component,
unlike the diffusion approximations often used for the analysis of stochastic processes:
the randomness of the limit comes solely from the rare pulls of the suboptimal arm.

\subsection{Main Theorems}\label{sec_main}
We now present the main results of this paper.
The first result concerns the convergence of the continuous-time process $Z_t$ in Section~\ref{sec_sde} to its limit distribution,
which is also used in the subsequent analysis of the discrete-time process $X_n$.

\begin{theorem}[Limit process]\label{thm_limit}
For $z>0$, let $Z^z=(Z^z_t)_{t\ge 0}$ denote the process $Z$ in Section~\ref{sec_sde} with $z_0=z$.
\begin{enumerate}
\item[(i)] There exists a limit distribution $\pi$ of $Z^z_t$ on $(0,\infty)$ common to all initial states $z>0$.
Moreover, the convergence is exponentially fast in total variation distance in the sense that
there exists $\rho\in(0,1)$ such that, for every $z>0$,
\begin{align}
\normx{\Pr[Z^z_t\in\cdot\,]-\pi}_{\mathrm{TV}}\le C(z)\rho^t,\qquad \forall t\ge 0,\n
\end{align}
where $\normx{\cdot}_{\mathrm{TV}}$ denotes the total variation distance (see Appendix~\ref{append_markov})
and $C(z)<\infty$ is a continuous function of $z\in(0,\infty)$ depending only on the problem parameters.
\item[(ii)] The distribution $\pi$ satisfies $\int_0^\infty z\,\pi(\rd z)=\gap$
and $\int_0^\infty z^{-2}\pi(\rd z)\in(\gap^{-2},\infty)$.
\item[(iii)] The distribution $\pi$ is fully supported over $(0,\infty)$, that is, $\pi((a,b))>0$ for all $a,b$ with $0<a<b$.
\end{enumerate}
\end{theorem}

The above theorem shows that the stationary process visits $(0,\epsilon)$ infinitely often for any $\epsilon>0$.
For this reason, it is difficult to separate the regret coming from discrepancy between $X_n$ and the stationary distribution (corresponding to a regret component sometimes called the ``pre-convergence term'') from the regret incurred while $X_n\approx 0$ as a behavior of the stationary distribution (called the ``post-convergence term'').
The following theorem investigates the behavior of $X_n$ at the scale of $1/\sqrt{n}$, which can be used for separation of the above two terms as well as the convergence analysis of $X_n$ itself.
\begin{theorem}[Behavior near zero]\label{thm_zero}
Tsallis-INF with any learning rate parameter $c>0$ satisfies the following:
\begin{enumerate}
\item[(i)] (Escape from the neighborhood of zero)
\begin{align}
\sum_{n=1}^\infty\Pr\sqx{X_n<\frac{2}{\sqrt{cn}}}<\infty.\n
\end{align}
\item[(ii)] (Negative moments on average)
There exists $r>2$ such that
\begin{align}
\limsup_{N\to\infty}\frac{1}{\log N}\sum_{n=1}^N\frac{1}{n}\,
\E\sqx{X_n^{-r}\,\id\sqx{X_n\ge\frac{2}{\sqrt{cn}}}}<\infty.\n
\end{align}
\end{enumerate}
\end{theorem}
By using the above theorem we can analyze the singular behavior of the process when $X_n\lesssim 1/\sqrt{n}$.
This leads to the following theorem, which shows the convergence of the discrete-time process $X_n$ to the continuous-time process $Z_t$ under the correspondence $t=\log n$, as well as the convergence of $X_n$ to the stationary distribution.
\begin{theorem}[Convergence to the limit process]\label{thm_conv}
Tsallis-INF with any $c>0$ satisfies the following:
\begin{enumerate}
\item[(i)] (Convergence on the logarithmic time scale)
For any bounded Lipschitz function $f$, $0<a<b$ and $S>0$,
\begin{align}
\lim_{m\to\infty}\sup_{x\in[a,b]}\sup_{n:\,0\le\log(n/m)\le S}
\abx{\E\sqx{f(X_n)\,|\,X_m=x}-\E\sqx{f(Z^x_{\log(n/m)})}}=0,\label{conv_semigroup}
\end{align}
where $\E[\,\cdot\,|\,X_m=x]$ denotes the expectation for the process $(X_n)_{n\ge m}$ started from $X_m=x$ at round $m$.
\item[(ii)] (Convergence in distribution)
Let $\Zinf$ be a random variable following the limit distribution $\pi$ in Theorem~\ref{thm_limit}.
Then $X_n\dto\Zinf$ as $n\to\infty$.
\end{enumerate}
\end{theorem}
Here the inner supremum in \eqref{conv_semigroup} might look a bit complicated,
but it simply expresses, on the logarithmic time scale $t=\log(n/m)$,
the uniformity over a bounded time horizon (here $[0,S]$),
which is standard in the formulation of the convergence of a discrete-time process to a continuous-time one
\citep[see, e.g.,][Theorems~17.25 and 17.28]{kallenberg2021foundations}.

By Theorems~\ref{thm_limit}--\ref{thm_conv}, we can show the following theorem, which states that the logarithmic term of the regret of Tsallis-INF is completely determined by the stationary distribution.
\begin{theorem}[Asymptotic form of the regret]\label{thm_regret}
The regret of Tsallis-INF with any $c>0$ satisfies
\begin{align}
\Regret{N}=\frac{\gap}{c}\,\E\sqx{\frac{1}{\Zinf^2}}\log N+\so(\log N).\n
\end{align}
In particular, $\lim_{N\to\infty}\Regret{N}/\log N=(\gap/c)\,\E[\Zinf^{-2}]>1/(c\gap)$.
\end{theorem}
This theorem is natural in the sense that its right-hand side has the same form as the approximation in \eqref{regret_heuristic} with $X_{n-1}$ replaced by $\Zinf$.

%% file: 4_limit.tex
\section{Limit Process}\label{sec_limit}
In this section we prove Theorem~\ref{thm_limit}.
We first rewrite \eqref{sde} with a Poisson random measure, which is the form used in the analysis.

\subsection{Construction of the Limit Process}\label{sec_construction}
The random measure $\calN$ in \eqref{sde} depends on $Z$ itself,
since jumps occur at the state-dependent rate $1/(cZ_{r-}^2)$.
For the analysis, it is convenient to generate the jumps from a source of randomness that does not depend on $Z$.
For this purpose we introduce an auxiliary variable $v\ge 0$ and use the following standard thinning construction.
Let $\calM$ be a Poisson random measure on $[0,\infty)\times[0,\infty)\times[0,1]$
with intensity measure $\rd t\,\rd v\,F_2(\rd\ell)$
(that is, the product of the Lebesgue measures on $[0,\infty)^2$ and $F_2$ on $[0,1]$; Definition~\ref{def_prm}),
and consider the stochastic differential equation with jumps
\begin{align}
Z_t=z_0-\int_0^t(Z_r+\mu_1)\,\rd r
+\int_{[0,t]\times[0,\infty)\times[0,1]}c\,\ell Z_{r-}^2\,\id\sqx{v\le\frac{1}{cZ_{r-}^2}}\calM(\rd r,\rd v,\rd\ell).
\label{sde_prm}
\end{align}
Each point $(r,v,\ell)$ of $\calM$ is a candidate of a jump at time $r$ with the loss $\ell$,
and it is accepted if $v\le 1/(cZ_{r-}^2)$, that is, if it lies below the current jump rate.
Throughout the paper, we always call this event a ``jump'' even if $\ell=0$,
in which case the state does not change.
Given $Z_{r-}=z$, the probability that an accepted point lies in $\rd r\times[0,1/(cz^2)]\times\rd\ell$ is $F_2(\rd\ell)\,\rd r/(cz^2)$,
which is the dynamics described in Section~\ref{sec_sde}.
In other words, \eqref{sde} holds with
\begin{align}
\calN(\rd r,\rd\ell)=\int_{v\in[0,\infty)}\id\sqx{v\le\frac{1}{cZ_{r-}^2}}\calM(\rd r,\rd v,\rd\ell).\label{N_from_M}
\end{align}
This representation has two advantages.
First, since $\calM$ does not depend on $Z$, the solution can be constructed jump by jump from a given $\calM$,
and the processes from different initial states can be driven by the same $\calM$.
Second, the intensity measure of $\calM$ is deterministic,
which makes the integrals with respect to $\calM$ easy to handle.
In the rest of the paper, $Z^z$ denotes the solution of \eqref{sde_prm} with $z_0=z$.

\subsection{Well-posedness of the Process}\label{sec_wellposed}
The existence and uniqueness of the solution of \eqref{sde_prm} for all times is slightly nontrivial,
since the coefficients of \eqref{sde_prm} are not bounded on $(0,\infty)$.
In particular, given $Z_{t-}$, the expected number of jumps in \eqref{sde_prm} in an infinitesimal time interval $\rd t$ is\footnote{This is an informal argument to explain the jump rate
and is not used in the proofs.}
\begin{align}
\lefteqn{\E\sqx{\int_{(v,\ell)\in[0,\infty)\times[0,1]}\id\sqx{v\le\frac{1}{cZ_{t-}^2}}\calM(\rd t,\rd v,\rd\ell)\,\middle|\,Z_{t-}}}\nn
&=\pax{\int_{[0,\infty)\times[0,1]}\id\sqx{v\le\frac{1}{cZ_{t-}^2}}\rd v\,F_2(\rd\ell)}\rd t
\qquad\pax{\mbox{by the intensity measure $\rd t\,\rd v\,F_2(\rd\ell)$ of $\calM$}}\nn
&=\frac{1}{cZ_{t-}^2}\,\rd t,\label{wp_rate}
\end{align}
and the jump rate $1/(cZ_{t-}^2)$ goes to infinity when $Z_{t-}$ approaches zero.
We therefore need to show that the process is not explosive,
that is, that it reaches neither $0$ nor $\infty$ in finite time.

For this purpose, it is standard to start from the notion of the stopped process.
For $m\in\bbN$, let $O_m:=(1/m,m)$.
We follow the solution of \eqref{sde_prm} only until it exits from $O_m$,
and let $T_m:=\inf\{t\ge 0: Z_t\notin O_m\}$ be this exit time and $Z^m_t:=Z_{t\wedge T_m}$ be the stopped process.
For $0<s\le T_m$, we have $Z_{s-}\ge 1/m$,
and hence a point $(s,v,\ell)$ of $\calM$ causes a jump in \eqref{sde_prm} only if $v\le 1/(cZ_{s-}^2)\le m^2/c$.
Thus, all jumps in $[0,t\wedge T_m]$ come from the points of $\calM$ in $[0,t]\times[0,m^2/c]\times[0,1]$,
the number of which follows the Poisson distribution with mean $tm^2/c$ and is finite almost surely.
Then $(Z_s)_{s\in[0,t\wedge T_m]}$ is uniquely determined
by following the drift $-(Z_s+\mu_1)$ with these finitely many jumps,
as in the construction of solutions of stochastic differential equations with jumps in \citet[Section~IV.9]{ikeda1981stochastic},
and thus the stopped process $Z^m$ is well-defined.

We next consider the generator of the stopped process.
In the convergence analysis of Markov processes,
it is common to describe the dynamics of a process by its generator (Definition~\ref{def_gen}),
but the existence and form of the generator of $Z_t$ are highly nontrivial in our setting
because of the singular behavior of $Z_t$ near zero, where the jump rate $1/(cz^2)$ diverges.
Instead, we consider the notion of an extended generator (Definition~\ref{def_extgen})
for the process stopped at the exit from $O_m$.
To this end, for a continuously differentiable function $f$ on $(0,\infty)$, define
\begin{align}
\gen f(z):=-(z+\mu_1)f'(z)+\frac{1}{cz^2}\E_{\ell\sim F_2}\sqx{f(z+c\,\ell z^2)-f(z)},\qquad z>0.\label{generator}
\end{align}
Here we regard $\gen$ just as an operator defined by this formula,
and we do not require that $\gen$ is the generator of $Z_t$ in the sense of Definition~\ref{def_gen}.
Intuitively, $\gen$ describes the expected change of $f(Z_t)$ in a short time as
$\E[f(Z_{\rd t})-f(Z_0)\mid Z_0=z]\approx\gen f(z)\,\rd t$,
and \eqref{drift_informal} in Section~\ref{sec_sde} is the special case $f(z)=z$.
The following lemma shows that $\gen$ coincides with the extended generator of $Z^m$ on $O_m$.

\begin{lemma}\label{lem_wp_extgen}
Let $m\in\bbN$ and let $f$ be a continuously differentiable function on $(0,\infty)$.
Then, for all $z_0>0$ and $t\ge 0$,
\begin{align}
\E[f(Z^m_t)]=f(z_0)+\E\sqx{\int_0^{t\wedge T_m}\gen f(Z_s)\,\rd s}.\label{wp_dynkin}
\end{align}
Consequently, $f$ is in the domain of the extended generator $\gen_m$ of $Z^m$,
and $\gen_mf$ is equal to $\gen f$ on $O_m$ and to $0$ outside $O_m$.
\end{lemma}
\begin{proof}
If $z_0\notin O_m$, then $T_m=0$ and both sides of \eqref{wp_dynkin} are equal to $f(z_0)$.
Let $z_0\in O_m$ in the following.
Since $(Z_s)_{s\in[0,t\wedge T_m]}$ has finitely many jumps and follows the drift between them,
\begin{align}
f(Z^m_t)
&=f(z_0)-\int_0^{t\wedge T_m}(Z_s+\mu_1)f'(Z_s)\,\rd s
+\int_{[0,t]\times[0,\infty)\times[0,1]}h(s,v,\ell)\,\calM(\rd s,\rd v,\rd\ell),\label{wp_ito}
\end{align}
where
\begin{align}
h(s,v,\ell):=\id[s\le t\wedge T_m]\,\id\sqx{v\le\frac{1}{cZ_{s-}^2}}\pax{f(Z_{s-}+c\,\ell Z_{s-}^2)-f(Z_{s-})}.\n
\end{align}
The value $h(s,v,\ell)$ is determined by the points of $\calM$ before time $s$,
and, since $Z_{s-}\in[1/m,m]$ for $0<s\le T_m$,
\begin{align}
|h(s,v,\ell)|\le 2\sup_{y\in[1/m,\,m+cm^2]}|f(y)|\cdot\id[v\le m^2/c],\n
\end{align}
whose integral with respect to $\rd s\,\rd v\,F_2(\rd\ell)$ over $[0,t]\times[0,\infty)\times[0,1]$ is finite.
Hence the expectation of the integral of $h$ with respect to $\calM(\rd s,\rd v,\rd\ell)$
can be replaced with that with respect to its intensity measure $\rd s\,\rd v\,F_2(\rd\ell)$ \citep[Section~II.3]{ikeda1981stochastic}, and
\begin{align}
\lefteqn{\E\sqx{\int_{[0,t]\times[0,\infty)\times[0,1]}h(s,v,\ell)\,\calM(\rd s,\rd v,\rd\ell)}}\nn
&=\E\sqx{\int_{[0,t]\times[0,\infty)\times[0,1]}h(s,v,\ell)\,\rd s\,\rd v\,F_2(\rd\ell)}\nn
&=\E\sqx{\int_0^{t\wedge T_m}\frac{1}{cZ_s^2}\E_{\ell\sim F_2}\sqx{f(Z_s+c\,\ell Z_s^2)-f(Z_s)}\rd s},\label{wp_jump}
\end{align}
where the last equality follows since $Z_{s-}=Z_s$ except for finitely many $s\le t\wedge T_m$.
Taking the expectation of \eqref{wp_ito} and using \eqref{wp_jump} and \eqref{generator}, we obtain \eqref{wp_dynkin}.

Finally, let $g_m(z):=\id[z\in O_m]\,\gen f(z)$,
which is bounded since the closure of $O_m$ is a compact subset of $(0,\infty)$.
Since $Z^m_s=Z_s\in O_m$ for $s<T_m$ and $Z^m_s\notin O_m$ for $s\ge T_m$, \eqref{wp_dynkin} is rewritten as
\begin{align}
\E[f(Z^m_t)]=f(z_0)+\E\sqx{\int_0^tg_m(Z^m_s)\,\rd s},\n
\end{align}
which means that $f$ is in the domain of $\gen_m$ and $\gen_mf=g_m$ in the sense of Definition~\ref{def_extgen}.
\end{proof}

This extended generator satisfies the following property for a function that diverges both at $0$ and at $\infty$.

\begin{lemma}\label{lem_wp_drift}
Let $q>0$ and $V(z):=z^{-q}+z$. Then, for all $z>0$,
\begin{align}
\gen V(z)\le -V(z)+b_q,\label{wp_drift}
\end{align}
where
\begin{align}
b_q:=\gap+\frac{(C_q+1)^{q+1}}{(q+1)^{q+1}\gap^q},\qquad
C_q:=q+\frac{1}{2}q(q+1)c\mu_2.\label{wp_bq}
\end{align}
In particular, $\gen_mV\le -V+b_q$ on $O_m$ for all $m\in\bbN$.
\end{lemma}
This lemma states that $V(Z_t)$ decreases on average while it is large,
that is, the process is pulled back when it comes close to $0$ or $\infty$.
Near zero, this is because the mean increase $\mu_2$ per unit time by the jumps exceeds the decrease $\mu_1$ by the drift.
\begin{proof}
For the second term $z$ of $V$,
\begin{align}
\gen z
&=-(z+\mu_1)+\frac{1}{cz^2}\E_{\ell\sim F_2}\sqx{c\,\ell z^2}\qquad\pax{\mbox{by \eqref{generator}}}\nn
&=\gap-z.\label{wp_gen_z}
\end{align}
For the first term $z^{-q}$, we use the inequality
\begin{align}
(1+x)^{-q}\le 1-qx+\frac{1}{2}q(q+1)x^2,\qquad\forall x\ge 0,\label{wp_taylor}
\end{align}
which follows from the Taylor expansion of $(1+x)^{-q}$. Then
\begin{align}
\gen z^{-q}
&=q(z+\mu_1)z^{-q-1}+\frac{z^{-q}}{cz^2}\E_{\ell\sim F_2}\sqx{(1+c\,\ell z)^{-q}-1}\qquad\pax{\mbox{by \eqref{generator}}}\nn
&\le q(z+\mu_1)z^{-q-1}+\frac{z^{-q}}{cz^2}\E_{\ell\sim F_2}\sqx{-qc\,\ell z+\frac{1}{2}q(q+1)c^2\ell^2z^2}
\qquad\pax{\mbox{by \eqref{wp_taylor}}}\nn
&\le q(z+\mu_1)z^{-q-1}-q\mu_2z^{-q-1}+\frac{1}{2}q(q+1)c\mu_2z^{-q}\qquad\pax{\mbox{by }\ell^2\le\ell}\nn
&=-q\gap z^{-q-1}+C_qz^{-q}.\label{wp_gen_zq}
\end{align}
Therefore,
\begin{align}
\gen V(z)
&\le -q\gap z^{-q-1}+C_qz^{-q}+\gap-z\qquad\pax{\mbox{by \eqref{wp_gen_z} and \eqref{wp_gen_zq}}}\nn
&=-V(z)+\gap+(C_q+1)z^{-q}-q\gap z^{-q-1}\nn
&\le -V(z)+b_q,\n
\end{align}
where the last inequality follows by maximizing $(C_q+1)z^{-q}-q\gap z^{-q-1}$ over $z>0$,
the maximum of which is attained at $z=(q+1)\gap/(C_q+1)$.
The last claim follows from $\gen_mV=\gen V$ on $O_m$ in Lemma~\ref{lem_wp_extgen}.
\end{proof}

By the above property we see that the process is non-explosive, which is formalized as follows and proved at the end of this subsection.
\begin{proposition}\label{prop_wellposed}
Let $z_0>0$. Then, for all $m\in\bbN$ with $z_0\in O_m$,
\begin{align}
\Pr[T_m\le t]\le\frac{z_0^{-1}+z_0+b_1t}{m},\qquad\forall t\ge 0,\label{wp_exit}
\end{align}
where $b_1<\infty$ is the constant in \eqref{wp_bq} with $q=1$.
In particular, $T_m\to\infty$ a.s.\ as $m\to\infty$.
\end{proposition}

From the non-explosiveness, the well-posedness of the process in \eqref{sde_prm} is immediate.

\begin{corollary}\label{cor_wellposed}
For every $z_0>0$, almost surely, there exists a unique right process $(Z_t)_{t\ge 0}$
that takes values in $(0,\infty)$ and satisfies \eqref{sde_prm} for all $t\ge 0$.
\end{corollary}
\begin{proof}
As discussed above, for each $m\in\bbN$ with $z_0\in O_m$,
the solution of \eqref{sde_prm} is uniquely determined by $\calM$ up to its exit time $T_m$ from $O_m$.
Since $O_m\subset O_{m+1}$, the solutions for $m$ and $m+1$ coincide up to $T_m$.
By Proposition~\ref{prop_wellposed}, $T_m\to\infty$ a.s.,
and hence these solutions together define a solution for all $t\ge 0$, which takes values in $(0,\infty)$.
Conversely, any solution coincides with this one up to $T_m$ for each $m$, and hence for all $t\ge 0$.
This solution is a piecewise-deterministic Markov process (Section~\ref{sec_sde}) without explosion,
which is known to be a right process (\citealp[p.~386]{davis1984piecewise}; see also \citealp[p.~539]{meyn1993stability}).
\end{proof}

Based on this result, from the next subsection on, we write $Z=(Z_t)_{t\ge 0}$ for this solution.
Proposition~\ref{prop_wellposed} also shows that $Z$ stays in a sufficiently large compact interval with high probability,
uniformly over the initial states in a compact interval.

\begin{corollary}\label{cor_z_exit}
For $0<a<b$, $S>0$ and $0<a'<b'$, let
\begin{align}
p^{\mathrm{exit}}_Z(a',b'):=\sup_{x\in[a,b]}\Pr[\exists t\le S: Z^x_t\notin[a',b']].\label{p_exit}
\end{align}
Then $p^{\mathrm{exit}}_Z(a',b')\to 0$ as $a'\downarrow 0$ and $b'\uparrow\infty$.
\end{corollary}
\begin{proof}
Let $m\in\bbN$ satisfy $[a,b]\subset O_m$. Then, for all $a'\le 1/m$ and $b'\ge m$,
\begin{align}
p^{\mathrm{exit}}_Z(a',b')
&\le\sup_{x\in[a,b]}\Pr[\exists t\le S: Z^x_t\notin O_m]\qquad\pax{\mbox{by $O_m\subset[a',b']$}}\nn
&\le\sup_{x\in[a,b]}\frac{x^{-1}+x+b_1S}{m}\qquad\pax{\mbox{by Proposition~\ref{prop_wellposed}}}\nn
&\le\frac{a^{-1}+b+b_1S}{m}.\n
\end{align}
Since $m$ can be taken arbitrarily large, we obtain the claim.
\end{proof}

\begin{proofof}{Proof of Proposition~\ref{prop_wellposed}}
Fix $m\in\bbN$ with $z_0\in O_m$ and let $V(z):=z^{-1}+z$.
Between the jumps, $Z$ is continuous and decreasing, and the jumps $c\,\ell Z_{r-}^2$ are non-negative.
Hence the process leaves $O_m$ either by reaching $1/m$ continuously or by jumping to $[m,\infty)$, so that
\begin{align}
V(Z_{T_m})\ge m\qquad\mbox{if }T_m<\infty.\label{wp_exit_state}
\end{align}
Therefore,
\begin{align}
m\Pr[T_m\le t]
&\le\E\sqx{V(Z_{T_m})\id[T_m\le t]}\qquad\pax{\mbox{by \eqref{wp_exit_state}}}\nn
&\le\E[V(Z^m_t)]\qquad\pax{\mbox{by }V\ge 0\mbox{ and }Z^m_t=Z_{T_m}\mbox{ if }T_m\le t}\nn
&=V(z_0)+\E\sqx{\int_0^{t\wedge T_m}\gen V(Z_s)\,\rd s}\qquad\pax{\mbox{by \eqref{wp_dynkin} of Lemma~\ref{lem_wp_extgen}}}\nn
&\le V(z_0)+b_1t\qquad\pax{\mbox{by Lemma~\ref{lem_wp_drift} with $q=1$ and }V\ge 0},\n
\end{align}
which is \eqref{wp_exit}.

Since $T_m$ is non-decreasing in $m$, the limit $T_\infty:=\lim_{m\to\infty}T_m$ exists and, for every $t\ge 0$,
\begin{align}
\Pr[T_\infty\le t]
&\le\lim_{m\to\infty}\Pr[T_m\le t]\nn
&=0\qquad\pax{\mbox{by \eqref{wp_exit}}}.\n
\end{align}
Hence $T_\infty=\infty$ a.s.
\end{proofof}

\subsection{Proof of Theorem~\ref{thm_limit}}\label{sec_proof_limit}
\begin{lemma2}{Theorem~\ref{thm_limit} (restated)}
For $z>0$, let $Z^z=(Z^z_t)_{t\ge 0}$ denote the process $Z$ in Section~\ref{sec_sde} with $z_0=z$.
\begin{enumerate}
\item[(i)] There exists a limit distribution $\pi$ of $Z^z_t$ on $(0,\infty)$ common to all initial states $z>0$.
Moreover, the convergence is exponentially fast in total variation distance in the sense that
there exists $\rho\in(0,1)$ such that, for every $z>0$,
\begin{align}
\normx{\Pr[Z^z_t\in\cdot\,]-\pi}_{\mathrm{TV}}\le C(z)\rho^t,\qquad \forall t\ge 0,\n
\end{align}
where $C(z)<\infty$ depends only on $z$ and the problem parameters.
\item[(ii)] The distribution $\pi$ satisfies $\int_0^\infty z\,\pi(\rd z)=\gap$
and $\int_0^\infty z^{-2}\pi(\rd z)\in(\gap^{-2},\infty)$.
\end{enumerate}
\end{lemma2}

We prove this theorem mainly based on the following Foster--Lyapunov criterion
for continuous-time Markov processes by \citet{meyn1993stability}.
Here, a Markov process is considered on a locally compact and separable metric space $\calX$.
The notions of petite sets, skeleton chains and the extended generator
are explained in Appendix~\ref{append_markov}.

\begin{definition}[Norm-like function; {\citealp[p.~522]{meyn1993stability}}]
A norm-like function is a function $V:\calX\to[0,\infty)$ such that the level set $\{x: V(x)\le B\}$ has a compact closure for every $B>0$.
\end{definition}

\begin{proposition}[{\citealp[Theorem~6.1]{meyn1993stability}}]\label{prop_fl}
Let $\Phi=(\Phi_t)_{t\ge 0}$ be a right process on $\calX$ with Markov kernels $(P^t)_{t\ge 0}$.
Suppose that the following two conditions hold.
\begin{enumerate}
\item[(a)] All compact subsets of $\calX$ are petite for some skeleton chain $(\Phi_{m\delta})_{m\in\bbN}$, $\delta>0$.
\item[(b)] There exist an increasing sequence $(O_m)_{m\in\bbN}$ of open sets with compact closures such that $\bigcup_mO_m=\calX$,
a norm-like function $V:\calX\to[0,\infty)$ and constants $a>0$ and $b<\infty$ such that,
for every $m\in\bbN$, $V$ is in the domain of the extended generator $\gen_m$ of the process stopped at the exit from $O_m$, and
\begin{align}
\gen_mV(x)\le -aV(x)+b,\qquad \forall x\in O_m.\n
\end{align}
\end{enumerate}
Then $\Phi$ has a stationary distribution $\pi$,
and there exist $\rho<1$ and $C<\infty$ such that
\begin{align}
\normx{P^t(x,\cdot)-\pi}_{V+1}\le C\,(V(x)+1)\,\rho^t,\qquad \forall t\ge 0,\ x\in\calX,\n
\end{align}
where $\normx{\mu}_f:=\sup_{g:\,|g|\le f}\abx{\int g\,\rd\mu}$ denotes the $f$-norm of a signed measure $\mu$ for a function $f\ge 1$.
\end{proposition}

The following lemma shows that the considered process indeed satisfies the conditions for this proposition.

\begin{lemma}\label{lem_fl_conditions}
Let $\calX=(0,\infty)$, $O_m=(1/m,m)$ for $m\in\bbN$, and $V(z)=z^{-q}+z$ for arbitrary $q>0$.
Then $Z$ satisfies conditions (a) and (b) of Proposition~\ref{prop_fl} with $a=1$ and some constant $b<\infty$.
\end{lemma}

\begin{proof}
By the construction of $Z$ from $\calM$ in \eqref{sde_prm}, the process $Z$ is a piecewise-deterministic Markov process (Definition~\ref{def_pdmp})
with the vector field $\beta$, the jump rate $\lambda$ and the jump kernel $Q$ given by
\begin{align}
\beta(z):=-(z+\mu_1),\qquad
\lambda(z):=\frac{1}{cz^2},\qquad
Q(z,\cdot):=\mbox{the distribution of $z+c\,\ell z^2$ for $\ell\sim F_2$}.\label{pdmp_param}
\end{align}
The flow of $\beta$ starting from $x$ is given explicitly by
\begin{align}
\gamma_s(x)=-\mu_1+(x+\mu_1)\e^{-s},\label{flow}
\end{align}
which reaches $0$ at time
\begin{align}
s_{\to0}(x):=\log\frac{x+\mu_1}{\mu_1}\qquad(s_{\to0}(x):=\infty\mbox{ if }\mu_1=0).\label{r0}
\end{align}
Indeed, starting from $x$, the number of points of $\calM$ in $\{(r,v,\ell): r\le s,\ v\le\lambda(\gamma_r(x))\}$
follows the Poisson distribution with mean
\begin{align}
\Lambda_s(x):=\int_0^s\lambda(\gamma_r(x))\rd r,\qquad s<s_{\to0}(x),\label{Lambda}
\end{align}
and the losses of these points are independent and follow $F_2$.
For $i\in\bbN$, let $\tau_i$ be the $i$-th jump time of $Z$ (with $\tau_0:=0$),
and, with a slight abuse of notation, let $\ell_i$ be the loss corresponding to this jump,
so that $Z_{\tau_i}=Z_{\tau_i-}+c\,\ell_iZ_{\tau_i-}^2$.
Thus, by Definition~\ref{def_pdmp}, the first jump time $\tau_1$ satisfies
\begin{align}
\Pr_x[\tau_1>s]=\e^{-\Lambda_s(x)},\qquad \forall s<s_{\to0}(x),\label{first_jump}
\end{align}
the post-jump state is $\gamma_{\tau_1}(x)+c\,\ell_1\gamma_{\tau_1}(x)^2$ with $\ell_1\sim F_2$ independent of $\tau_1$,
and the process restarts from this state independently of the past.
Throughout the proof, we write $P^t(x,\cdot)$ for the distribution of $Z^x_t$.

\paragraph{Condition (b).}
The function $V$ is norm-like since it diverges both as $z\downarrow 0$ and as $z\to\infty$.
For every $m\in\bbN$, $V$ is in the domain of $\gen_m$ by Lemma~\ref{lem_wp_extgen},
and $\gen_mV\le -V+b_q$ on $O_m$ by Lemma~\ref{lem_wp_drift}.
Hence condition (b) holds with $a=1$ and $b=b_q$ in \eqref{wp_bq}.

\paragraph{Condition (a), Step 1: minorization near a fixed point.}
We show that there exist $\bar s>0$, $\epsilon\in(0,1/2)$, $\kappa>0$ and a non-empty open interval $J$ such that,
for $I_{\epsilon}:=[1-\epsilon,1+\epsilon]$,
\begin{align}
P^{\bar s}(x,A)\ge\kappa\,\mathrm{Leb}(A\cap J),\qquad \forall x\in I_{\epsilon},\ A\in\calB(\calX),\label{local_minorization}
\end{align}
where $\mathrm{Leb}$ is the Lebesgue measure.
The idea is to consider the paths of $Z$ with exactly one jump in $[0,\bar s]$ (Figure~\ref{fig_one_jump}).
On such a path, the position at time $\bar s$ is a strictly monotone function of the jump time,
and hence the randomness of the jump time gives $Z_{\bar s}$ a density bounded from below on an interval.
This interval can be taken common to all initial states in $I_{\epsilon}$ and all losses close to a fixed one.
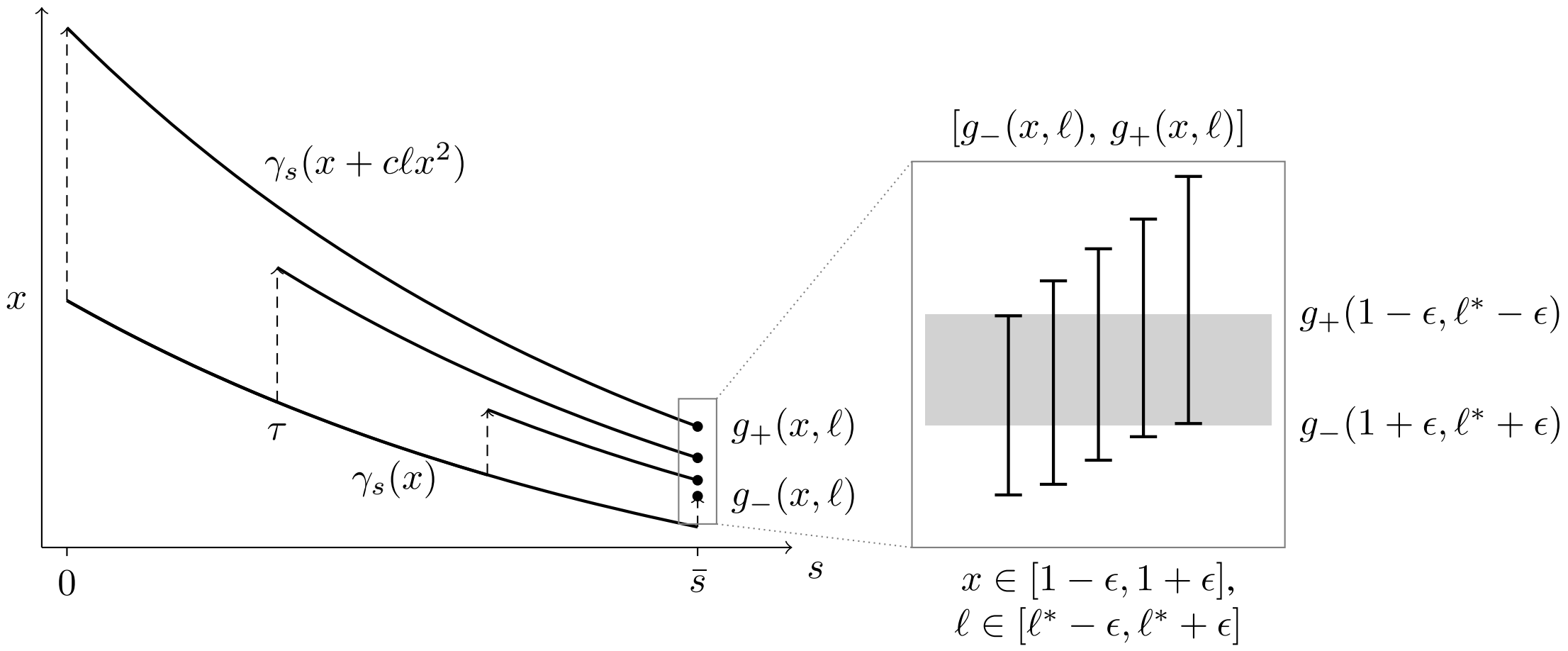
\begin{figure}[t]
\centering
\input{figures/one_jump.tex}
\caption{Left: one-jump paths $s\mapsto z^x_s(\tau,\ell)$ in \eqref{one_jump_path} for a fixed $\ell>0$
and several jump times $\tau\in[0,\bar s]$ including $\tau=0$ and $\tau=\bar s$ (the dashed arrows are the jumps).
Before the jump, each path follows $\gamma_s(x)$.
As $\tau$ moves over $[0,\bar s]$, the final position $g(\tau;x,\ell)$ moves over $[g_-(x,\ell),g_+(x,\ell)]$ in \eqref{def_gpm}.
Right: magnification of the small box on the left,
showing the intervals $[g_-(x,\ell),g_+(x,\ell)]$ for several $x\in[1-\epsilon,1+\epsilon]$ and $\ell\in[\ell^*-\epsilon,\ell^*+\epsilon]\cap[0,1]$.
All of them contain the interval $[g_-(1+\epsilon,\ell^*+\epsilon),g_+(1-\epsilon,\ell^*-\epsilon)]$ (gray band).}
\label{fig_one_jump}
\end{figure}

\emph{Time horizon.}
Let $\bar s:=\min\{1,s_{\to0}(1/2)/2\}$, where recall that $s_{\to0}$ is defined in \eqref{r0}.
Since $\bar s<s_{\to0}(1/2)$, the flow $\gamma$ in \eqref{flow} satisfies $\gamma_s(x)\ge\gamma_{\bar s}(1/2)>0$ for all $x\ge 1/2$ and $s\in[0,\bar s]$.

\emph{One-jump paths.}
For $x\in[1/2,3/2]$, $\ell\in[0,1]$ and\footnote{Here $\tau$ denotes a deterministic time, which is used as a realization of the first jump time $\tau_1$. Elsewhere $\tau$ may denote a stopping time, in which case this is stated explicitly.} $\tau\in[0,\bar s]$, let
\begin{align}
z^x_s(\tau,\ell):=
\begin{cases}
\gamma_s(x), & 0\le s<\tau,\\
\gamma_{s-\tau}\pax{\gamma_\tau(x)+c\,\ell\gamma_\tau(x)^2}, & \tau\le s\le \bar s.
\end{cases}\label{one_jump_path}
\end{align}
This is the path of $Z$ started from $x$ when the first jump occurs at time $\tau$ with corresponding loss $\ell_1=\ell$
and no other jump occurs in $[0,\bar s]$, that is,
$Z^x_s=z^x_s(\tau_1,\ell_1)$ for all $s\in[0,\bar s]$ if $\tau_1\le \bar{s}<\tau_2$.

Since $\gamma_s(x)$ is increasing in $x$ and decreasing in $s$,
\begin{align}
z^x_s(\tau,\ell)
&\ge
\begin{cases}
\gamma_s(x), & 0\le s<\tau,\\
\gamma_{s-\tau}\pax{\gamma_\tau(x)}, & \tau\le s\le \bar s.
\end{cases}\nn
&=
\gamma_s(x)
\nn
&\ge \gamma_{\bar s}(1/2)=:z_{\min}
\end{align}
and
\begin{align}
z^x_s(\tau,\ell)
&\le
\begin{cases}
\gamma_0(x), & 0\le s<\tau,\\
\gamma_0\pax{\gamma_\tau(x)+c\,\ell\gamma_\tau(x)^2}, & \tau\le s\le \bar s
\end{cases}\nn
&\le
\begin{cases}
\gamma_0(x), & 0\le s<\tau,\\
\gamma_0\pax{x+c\,x^2}, & \tau\le s\le \bar s
\end{cases}
\qquad\pax{\mbox{by }\gamma_\tau(x)\le x\mbox{ and }\ell\le 1}\nn
&\le x+c\,x^2\qquad\pax{\mbox{by }\gamma_0(y)=y}\nn
&\le\frac{3}{2}+\frac{9c}{4}=:z_{\max}\qquad\pax{\mbox{by }x\le 3/2}.
\end{align}
Hence
\begin{align}
z_{\min}\le z^x_s(\tau,\ell)\le z_{\max},\qquad\forall x\in[1/2,3/2],\ \ell\in[0,1],\ \tau,s\in[0,\bar s].\label{path_range}
\end{align}

We will discuss the property of the position $z^x_s(\tau,\ell)$ at the terminal time $s=\bar s$ as a function of the jump time $\tau$, which is denoted by
\begin{align}
g(\tau; x,\ell):=z^x_{\bar s}(\tau,\ell)=\gamma_{\bar s-\tau}\pax{\gamma_\tau(x)+c\,\ell\gamma_\tau(x)^2}.\n
\end{align}

\emph{Monotonicity in the jump time.}
Differentiating $g$ in $\tau$ with $\rd\gamma_\tau(x)/\rd\tau=-(\gamma_\tau(x)+\mu_1)$, a direct calculation gives
\begin{align}
g'(\tau;x,\ell)
&=-c\,\ell\gamma_\tau(x)\pax{\gamma_\tau(x)+2\mu_1}\e^{-(\bar s-\tau)}.\label{dG}
\end{align}
Since $\gamma_{\tau}(x)\ge \gamma_{\bar s}(1/2)=z_{\min}$ and $\gamma_{\tau}(x)\le x\le z_{\max}$, there exist $0<\kappa_-<\kappa_+$ such that
\begin{align}
-g'(\tau;x,\ell) \in [\ell \kappa_-,\, \ell \kappa_+], \qquad\forall x\in[1/2,3/2],\ \ell\in[0,1],\ \tau\in[0,\bar s],\label{dg_range}
\end{align}
namely, $\kappa_-:=c\,z_{\min}^2\e^{-\bar s}$ and $\kappa_+:=c\,z_{\max}(z_{\max}+2\mu_1)$.

From the above result,
when $\ell>0$ we see that 
$g(\tau;x,\ell)$ is strictly decreasing in $\tau$ , and the
set of final positions for the jump times in $[0,\bar s]$ is expressed by
\begin{align}
\brx{g(\tau;x,\ell):\tau\in[0,\bar s]}=[g_-(x,\ell),\,g_+(x,\ell)],\label{def_gpm}
\end{align}
for
\begin{align}
g_-(x,\ell):=g(\bar s;x,\ell)=\gamma_{\bar s}(x)+c\,\ell\gamma_{\bar s}(x)^2,\qquad g_+(x,\ell):=g(0;x,\ell)=\gamma_{\bar s}\pax{x+c\,\ell x^2}.\n
\end{align}

In the following we consider 
$L_{\epsilon}^*:=[\ell^*-\epsilon,\ell^*+\epsilon]\cap[0,1]$ for an arbitrary $\ell^*>0$ in the support of $F_2$, which exists from $\mu_2>0$.
Then, by the definition of the support $F_2(L_{\epsilon}^*)>0$ for any $\epsilon>0$.

\emph{Lower bound on the probability.}
On the event
\begin{align}
E:=\brx{\tau_1\in[0,\bar s],\ \ell_1\in L_{\epsilon}^*,\ \tau_2>\bar s},\n
\end{align}
we have $Z_s^x=z^x_s(\tau_1,\ell_1)$ for $s\in[0,\bar s]$, and in particular $Z_{\bar s}^x=g(\tau_1;x,\ell_1)$.
Here,
$\tau_1$ has the density $\lambda(\gamma_\tau(x))\e^{-\Lambda_\tau(x)}$ on $[0,\bar s]$
by \eqref{Lambda} and \eqref{first_jump}.
Then, for any Borel set $A\subset \mathbb{R}$ and $x \in I_{\epsilon}$ we have
\begin{align}
P^{\bar s}(x,A)&\ge\Pr_x[E,\ Z_{\bar s}\in A]\nn
&=\int_{L_{\epsilon}^*}\int_0^{\bar s}\lambda(\gamma_\tau(x))\,\e^{-\Lambda_\tau(x)}\,
\Pr[\tau_2>\bar{s}|\tau_1=\tau,\,\ell_1=\ell]
\,
\id[g(\tau;x,\ell)\in A]\rd\tau
\,\rd F_2(\ell)
\nn
&=\int_{L_{\epsilon}^*}\int_0^{\bar s}\lambda(\gamma_\tau(x))\,\e^{-\Lambda_\tau(x)}\,\e^{-\Lambda_{\bar s-\tau}(z^x_{\tau}(\tau,\ell))}\,
\id[g(\tau;x,\ell)\in A]\rd\tau
\,\rd F_2(\ell)
\quad\mbox{(by \eqref{first_jump})}
\nn
&\ge\int_{L_{\epsilon}^*}\int_0^{\bar s}\lambda(z_{\max})\,\e^{-\bar s\lambda(z_{\min})}\,
\id[g(\tau;x,\ell)\in A]\rd\tau
\,\rd F_2(\ell)
\label{pu_rate}\\
&=
\lambda(z_{\max})\,\e^{-\bar s\lambda(z_{\min})}
\int_{L_{\epsilon}^*}\int_0^{\bar s}
\id[g(\tau;x,\ell)\in A]\rd\tau
\,\rd F_2(\ell)
\nn
&=
\lambda(z_{\max})\,\e^{-\bar s\lambda(z_{\min})}
\int_{L_{\epsilon}^*}\int_{g_-(x,\ell)}^{g_+(x,\ell)}
\frac{\id[z \in A]}{-g'(g^{-1}(z;x,\ell);x,\ell)}\rd z
\,\rd F_2(\ell)
\nn
&\qquad\qquad\pax{\mbox{by the change of variables $z=g(\tau;x,\ell)$}}\nn
&\ge
\lambda(z_{\max})\,\e^{-\bar s\lambda(z_{\min})}
\int_{L_{\epsilon}^*}\int_{g_-(x,\ell)}^{g_+(x,\ell)}
\frac{\id[z \in A]}{\ell\kappa_+}\rd z
\,\rd F_2(\ell)
\qquad\pax{\mbox{by \eqref{dg_range}}}
\nn
&=
\lambda(z_{\max})\,\e^{-\bar s\lambda(z_{\min})}
\int_{L_{\epsilon}^*}
\frac{\mathrm{Leb}(A \cap [g_-(x,\ell), g_+(x,\ell)])}{\ell\kappa_+}
\,\rd F_2(\ell)
\nn
&\ge
\lambda(z_{\max})\,\e^{-\bar s\lambda(z_{\min})}
\int_{L_{\epsilon}^*}
\frac{\mathrm{Leb}(A \cap [g_-(1+\epsilon,\ell^*+\epsilon), g_+(1-\epsilon,\ell^*-\epsilon)])}{(\ell^*+\epsilon)\kappa_+}
\,\rd F_2(\ell)
\nn
&\qquad\qquad\pax{\mbox{by the monotonicity of $g_\pm(x,\ell)$ in $x$ and $\ell$, and $\ell\le\ell^*+\epsilon$}}
,\label{Pu_integral}
\end{align}
where $g^{-1}(\cdot\,;x,\ell)$ denotes the inverse of the map $\tau\mapsto g(\tau;x,\ell)$,
we define $[a,b]=\emptyset$ for $b<a$,
and \eqref{pu_rate} follows from 
\begin{align}
\Lambda_\tau(x)+\Lambda_{\bar s-\tau}(z^x_{\tau}(\tau,\ell))
&=\int_0^{\bar s}\lambda(z^x_s(\tau,\ell))\rd s\le\bar s\lambda(z_{\min})\n
\end{align}
by \eqref{path_range} and the monotonicity of $\lambda(\cdot)$.

Since $g_-(1,\ell^*)<g_+(1,\ell^*)$ 
holds from \eqref{dg_range}
and
$g_-(x,\ell)$ and $g_+(x,\ell)$ are continuous in $x$ and $\ell$ we can take $\epsilon>0$ such that
\begin{align}
J:=\pax{g_-(1+\epsilon,\ell^*+\epsilon),\,g_+(1-\epsilon,\ell^*-\epsilon)}\label{def_J}
\end{align}
is nonempty.
Then, for $x\in I_{\epsilon}$ and $A\in\calB(\calX)$, we have
\begin{align}
P^{\bar s}(x,A)&\ge
\lambda(z_{\max})\,\e^{-\bar s\lambda(z_{\min})}
\int_{L_{\epsilon}^*}
\frac{\mathrm{Leb}(A \cap J)}{(\ell^*+\epsilon)\kappa_+}
\,\rd F_2(\ell)
\qquad\pax{\mbox{by \eqref{Pu_integral}}}\nn
&=\kappa\,\mathrm{Leb}(A \cap J)
\qquad\mbox{for }\kappa:=\frac{\lambda(z_{\max})\,\e^{-\bar s\lambda(z_{\min})}F_2(L_{\epsilon}^*)}{(\ell^*+\epsilon)\kappa_+},\n
\end{align}
which proves \eqref{local_minorization}.

\paragraph{Condition (a), Step 2: reaching $I_{\epsilon}$.}
Let
\begin{align}
s_{\epsilon}:=\log\frac{1+\epsilon+\mu_1}{1-\epsilon+\mu_1}.\n
\end{align}
This is the time for the flow to traverse $I_{\epsilon}=[1-\epsilon, 1+\epsilon]$, that is,
$\gamma_{s_{\epsilon}}(1+\epsilon)=1-\epsilon$.
We take a small time step
\begin{align}
\delta:=\frac{\bar s}{\ceiling{\bar s/s_{\epsilon}}}\le s_{\epsilon},\label{def_delta}
\end{align}
where $\bar s$ is the time in Step 1, so that $\bar s$ is a multiple of $\delta$.

We show that, for any $I=[\underline{I},\,\overline{I}]$ such that $I_{\epsilon} \subset I \subset (0,\infty)$, there exist $M\in\bbN$ and $p>0$ such that
\begin{align}
\sum_{m=1}^MP^{m\delta}(y,I_{\epsilon})\ge p,\qquad \forall y\in I.\label{reach_D}
\end{align}
In the following we only consider the case $\overline{I}\ge 2+4c$, which is sufficient for this claim
since \eqref{reach_D} for an interval $I$ implies that for any subinterval of $I$.

First we consider the case $y\ge 1+\epsilon$.
Similarly to $s_{\to 0}(y)$ in \eqref{r0}, define
\begin{align}
s_{\to 1-\epsilon}(y):=\log\frac{y+\mu_1}{1-\epsilon+\mu_1}\ge s_{\epsilon}\n
\end{align}
as the time for the flow to go from $y$ down to $1-\epsilon$.
If the first jump time satisfies $\tau_1>s_{\to 1-\epsilon}(y)$ then
$Z_t^y=\gamma_t(y)$ until time $s_{\to 1-\epsilon}(y)$.
Then for $y\in[1+\epsilon,\overline{I}]$
we see that
\begin{align}
\{\tau_1>s_{\to 1-\epsilon}(y)\}
\Longrightarrow
\{
Z_{t}^y \in I_{\epsilon},\quad \forall t\in [s_{\to 1-\epsilon}(y)-s_{\epsilon},\,s_{\to 1-\epsilon}(y)]
\},\n
\end{align}
which occurs with probability
\begin{align}
\lefteqn{
\Prx{Z_{t}^y \in I_{\epsilon},\;\forall t\in [s_{\to 1-\epsilon}(y)-s_{\epsilon},\,s_{\to 1-\epsilon}(y)]}
}\nn
&\ge 
\Pr_y[\tau_1>s_{\to 1-\epsilon}(y)]\nn
&=\exp\pax{-\Lambda_{s_{\to 1-\epsilon}(y)}(y)}
\qquad\pax{\mbox{by \eqref{first_jump} and }s_{\to 1-\epsilon}(y)<s_{\to0}(y)}\nn
&=\exp\pax{-\int_0^{s_{\to 1-\epsilon}(y)}\frac{1}{c\gamma_r(y)^2}\rd r}
\qquad\pax{\mbox{by \eqref{pdmp_param} and \eqref{Lambda}}}\nn
&\ge\exp\pax{-\frac{s_{\to 1-\epsilon}(y)}{c(1-\epsilon)^2}}
\qquad\pax{\mbox{by $\gamma_r(y)\ge 1-\epsilon$ for $r\le s_{\to 1-\epsilon}(y)$}}\nn
&\ge\exp\pax{-\frac{s_{\to 1-\epsilon}(\overline{I})}{c(1-\epsilon)^2}}
\qquad\pax{\mbox{by }y\le \overline{I}}\nn
&=:p_{\to 1-\epsilon}.\label{descent_prob}
\end{align}
By the strong Markov property of $Z$,
this result also means that, for any stopping time $\tau\ge 0$,
under the event $Z_{\tau}\in [1+\epsilon,\,\overline{I}]$,
\begin{align}
\Pr[Z_t \in I_{\epsilon},\,\forall
t\in[\tau+s_{\to 1-\epsilon}(Z_{\tau})-s_{\epsilon},\,\tau+s_{\to 1-\epsilon}(Z_{\tau})]
|Z_{\tau}]\ge p_{\to 1-\epsilon}.\label{markov_restart}
\end{align}

Next we consider the case $y<1+\epsilon$.
Let $\tau_i$ be the $i$-th jump of $Z_{t}^y$ for $i\in\mathbb{N}$ with $\tau_0=0$, and let $\ell_i$ be the loss corresponding to the $i$-th jump.
For time step
\begin{align}
\delta':=\min\brx{\frac{\underline{I}}{\underline{I}+\mu_1},\ \frac{c\,\mu_2\underline{I}^2}{2\pax{3+2c\,\mu_2\underline{I}(\underline{I}+\mu_1)}}}\label{delta_climb}
\end{align}
define the event
\begin{align}
E_i=\{\tau_{i}-\tau_{i-1}\le \delta',\,\ell_i\ge \mu_2\}.\n
\end{align}
Given $Z_{\tau_{i-1}}\in[\underline{I},1+\epsilon)$, 
this event occurs with probability at least
\begin{align}
\Pr\sqx{E_i\mid Z_{\tau_{i-1}}}
&=\pax{1-\e^{-\Lambda_{\delta'}(Z_{\tau_{i-1}})}}F_2([\mu_2,1])\nn
&=\pax{1-\exp\pax{-\int_0^{\delta'}\frac{1}{c\gamma_r(Z_{\tau_{i-1}})^2}\rd r}}F_2([\mu_2,1])
\qquad\pax{\mbox{by \eqref{pdmp_param} and \eqref{Lambda}}}\nn
&\ge\pax{1-\e^{-\delta'/(c(1+\epsilon)^2)}}F_2([\mu_2,1])
\qquad\pax{\mbox{by }\gamma_r(Z_{\tau_{i-1}})\le Z_{\tau_{i-1}}\le 1+\epsilon}\nn
&=:p_{\delta'},
\label{climb_prob}
\end{align}
which is positive since $\ell\sim F_2$ takes values in $[0,1]$ and has mean $\mu_2$.

On the event $E_{i}$ with $Z_{\tau_{i-1}}\in[\underline{I},1+\epsilon)$, we have
\begin{align}
Z_{\tau_{i}}-Z_{\tau_{i-1}}
&=\gamma_{\tau_{i}-\tau_{i-1}}(Z_{\tau_{i-1}})+c\,\ell_{i}\gamma_{\tau_{i}-\tau_{i-1}}(Z_{\tau_{i-1}})^2-Z_{\tau_{i-1}}
\qquad\pax{\mbox{by \eqref{pdmp_param}}}\nn
&=-(Z_{\tau_{i-1}}+\mu_1)\pax{1-\e^{-(\tau_{i}-\tau_{i-1})}}+c\,\ell_{i}\gamma_{\tau_{i}-\tau_{i-1}}(Z_{\tau_{i-1}})^2
\qquad\pax{\mbox{by \eqref{flow}}}\label{climb_identity}\\
&\ge-(1+\epsilon+\mu_1)\pax{1-\e^{-\delta'}}+c\,\mu_2\gamma_{\delta'}(\underline{I})^2\nn
&\qquad\qquad\mbox{(by $\ell_{i}\ge\mu_2$, $Z_{\tau_{i-1}} \in [\underline{I}, 1+\epsilon]$ and the monotonicity of $\gamma_s(x)$ in $s$ and $x$)}\nn
&\ge-3\pax{1-\e^{-\delta'}}+c\,\mu_2\gamma_{\delta'}(\underline{I})^2\nn
&=-3\pax{1-\e^{-\delta'}}+c\,\mu_2\pax{(\underline{I}+\mu_1)\e^{-\delta'}-\mu_1}^2
\qquad\pax{\mbox{by \eqref{flow}}}\nn
&\ge-3\delta'+c\,\mu_2\pax{(\underline{I}+\mu_1)(1-\delta')-\mu_1}^2\nn
&\qquad\qquad\pax{\mbox{by $\e^{-\delta'}\ge 1-\delta'$ and $(\underline{I}+\mu_1)(1-\delta')-\mu_1\ge 0$ from \eqref{delta_climb}}}\nn
&=-3\delta'+c\,\mu_2\pax{\underline{I}-(\underline{I}+\mu_1)\delta'}^2\nn
&\ge-3\delta'+c\,\mu_2\pax{\underline{I}^2-2\underline{I}(\underline{I}+\mu_1)\delta'}\nn
&=c\,\mu_2\underline{I}^2-\pax{3+2c\,\mu_2\underline{I}(\underline{I}+\mu_1)}\delta'
\nn
&\ge c\mu_2 \underline{I}^2/2
\qquad\pax{\mbox{by \eqref{delta_climb}}}.\label{climb_step}
\end{align}
On the other hand,
on the event $E_{i}$ with $Z_{\tau_{i-1}}\in[\underline{I},1+\epsilon)$, we also have
\begin{align}
Z_{\tau_{i}}
&=Z_{\tau_{i-1}}-(Z_{\tau_{i-1}}+\mu_1)\pax{1-\e^{-(\tau_{i}-\tau_{i-1})}}+c\,\ell_{i}\gamma_{\tau_{i}-\tau_{i-1}}(Z_{\tau_{i-1}})^2
\qquad\pax{\mbox{by \eqref{climb_identity}}}\nn
&\le Z_{\tau_{i-1}}+c\,\ell_{i}\gamma_{\tau_{i}-\tau_{i-1}}(Z_{\tau_{i-1}})^2
\qquad\pax{\mbox{by }Z_{\tau_{i-1}}+\mu_1\ge 0}\nn
&\le Z_{\tau_{i-1}}+c\,Z_{\tau_{i-1}}^2
\qquad\pax{\mbox{by $\ell_i\le 1$ and $\gamma_s(x)\le x$ for $s\le\delta'$}}\nn
&\le 1+\epsilon+c(1+\epsilon)^2
\qquad\pax{\mbox{by }Z_{\tau_{i-1}}\le 1+\epsilon}\nn
&\le 2+4c
\qquad\pax{\mbox{by }1+\epsilon\le 2}.\label{climb_step_upper}
\end{align}

Let
\begin{align}
i^*:=\ceiling{\frac{2(1+\epsilon-\underline{I})}{c\,\mu_2\underline{I}^2}}\n
\end{align}
and $\tilde{i}:=\min\{i\ge 0: Z_{\tau_i}\ge 1+\epsilon\}$.
For $y\in[\underline{I},1+\epsilon)$,
since \eqref{climb_step} implies that $Z_{\tau_i}$ increases by at least $c\mu_2 \underline{I}^2/2$ by each jump, we see that $\tilde{i}\le i^*$ under the event $\bigcap_{i=1}^{\tilde{i}\wedge i^*}E_i$.
Combined with \eqref{climb_step_upper}, this also implies that
$Z_{\tau_{\tilde{i}}}\in [1+\epsilon, 2+4c]\subset [1+\epsilon, \overline{I}]$ under the same event, where recall that we assumed $2+4c \le \overline{I}$.

Note that the above event occurs with probability
\begin{align}
\Pr_y\sqx{\bigcap_{i=1}^{\tilde{i}\wedge i^*}E_i}\ge p_{\delta'}^{i^*}\n
\end{align}
by \eqref{climb_prob}.
Therefore, by \eqref{markov_restart} with $\tau:=\tau_{\tilde{i}}\le i^*\delta'$,
for $y\in[\underline{I}, 1+\epsilon)$
we have
\begin{align}
\Pr_y\sqx{Z_t \in I_{\epsilon},\ \forall
t\in[\tau_{\tilde{i}}+s_{\to 1-\epsilon}(Z_{\tau_{\tilde{i}}})-s_{\epsilon},\,\tau_{\tilde{i}}+s_{\to 1-\epsilon}(Z_{\tau_{\tilde{i}}})],\ \tau_{\tilde{i}}\le i^*\delta'}
&\ge
p_{\delta'}^{i^*}
\cdot p_{\to 1-\epsilon}.\n
\end{align}
By combining this with \eqref{descent_prob} (where we take $\tau=0$), we see that, for all $y\in[\underline{I},\,\overline{I}]$, there exists a stopping time $\tau\ge 0$ such that
\begin{align}
\Pr_y\sqx{Z_t \in I_{\epsilon},\ \forall
t\in[T_\tau-s_{\epsilon},\,T_\tau],\ \tau\le i^*\delta'}
&\ge
p_{\delta'}^{i^*}
\cdot p_{\to 1-\epsilon},\label{reach_event}
\end{align}
where $T_\tau:=\tau+s_{\to 1-\epsilon}(Z_{\tau})\le\tau+s_{\to 1-\epsilon}(\overline{I})$.
Since $\delta\le s_\epsilon$,
\begin{align}
\{
Z_t \in I_{\epsilon},\ \forall t\in [T_\tau-s_{\epsilon},\,T_\tau]
\}
\Longrightarrow
\left\{
Z_{m\delta} \in I_{\epsilon} \mbox{ for } m=\floor{\frac{T_\tau}{\delta}}\ge 1
\right\},\n
\end{align}
and $\floor{T_\tau/\delta}\le M$ when $\tau\le i^*\delta'$ for
\begin{align}
M:=\floor{\frac{i^*\delta'+s_{\to 1-\epsilon}(\overline{I})}{\delta}}.\n
\end{align}
Therefore, we have
\begin{align}
\sum_{m=1}^MP^{m\delta}(y,I_{\epsilon})
&=
\E_y\sqx{\sum_{m=1}^M\id[Z_{m\delta}\in I_\epsilon]}\nn
&\ge
\Pr_y\sqx{Z_t \in I_{\epsilon},\ \forall
t\in[T_\tau-s_{\epsilon},\,T_\tau],\ \tau\le i^*\delta'}\nn
&\ge
p_{\delta'}^{i^*}
\cdot p_{\to 1-\epsilon}
\qquad\pax{\mbox{by \eqref{reach_event}}}\nn
&=:p,\n
\end{align}
which proves \eqref{reach_D}.

\paragraph{Condition (a), Step 3: combination.}
Let $C$ be a non-empty compact subset of $\calX=(0,\infty)$, for which $[\underline{C},\overline{C}] \supset C$ holds for some $0<\underline{C}\le \overline{C}<\infty$.
Let
\begin{align}
I:=\sqx{\min\{\underline{C},\,1-\epsilon\},\ \max\{\overline{C},\,2+4c\}},\n
\end{align}
which satisfies $C\subset I$ and $I_\epsilon\subset I\subset(0,\infty)$.
Let $M$ and $p$ be those in \eqref{reach_D} for this $I$,
and let $\alpha$ be the uniform distribution on $\{m\delta+\bar s: m\in\{1,\dots,M\}\}$,
which is a set of multiples of $\delta$ by \eqref{def_delta}.
Then, for $y\in C$ and $A\in\calB(\calX)$, the sampled kernel satisfies
\begin{align}
K_\alpha(y,A)
&=\frac{1}{M}\sum_{m=1}^MP^{m\delta+\bar s}(y,A)\nn
&=\frac{1}{M}\sum_{m=1}^M\int_{\calX} P^{m\delta}(y,\rd x)P^{\bar s}(x,A)
\qquad\pax{\mbox{by the Chapman--Kolmogorov equation}}\nn
&\ge\frac{1}{M}\sum_{m=1}^M\int_{I_{\epsilon}} P^{m\delta}(y,\rd x)P^{\bar s}(x,A)\nn
&\ge\frac{1}{M}\sum_{m=1}^MP^{m\delta}(y,I_{\epsilon})\,\kappa\,\mathrm{Leb}(A\cap J)\qquad\pax{\mbox{by \eqref{local_minorization}}}\nn
&\ge \frac{\kappa \, p}{M}\mathrm{Leb}(A\cap J)\qquad\pax{\mbox{by \eqref{reach_D} and $C\subset I$}}.\n
\end{align}
Since $J$ is non-empty, $(\kappa p/M)\mathrm{Leb}(\cdot\cap J)$ is a non-zero measure,
and hence $C$ is petite for the $\delta$-skeleton chain.
Since $\delta$ does not depend on $C$, condition (a) holds.
\end{proof}

We are now ready to prove Theorem~\ref{thm_limit}.

\begin{proofof}{Proof of Theorem~\ref{thm_limit}}
Let $V(z):=z^{-2}+z$, which is the function $V$ in Lemma~\ref{lem_fl_conditions} with $q=2$.
By Proposition~\ref{prop_fl}, which is applicable by Corollary~\ref{cor_wellposed} and Lemma~\ref{lem_fl_conditions},
there exist a stationary distribution $\pi$ of $Z$ on $(0,\infty)$, $\rho\in(0,1)$ and $C<\infty$ such that
\begin{align}
\normx{\Pr[Z^z_t\in\cdot\,]-\pi}_{V+1}\le C\,(V(z)+1)\,\rho^t,\qquad\forall t\ge 0,\ z>0.\label{pt_vnorm}
\end{align}

\paragraph{Part (i).}
For every $z>0$,
\begin{align}
\normx{\Pr[Z^z_t\in\cdot\,]-\pi}_{\mathrm{TV}}
&\le\frac{1}{2}\normx{\Pr[Z^z_t\in\cdot\,]-\pi}_{V+1}\qquad\pax{\mbox{by Proposition~\ref{prop_tv}(i)}}\nn
&\le\frac{C\,(V(z)+1)}{2}\rho^t\qquad\pax{\mbox{by \eqref{pt_vnorm}}},\n
\end{align}
which is the claim for $C(z):=C\,(V(z)+1)/2$, a continuous function of $z\in(0,\infty)$.
Since $\pi$ does not depend on $z$, it is the limit distribution common to all initial states.

\paragraph{Part (ii): finiteness of the moments.}
Fix $z>0$.
For $M>0$, since $\min\{V(\cdot),M\}\le V(\cdot)+1$ and $Z^z_0=z$,
\begin{align}
\lefteqn{\int_0^\infty\min\{V(y),M\}\,\pi(\rd y)}\nn
&=\min\{V(z),M\}+\int_0^\infty\min\{V(y),M\}\,\pi(\rd y)-\int_0^\infty\min\{V(y),M\}\,\Pr[Z^z_0\in\rd y]\nn
&\le\min\{V(z),M\}+\normx{\Pr[Z^z_0\in\cdot\,]-\pi}_{V+1}\qquad\pax{\mbox{by Proposition~\ref{prop_tv}(ii)}}\nn
&\le V(z)+C\,(V(z)+1)\qquad\pax{\mbox{by \eqref{pt_vnorm} with $t=0$}}.\n
\end{align}
By letting $M\to\infty$, we obtain $\int_0^\infty V(y)\,\pi(\rd y)<\infty$ by the monotone convergence theorem.
Recalling that $V(y)=y^{-2}+y$,
we obtain $\int_0^\infty y^{-2}\,\pi(\rd y)<\infty$ and
$\int_0^\infty y\,\pi(\rd y)<\infty$.

\paragraph{Part (ii): mean of $\pi$.}
Let\footnote{Intuitively,
the mean of $\pi$ is obtained by solving $\int\gen f\,\rd\pi=0$ for $f(z)=z$, where $\gen f(z)=\gap-z$ by \eqref{wp_gen_z}.
Since $f$ is unbounded, we instead derive it directly from \eqref{sde_prm}.} the initial state $Z_0$ follow $\pi$ independently of $\calM$,
so that $Z_t$ also follows $\pi$ for all $t\ge 0$ by the stationarity.
Fix $t>0$ and let
\begin{align}
H_t:=\int_{[0,t]\times[0,\infty)\times[0,1]}c\,\ell Z_{s-}^2\,\id\sqx{v\le\frac{1}{cZ_{s-}^2}}\calM(\rd s,\rd v,\rd\ell)\n
\end{align}
be the sum of the jumps in \eqref{sde_prm}, so that
\begin{align}
Z_t=Z_0-\int_0^t(Z_s+\mu_1)\,\rd s+H_t.\label{pt_sde}
\end{align}
Since $Z_0$ is independent of $\calM$, the results for a fixed initial state can be applied conditionally on $Z_0$.
Since all jumps are non-negative and $T_m$ is non-decreasing in $m$,
$H_{t\wedge T_m}$ is also non-negative and non-decreasing in $m$. Therefore,
\begin{align}
\E[H_t]
&=\E\sqx{\lim_{m\to\infty}H_{t\wedge T_m}}\qquad\pax{\mbox{since $T_m\to\infty$ a.s.\ by Proposition~\ref{prop_wellposed}}}\nn
&=\lim_{m\to\infty}\E\sqx{H_{t\wedge T_m}}\qquad\pax{\mbox{by the monotone convergence theorem}}\nn
&=\lim_{m\to\infty}\E\sqx{\int_0^{t\wedge T_m}\frac{1}{cZ_s^2}\E_{\ell\sim F_2}\sqx{c\,\ell Z_s^2}\rd s}\qquad\pax{\mbox{by \eqref{wp_jump} with $f(z)=z$}}\nn
&=\mu_2\lim_{m\to\infty}\E\sqx{t\wedge T_m}\nn
&=\mu_2t\qquad\pax{\mbox{by the monotone convergence theorem}}.\label{pt_jumps}
\end{align}
Since $\E[Z_s]=\E[Z_0]<\infty$ for all $s\ge 0$ by the stationarity and the finiteness of the moments shown above,
we can take the expectation of each term of \eqref{pt_sde} and obtain
\begin{align}
\E[Z_0]
&=\E[Z_t]\nn
&=\E[Z_0]-t\pax{\E[Z_0]+\mu_1}+\mu_2t\qquad\pax{\mbox{by \eqref{pt_sde} and \eqref{pt_jumps}}}.\n
\end{align}
Therefore, $\int_0^\infty y\,\pi(\rd y)=\E[Z_0]=\mu_2-\mu_1=\gap$.

\paragraph{Part (ii): strict lower bound.}
Since $y\mapsto y^{-2}$ is strictly convex on $(0,\infty)$, Jensen's inequality gives
\begin{align}
\int_0^\infty y^{-2}\,\pi(\rd y)
&\ge\pax{\int_0^\infty y\,\pi(\rd y)}^{-2}\nn
&=\gap^{-2},\n
\end{align}
where the equality holds only if $\pi$ is a point mass.
It is clear from \eqref{sde_prm} that $\pi$ cannot be a point mass,
because $\pi$ being a point mass prohibits the occurrence of jumps with $\ell>0$,
and in this case the process strictly decreases by the drift $-(z+\mu_1)<0$.

\paragraph{Part (iii).}
We show that $\pi(U)>0$ for every interval $U=(a,b)$ with $0<a<b$,
that is, every nonempty open subset of $(0,\infty)$ has positive probability under $\pi$.

Step~2 of the proof of Lemma~\ref{lem_fl_conditions} shows \eqref{reach_D}, that is,
for every compact interval $I$ with $I_{\epsilon}\subset I\subset(0,\infty)$, there exist $M\in\bbN$ and $p>0$ such that
\begin{align}
\sum_{m=1}^M\Pr[Z^y_{m\delta}\in I_{\epsilon}]\ge p,\qquad\forall y\in I,\n
\end{align}
where $\delta\le s_{\epsilon}$ is the time step in \eqref{def_delta}.
In this argument we did not use a specific property of the choice of $I_{\epsilon}$
as far as $I_{\epsilon}$ is a closed interval in $(0,\infty)$ of positive length
and $\delta$ is taken sufficiently small depending on $I_{\epsilon}$.
Then, by replacing $I_{\epsilon}$ with a closed interval $U'=[a',b']\subset U$ with $a'<b'$
and taking $\delta$ sufficiently small depending on $U'$,
we see that there exists $\delta>0$ such that,
for every compact interval $I$ with $U'\subset I\subset(0,\infty)$, there exist $M\in\bbN$ and $p>0$ such that
\begin{align}
\sum_{m=1}^M\Pr[Z^y_{m\delta}\in U']\ge p,\qquad\forall y\in I.\n
\end{align}
Let us take a compact interval $I$ such that $U'\subset I\subset(0,\infty)$ and $\pi(I)>0$,
which exists since $\pi$ is a probability distribution on $(0,\infty)$.
Since $\pi$ is stationary,
\begin{align}
\pi(U)
&=\frac{1}{M}\sum_{m=1}^M\int_0^\infty\Pr[Z^y_{m\delta}\in U]\,\pi(\rd y)\nn
&\ge\frac{1}{M}\int_I\sum_{m=1}^M\Pr[Z^y_{m\delta}\in U']\,\pi(\rd y)\nn
&\ge\frac{p}{M}\,\pi(I)\nn
&>0.\n
\end{align}
\end{proofof}

%% file: figures/one_jump.tex
\begin{tikzpicture}[font=\small]
\draw[->] (-0.235,0.000) -- (6.768,0.000);
\node[below right] at (6.768,0.000) {$s$};
\draw[->] (-0.235,0.000) -- (-0.235,5.040);
\draw (0.000,0.000) -- ++(0,-0.08) node[below] {$0$};
\draw (5.885,0.000) -- ++(0,-0.08) node[below] {$\bar s$};
\draw[thick] (0.000,2.303) -- (0.118,2.237) -- (0.235,2.172) -- (0.353,2.109) -- (0.471,2.046) -- (0.589,1.985) -- (0.706,1.925) -- (0.824,1.867) -- (0.942,1.809) -- (1.059,1.753) -- (1.177,1.697) -- (1.295,1.643) -- (1.412,1.590) -- (1.530,1.538) -- (1.648,1.487) -- (1.765,1.437) -- (1.883,1.388) -- (2.001,1.340) -- (2.119,1.293) -- (2.236,1.247) -- (2.354,1.202) -- (2.472,1.157) -- (2.589,1.114) -- (2.707,1.071) -- (2.825,1.029) -- (2.942,0.988) -- (3.060,0.948) -- (3.178,0.909) -- (3.296,0.870) -- (3.413,0.833) -- (3.531,0.796) -- (3.649,0.759) -- (3.766,0.724) -- (3.884,0.689) -- (4.002,0.655) -- (4.119,0.621) -- (4.237,0.588) -- (4.355,0.556) -- (4.473,0.524) -- (4.590,0.493) -- (4.708,0.463) -- (4.826,0.433) -- (4.943,0.404) -- (5.061,0.376) -- (5.179,0.348) -- (5.296,0.320) -- (5.414,0.293) -- (5.532,0.267) -- (5.650,0.241) -- (5.767,0.216) -- (5.885,0.191);
\node[left] at (-0.235,2.303) {$x$};
\node[below, inner sep=1pt] at (3.060,0.853) {$\gamma_s(x)$};
\node[anchor=south west, inner sep=2pt] at (1.765,3.323) {$\gamma_s(x+c\ell x^2)$};
\draw[thick] (0.000,2.303) -- (0.000,2.303) -- (0.000,2.303) -- (0.000,2.303) -- (0.000,2.303) -- (0.000,2.303) -- (0.000,2.303) -- (0.000,2.303) -- (0.000,2.303) -- (0.000,2.303) -- (0.000,2.303) -- (0.000,2.303) -- (0.000,2.303) -- (0.000,2.303) -- (0.000,2.303) -- (0.000,2.303) -- (0.000,2.303) -- (0.000,2.303) -- (0.000,2.303) -- (0.000,2.303) -- (0.000,2.303) -- (0.000,2.303) -- (0.000,2.303) -- (0.000,2.303) -- (0.000,2.303) -- (0.000,2.303) -- (0.000,2.303) -- (0.000,2.303) -- (0.000,2.303) -- (0.000,2.303) -- (0.000,2.303);
\draw[->, densely dashed] (0.000,2.303) -- (0.000,4.849);
\draw[thick] (0.000,4.849) -- (0.196,4.656) -- (0.392,4.469) -- (0.589,4.289) -- (0.785,4.114) -- (0.981,3.945) -- (1.177,3.782) -- (1.373,3.624) -- (1.569,3.471) -- (1.765,3.323) -- (1.962,3.180) -- (2.158,3.042) -- (2.354,2.908) -- (2.550,2.779) -- (2.746,2.654) -- (2.942,2.533) -- (3.139,2.415) -- (3.335,2.302) -- (3.531,2.193) -- (3.727,2.087) -- (3.923,1.984) -- (4.119,1.885) -- (4.316,1.789) -- (4.512,1.697) -- (4.708,1.607) -- (4.904,1.520) -- (5.100,1.436) -- (5.296,1.355) -- (5.493,1.277) -- (5.689,1.201) -- (5.885,1.128);
\fill (5.885,1.128) circle (1.4pt);
\draw[thick] (0.000,2.303) -- (0.065,2.266) -- (0.131,2.230) -- (0.196,2.194) -- (0.262,2.158) -- (0.327,2.123) -- (0.392,2.088) -- (0.458,2.053) -- (0.523,2.019) -- (0.589,1.985) -- (0.654,1.952) -- (0.719,1.919) -- (0.785,1.886) -- (0.850,1.854) -- (0.915,1.822) -- (0.981,1.790) -- (1.046,1.759) -- (1.112,1.728) -- (1.177,1.697) -- (1.242,1.667) -- (1.308,1.637) -- (1.373,1.608) -- (1.439,1.579) -- (1.504,1.550) -- (1.569,1.521) -- (1.635,1.493) -- (1.700,1.465) -- (1.765,1.437) -- (1.831,1.410) -- (1.896,1.383) -- (1.962,1.356);
\draw[->, densely dashed] (1.962,1.356) -- (1.962,2.612);
\draw[thick] (1.962,2.612) -- (2.092,2.532) -- (2.223,2.453) -- (2.354,2.376) -- (2.485,2.301) -- (2.616,2.228) -- (2.746,2.156) -- (2.877,2.086) -- (3.008,2.017) -- (3.139,1.950) -- (3.269,1.885) -- (3.400,1.820) -- (3.531,1.757) -- (3.662,1.696) -- (3.793,1.636) -- (3.923,1.577) -- (4.054,1.520) -- (4.185,1.463) -- (4.316,1.408) -- (4.446,1.355) -- (4.577,1.302) -- (4.708,1.251) -- (4.839,1.200) -- (4.970,1.151) -- (5.100,1.103) -- (5.231,1.056) -- (5.362,1.010) -- (5.493,0.965) -- (5.623,0.921) -- (5.754,0.878) -- (5.885,0.836);
\fill (5.885,0.836) circle (1.4pt);
\draw[thick] (0.000,2.303) -- (0.131,2.230) -- (0.262,2.158) -- (0.392,2.088) -- (0.523,2.019) -- (0.654,1.952) -- (0.785,1.886) -- (0.915,1.822) -- (1.046,1.759) -- (1.177,1.697) -- (1.308,1.637) -- (1.439,1.579) -- (1.569,1.521) -- (1.700,1.465) -- (1.831,1.410) -- (1.962,1.356) -- (2.092,1.303) -- (2.223,1.252) -- (2.354,1.202) -- (2.485,1.152) -- (2.616,1.104) -- (2.746,1.057) -- (2.877,1.011) -- (3.008,0.966) -- (3.139,0.922) -- (3.269,0.879) -- (3.400,0.837) -- (3.531,0.796) -- (3.662,0.755) -- (3.793,0.716) -- (3.923,0.677);
\draw[->, densely dashed] (3.923,0.677) -- (3.923,1.286);
\draw[thick] (3.923,1.286) -- (3.989,1.261) -- (4.054,1.235) -- (4.119,1.210) -- (4.185,1.185) -- (4.250,1.161) -- (4.316,1.136) -- (4.381,1.112) -- (4.446,1.089) -- (4.512,1.065) -- (4.577,1.042) -- (4.643,1.019) -- (4.708,0.996) -- (4.773,0.974) -- (4.839,0.951) -- (4.904,0.929) -- (4.970,0.908) -- (5.035,0.886) -- (5.100,0.865) -- (5.166,0.844) -- (5.231,0.823) -- (5.296,0.802) -- (5.362,0.782) -- (5.427,0.762) -- (5.493,0.742) -- (5.558,0.722) -- (5.623,0.703) -- (5.689,0.684) -- (5.754,0.665) -- (5.820,0.646) -- (5.885,0.627);
\fill (5.885,0.627) circle (1.4pt);
\draw[->, densely dashed] (5.885,0.191) -- (5.885,0.479);
\fill (5.885,0.479) circle (1.4pt);
\node[below] at (1.962,1.292) {$\tau$};
\draw[gray] (5.708,0.219) rectangle (6.062,1.387);
\node[anchor=west] at (6.062,1.128) {$g_+(x,\ell)$};
\node[anchor=west] at (6.062,0.479) {$g_-(x,\ell)$};
\fill[gray!35] (8.011,1.142) rectangle (11.239,2.175);
\node[anchor=west] at (11.365,2.175) {$g_+(1-\epsilon,\ell^*-\epsilon)$};
\node[anchor=west] at (11.365,1.142) {$g_-(1+\epsilon,\ell^*+\epsilon)$};
\draw[gray] (7.885,0.000) rectangle (11.365,3.600);
\draw[gray, densely dotted] (6.062,1.387) -- (7.885,3.600);
\draw[gray, densely dotted] (6.062,0.219) -- (7.885,0.000);
\draw[|-|, thick] (8.785,0.476) -- (8.785,2.175);
\draw[|-|, thick] (9.205,0.575) -- (9.205,2.501);
\draw[|-|, thick] (9.625,0.800) -- (9.625,2.800);
\draw[|-|, thick] (10.045,1.019) -- (10.045,3.077);
\draw[|-|, thick] (10.465,1.142) -- (10.465,3.475);
\node[below, align=center] at (9.625,0.000) {$x\in[1-\epsilon,1+\epsilon]$,\\ $\ell\in[\ell^*-\epsilon,\ell^*+\epsilon]$};
\node[above] at (9.625,3.600) {$[g_-(x,\ell),\,g_+(x,\ell)]$};
\end{tikzpicture}

%% file: 5_3_near_zero_general_c.tex
\section{Proof of Theorem~\ref{thm_zero}}\label{sec_zero_general}
In this section we prove Theorem~\ref{thm_zero} for the learning rate $\eta_n=2\sqrt{c/n}$ and losses in $[0,1]$.
We first introduce the notation and basic estimates on the process $X_n$,
which are also used in the proof of Theorem~\ref{thm_conv} in Section~\ref{sec_convergence_general}.
The elementary tools used here are summarized in Appendix~\ref{append_elementary}.

\begin{lemma2}{Theorem~\ref{thm_zero} (restated)}
Consider the setting of Section~\ref{sec_setting}.
\begin{enumerate}
\item[(i)] (Escape from the neighborhood of zero)
\begin{align}
\sum_{n=1}^\infty\Pr\sqx{X_n<\frac{2}{\sqrt{cn}}}<\infty.\n
\end{align}
\item[(ii)] (Negative moments on average)
There exists $r>2$ such that
\begin{align}
\limsup_{N\to\infty}\frac{1}{\log N}\sum_{n=1}^N\frac{1}{n}\,
\E\sqx{X_n^{-r}\,\id\sqx{X_n\ge\frac{2}{\sqrt{cn}}}}<\infty.\n
\end{align}
\end{enumerate}
\end{lemma2}

\subsection{Notation}\label{sec_gconv_notation}
Let $\calF_n:=\sigma(\ell_s,I_s: s\le n)$ be the history up to round $n$, and let
\begin{align}
Y_n:=\sqrt{\frac{c}{n}}\,(n-1)X_{n-1},\qquad
\dhl_n:=\hl_{n,2}-\hl_{n,1},\label{gc_notation}
\end{align}
so that $\Pr[I_n=2\,|\,\calF_{n-1}]=p_n=\psi^{-1}(Y_n)$ by \eqref{p_psi}, where recall that
\begin{align}
\psi(p)=\frac{1}{\sqrt{p}}-\frac{1}{\sqrt{1-p}}\n
\end{align}
is strictly decreasing in $p\in(0,1)$.
The recursion \eqref{recursion} is then written as
\begin{align}
X_n=\pax{1-\frac{1}{n}}X_{n-1}+\frac{\dhl_n}{n}.\label{gc_recursion}
\end{align}
The increment $\dhl_n$ equals $\ell_{n,2}/p_n$ if $I_n=2$ and $-\ell_{n,1}/(1-p_n)$ if $I_n=1$, and
\begin{align}
\E[\dhl_n\,|\,\calF_{n-1}]=\gap.\label{gc_xi_mean}
\end{align}
In particular, since $nX_n=\sum_{m=1}^n\dhl_m$, we have $\E[X_n]=\gap$ for all $n\ge 1$.
Note that $Y_n$ is $\calF_{n-1}$-measurable.

\subsection{Basic Estimates}\label{sec_gconv_basic}
The following lemma collects elementary bounds on $p_n$, $X_n$ and $Y_n$.

\begin{lemma}\label{lem_g_basic}
\begin{enumerate}
\item[(i)] Let $p\in(0,1)$.
If $p\le 1/2$, or equivalently, $\psi(p)\ge 0$, then
\begin{align}
(\psi(p)+\sqrt{2})^{-2}\le p\le(\psi(p)+1)^{-2}.\n
\end{align}
If $p\ge 1/2$, or equivalently, $\psi(p)\le 0$, then
\begin{align}
(|\psi(p)|+\sqrt{2})^{-2}\le 1-p\le(|\psi(p)|+1)^{-2}.\n
\end{align}
In particular, it always holds that
\begin{align}
p_n\ge(Y_n^++\sqrt{2})^{-2},\qquad 1-p_n\ge(Y_n^-+\sqrt{2})^{-2},\label{gc_p_both}
\end{align}
where $y^+:=\max\{y,0\}$ and $y^-:=\max\{-y,0\}$.
\item[(ii)] If $Y_n\ge 1$, then $X_n\ge X_{n-1}\pax{1-\frac{1}{n}-\frac{2\sqrt{c}}{\sqrt{n}}}$.
In particular, $X_n\ge X_{n-1}/2>0$ for all $n\ge n_1$, where $n_1$ depends only on $c$.
\item[(iii)] It always holds that
\begin{align}
\frac{\sqrt{c}\,\dhl_n}{\sqrt{n+1}}-\frac{|Y_n|}{2n}
\le Y_{n+1}-Y_n
\le\frac{\sqrt{c}\,\dhl_n}{\sqrt{n+1}}+\frac{|Y_n|}{2n}.\label{gw_du}
\end{align}
\item[(iv)] It always holds that
\begin{align}
\E[(\dhl_n)^2\,|\,\calF_{n-1}]\le\mu_2(Y_n^++\sqrt{2})^2+\mu_1(Y_n^-+\sqrt{2})^2.\label{gc_xi2}
\end{align}
\end{enumerate}
\end{lemma}
\begin{proof}
(i) The equivalence of the conditions follows from the monotonicity of $\psi$ and $\psi(1/2)=0$.
When $p\le 1/2$, by noting
$\frac{1}{\sqrt{p}}=\psi(p)+\frac{1}{\sqrt{1-p}}$,
we immediately obtain the bound since
\begin{align}
p=\pax{\psi(p)+\frac{1}{\sqrt{1-p}}}^{-2},\qquad\mbox{where }\frac{1}{\sqrt{1-p}}\in[1,\sqrt{2}].\n
\end{align}

The case $p\ge 1/2$ is almost the same by the symmetry $\psi(1-p)=-\psi(p)$.
The bound \eqref{gc_p_both} is immediate from $\psi(p_n)=Y_n$.

(ii) Since $\psi(p_n)=Y_n\ge 1>0$, we have $p_n\le 1/2$ by (i).
Combining this with $\ell_{n,1}\le 1$, we have $\dhl_n\ge -\ell_{n,1}/(1-p_n)\ge -2$.
Therefore
\begin{align}
X_n&=\pax{1-\frac{1}{n}}X_{n-1}+\frac{\dhl_n}{n}\qquad\pax{\mbox{by \eqref{gc_recursion}}}\n\\
&\ge\pax{1-\frac{1}{n}}X_{n-1}-\frac{2}{n}\qquad\pax{\mbox{by }\dhl_n\ge -2}\n\\
&\ge X_{n-1}\pax{1-\frac{1}{n}-\frac{2\sqrt{c}}{\sqrt{n}}}\qquad\pax{\mbox{by }\sqrt{cn}\,X_{n-1}\ge\sqrt{cn}\,(1-1/n)X_{n-1}=Y_n\ge 1}.\n
\end{align}
The last factor is at least $1/2$ for all sufficiently large $n$ depending only on $c$, which gives the second claim.

(iii) By $Y_n=\sqrt{c/n}\,(n-1)X_{n-1}$ in \eqref{gc_notation}, we can rewrite \eqref{gc_recursion} as
\begin{align}
Y_{n+1}=\sqrt{\frac{n}{n+1}}\,Y_n+\frac{\sqrt{c}\,\dhl_n}{\sqrt{n+1}}.\n
\end{align}
Therefore
\begin{align}
\abx{Y_{n+1}-Y_n-\frac{\sqrt{c}\,\dhl_n}{\sqrt{n+1}}}
&=\pax{1-\sqrt{\frac{n}{n+1}}}|Y_n|\n\\
&=\frac{|Y_n|}{n+1+\sqrt{n(n+1)}}\n\\
&\le\frac{|Y_n|}{2n},\n
\end{align}
which is equivalent to \eqref{gw_du}.

(iv) We have
\begin{align}
\E[(\dhl_n)^2\,|\,\calF_{n-1}]&=\frac{\E[\ell_{n,2}^2]}{p_n}+\frac{\E[\ell_{n,1}^2]}{1-p_n}\n\\
&\le\frac{\mu_2}{p_n}+\frac{\mu_1}{1-p_n}\qquad\pax{\mbox{by $\ell^2\le\ell$ for $\ell\in[0,1]$}}\n\\
&\le\mu_2(Y_n^++\sqrt{2})^2+\mu_1(Y_n^-+\sqrt{2})^2\qquad\pax{\mbox{by \eqref{gc_p_both}}}.\n
\end{align}
\end{proof}

The next lemma is the discrete-time counterpart of $\gen z^{-q}=-q\gap z^{-q-1}+O(z^{-q})$ in \eqref{wp_gen_zq}
for the continuous-time limit process.

\begin{lemma}\label{lem_g_drift_q}
Fix $q>0$, and let
\begin{align}
C_q:=q+2^{q+1}q(q+1)(6c\mu_2+2c+1).\label{gc_Cq}
\end{align}
Then, for all $n\ge n_1$ with $n_1$ in Lemma~\ref{lem_g_basic}(ii), on the event $\{Y_n\ge 1\}$,
\begin{align}
n\pax{\E[X_n^{-q}\,|\,\calF_{n-1}]-X_{n-1}^{-q}}\le -q\gap\,X_{n-1}^{-q-1}+C_q\,X_{n-1}^{-q}.\label{gc_drift_q}
\end{align}
\end{lemma}
\begin{proof}
Throughout the proof we consider the event $\{Y_n\ge 1\}$,
on which $X_{n-1}\ge 1/\sqrt{cn}>0$ by \eqref{gc_notation}.
Let $\Delta X_n:=X_n-X_{n-1}$, which is equal to $(\dhl_n-X_{n-1})/n$ by \eqref{gc_recursion}.
Let $n\ge n_1$, so that $X_n\ge X_{n-1}/2>0$ by Lemma~\ref{lem_g_basic}(ii).
Since the second derivative $q(q+1)z^{-q-2}$ of $z^{-q}$ is decreasing in $z>0$, Taylor's theorem gives
\begin{align}
X_n^{-q}
&\le X_{n-1}^{-q}-qX_{n-1}^{-q-1}\Delta X_n+\frac{1}{2}q(q+1)\min\{X_{n-1},X_n\}^{-q-2}(\Delta X_n)^2\n\\
&\le X_{n-1}^{-q}-qX_{n-1}^{-q-1}\Delta X_n+2^{q+1}q(q+1)X_{n-1}^{-q-2}(\Delta X_n)^2
\qquad\pax{\mbox{by }X_n\ge X_{n-1}/2}.\label{gd_taylor}
\end{align}

We next bound the conditional second moment of $\Delta X_n$. We have
\begin{align}
\E[(\dhl_n)^2\,|\,\calF_{n-1}]&\le\mu_2(Y_n+\sqrt{2})^2+2\mu_1
\qquad\pax{\mbox{by \eqref{gc_xi2} of Lemma~\ref{lem_g_basic}(iv) and }Y_n\ge 1}\n\\
&\le 6\mu_2Y_n^2+2
\qquad\pax{\mbox{by }Y_n\ge 1,\ (1+\sqrt{2})^2\le 6\mbox{ and }\mu_1\le 1}\n\\
&\le 6c\mu_2\,nX_{n-1}^2+2
\qquad\pax{\mbox{by }Y_n\le\sqrt{cn}\,X_{n-1}},\label{gd_xi2}
\end{align}
and hence
\begin{align}
n\E[(\Delta X_n)^2\,|\,\calF_{n-1}]
&=\frac{1}{n}\E[(\dhl_n-X_{n-1})^2\,|\,\calF_{n-1}]\n\\
&=\frac{1}{n}\pax{\E[(\dhl_n)^2\,|\,\calF_{n-1}]-2\gap X_{n-1}+X_{n-1}^2}
\qquad\pax{\mbox{by \eqref{gc_xi_mean}}}\n\\
&\le\frac{1}{n}\pax{6c\mu_2\,nX_{n-1}^2+2+X_{n-1}^2}
\qquad\pax{\mbox{by \eqref{gd_xi2} and $\gap X_{n-1}>0$}}\n\\
&\le\frac{1}{n}\pax{6c\mu_2\,nX_{n-1}^2+2c\,nX_{n-1}^2+nX_{n-1}^2}
\qquad\pax{\mbox{by $X_{n-1}\ge 1/\sqrt{cn}$}}\n\\
&=(6c\mu_2+2c+1)X_{n-1}^2.\label{gd_second}
\end{align}
Therefore,
\begin{align}
\lefteqn{n\pax{\E[X_n^{-q}\,|\,\calF_{n-1}]-X_{n-1}^{-q}}}\n\\
&\le -qX_{n-1}^{-q-1}\cdot n\E[\Delta X_n\,|\,\calF_{n-1}]
+2^{q+1}q(q+1)X_{n-1}^{-q-2}\cdot n\E[(\Delta X_n)^2\,|\,\calF_{n-1}]\qquad\pax{\mbox{by \eqref{gd_taylor}}}\n\\
&\le -qX_{n-1}^{-q-1}(\gap-X_{n-1})
+2^{q+1}q(q+1)(6c\mu_2+2c+1)X_{n-1}^{-q}\qquad\pax{\mbox{by \eqref{gc_recursion}, \eqref{gc_xi_mean} and \eqref{gd_second}}}\n\\
&=-q\gap\,X_{n-1}^{-q-1}+C_q\,X_{n-1}^{-q}\qquad\pax{\mbox{by \eqref{gc_Cq}}},\n
\end{align}
which proves \eqref{gc_drift_q}.
\end{proof}

\subsection{Overview of the Analysis}\label{sec_gzero_overview}
In this subsection we explain the idea of the proof.

\paragraph{Lyapunov functions.}
A Lyapunov function of a random process $(\Phi_n)$ is a nonnegative function $V$ that decreases on average along the process,
in the sense that
\begin{align}
\E[V(\Phi_n)\,|\,\calF_{n-1}]\le(1-\lambda_n)V(\Phi_{n-1})+b_n\n
\end{align}
for some $\lambda_n\in[0,1]$ and small $b_n\ge 0$.
Taking the expectation gives a recursive inequality for $\E[V(\Phi_n)]$,
which bounds $\E[V(\Phi_n)]$,
and then Markov's inequality bounds the probability that $\Phi_n$ is in the region where $V$ is large.
Such an inequality usually holds only outside a bounded region of the state space,
and a separate argument is needed inside it.
We call $V$ \emph{global} when a single function satisfies the inequality on the whole state space.
For example, Lemma~\ref{lem_g_drift_q} is a local version for $V(x)=x^{-q}$,
which holds only on $\{Y_n\ge 1\}$, that is, only when $X_{n-1}$ is positive and not too close to zero.

\paragraph{The function used here.}
Theorem~\ref{thm_zero}(i) concerns the region $\{X_n<2/\sqrt{cn}\}$,
which consists of the negative region and the neighborhood of zero of width $O(1/\sqrt{n})$.
We control both regions by the time-dependent function $W_n(X_n)$ defined in \eqref{gw_W} below,
which is the product of two factors:
\begin{itemize}
\item a polynomial factor $\Wpoly(X_n)=(\gap/2+X_n^-)^{1+\varepsilon}$, which grows in the negative region, and
\item an exponential factor $\Wexp(Y_{n+1})=\min\{1,\e^{-\omega(Y_{n+1}+1)}\}$, which equals $1$ for $Y_{n+1}\le -1$
and decays exponentially as $Y_{n+1}\approx\sqrt{cn}\,X_n$ increases.
\end{itemize}
Thus $W_n(X_n)$ is at least of constant order on $\{Y_{n+1}<M\}$ for each fixed $M$, and negligible when $X_n$ is far above $1/\sqrt{cn}$.
Like $V(x)=x^{-q}$ in Lemma~\ref{lem_g_drift_q}, this function is large when $X_n$ is small,
but $x^{-q}$ diverges at zero and its drift inequality fails when $X_{n-1}$ is within $O(1/\sqrt{n})$ of zero.
In $W_n$, the exponential factor plays the role of $x^{-q}$ on this scale while staying bounded,
and the polynomial factor takes over in the negative region.
We show in Lemma~\ref{lem_gw_global_drift} that
\begin{align}
\E[W_n(X_n)\,|\,\calF_{n-1}]\le\pax{1-\frac{1+\varepsilon/4}{n}}W_{n-1}(X_{n-1})+(\mbox{exponentially small term})\n
\end{align}
on the whole real line.
Since the rate $(1+\varepsilon/4)/n$ is slightly larger than $1/n$,
this gives $\E[W_n(X_n)]=O(n^{-1-\varepsilon/4})$ and hence $\Pr[Y_{n+1}<M]=O(n^{-1-\varepsilon/4})$, which is summable in $n$ (Lemma~\ref{lem_gz_tail}).
This yields Theorem~\ref{thm_zero}(i).
For Theorem~\ref{thm_zero}(ii), we combine the local inequality of Lemma~\ref{lem_g_drift_q} on $\{Y_n\ge 1\}$
with a bound on the rounds at which $Y_n$ crosses $1$ upward (Lemma~\ref{lem_gz_crossing}),
which also follows from the global Lyapunov function.

\subsection{A Global Lyapunov Function}\label{sec_gw_lyapunov}

In this subsection we define the function $W_n$ outlined in Section~\ref{sec_gzero_overview}
and show its drift inequality on the whole real line (Lemma~\ref{lem_gw_global_drift}).
The two factors $\Wpoly$ and $\Wexp$ are analyzed separately in Lemmas~\ref{lem_gw_minus} and \ref{lem_gw_plus}.
For $\varepsilon\in(0,1/2]$, let
\begin{align}
\Wpoly(x):=(\gap/2+x^-)^{1+\varepsilon},\qquad \Wexp(y):=\min\{1,\e^{-\omega(y+1)}\},\n\\
W_s(x):=\Wpoly(x)\,\Wexp\pax{\frac{\sqrt{c}\,sx}{\sqrt{s+1}}}\label{gw_W}
\end{align}
for all $s\ge 1$ and $x,y\in\bbR$, where $x^-:=\max\{-x,0\}$ and
\begin{align}
\omega:=\frac{\sqrt{c}\,\gap}{4\e C_\sigma},\qquad C_\sigma:=24c\mu_2+1.\label{gw_omega}
\end{align}
Since $Y_{n+1}=\sqrt{c}\,nX_n/\sqrt{n+1}$ by \eqref{gc_notation}, we have
\begin{align}
W_n(X_n)=\Wpoly(X_n)\,\Wexp(Y_{n+1}),\qquad\forall n\ge 1.\label{gw_W_Y}
\end{align}

The first lemma shows that $\Wpoly$ decreases in the negative region and does not increase much elsewhere.

\begin{lemma}\label{lem_gw_minus}
There exist $\varepsilon\in(0,1/2]$ depending only on $\gap$, $\mu_1$ and $c$, and $n_-$,
such that the following hold for all $n\ge n_-$.
\begin{enumerate}
\item[(i)] On $\{Y_n\le -1\}$, $\E[\Wpoly(X_n)\,|\,\calF_{n-1}]\le\pax{1-\frac{1+\varepsilon/4}{n}}\Wpoly(X_{n-1})$.
\item[(ii)] On $\{Y_n\in(-1,1)\}$, $\Wpoly(X_n)\le\pax{1+\frac{42}{\gap n}}\Wpoly(X_{n-1})$.
\item[(iii)] On $\{Y_n\ge 1\}$, $\Wpoly(X_n)=\Wpoly(X_{n-1})=(\gap/2)^{1+\varepsilon}$.
\end{enumerate}
\end{lemma}
\begin{proof}
We take $\varepsilon:=\varepsilon_{2/\gap,\,8\mu_1/\gap,\,6c}$,
where $\varepsilon_{a,b,c}\in(0,1/2]$ is defined in Proposition~\ref{t9_prop_elementary}(iii).

(i) For notational simplicity we write $x=X_{n-1}$, which is deterministic given $\calF_{n-1}$.
On $\{Y_n\le -1\}$, we have $x<0$ by \eqref{gc_notation}, so that $x=-x^-$, and
\begin{align}
|Y_n|&\le\sqrt{cn}\,x^-\qquad\pax{\mbox{by $Y_n=-\sqrt{cn}\pax{1-\frac{1}{n}}x^-$}},\label{gw_minus_Y}\\
x^-&\ge\frac{1}{\sqrt{cn}}\qquad\pax{\mbox{by \eqref{gw_minus_Y} and $|Y_n|\ge 1$}}.\label{gw_minus_xminus}
\end{align}
We also sometimes use the relation
\begin{align}
\gap/2-X_n=\gap/2+\pax{1-\frac{1}{n}}x^--\frac{\dhl_n}{n},\label{gw_minus_gapX}
\end{align}
which is clear from \eqref{gc_recursion}.
We write everything below in terms of $x^-$.
Let $r:=1+\varepsilon$ and $C_{\gap}:=\max\{1,4/\gap\}$. Then
\begin{align}
2+x^-\le C_{\gap}\pax{\gap/2+x^-}\qquad\pax{\mbox{by $C_{\gap}\gap/2\ge 2$ and $C_{\gap}\ge 1$}}.\label{gw_minus_cw}
\end{align}
Note that $\Wpoly$ is convex, and
\begin{align}
\Wpoly'(z)=-r(\gap/2+z^-)^\varepsilon,\qquad\forall z<0.\label{gw_minus_deriv}
\end{align}
Since $Y_n\le -1$, Lemma~\ref{lem_g_basic}(i) gives $p_n\ge 1/2$ and
\begin{align}
1-p_n&\ge\frac{1}{(|Y_n|+\sqrt{2})^2}\n\\
&\ge\frac{1}{6Y_n^2}\qquad\pax{\mbox{by $|Y_n|\ge 1$ and $(1+\sqrt{2})^2\le 6$}}\n\\
&\ge\frac{1}{6cn(x^-)^2}\qquad\pax{\mbox{by \eqref{gw_minus_Y}}}.\label{gw_minus_p}
\end{align}
Hence $\dhl_n\le\ell_{n,2}/p_n\le 2$, and \eqref{gc_recursion} gives
\begin{align}
X_n&=-\pax{1-\frac{1}{n}}x^-+\frac{\dhl_n}{n}\label{gw_minus_rec}\\
&\le -\pax{1-\frac{1}{n}}x^-+\frac{2}{n}.\n
\end{align}
By \eqref{gw_minus_xminus}, the right-hand side is negative for sufficiently large $n$, so that $X_n^-=-X_n$ and
\begin{align}
\gap/2+X_n^-&\ge\gap/2+x^--\frac{2+x^-}{n}\qquad\pax{\mbox{by \eqref{gw_minus_gapX} and $\dhl_n\le 2$}}\n\\
&\ge\gap/2+x^--\frac{C_{\gap}(\gap/2+x^-)}{n}\qquad\pax{\mbox{by \eqref{gw_minus_cw}}}\n\\
&=\pax{1-\frac{C_{\gap}}{n}}(\gap/2+x^-).\label{gw_minus_shift}
\end{align}
Since both $-(1-1/n)x^-$ and $X_n$ are negative, we have
\begin{align}
\lefteqn{\Wpoly(X_n)-\Wpoly(x)}\n\\
&=\pax{\Wpoly\pax{-\pax{1-\frac{1}{n}}x^-}-\Wpoly(-x^-)}+\pax{\Wpoly(X_n)-\Wpoly\pax{-\pax{1-\frac{1}{n}}x^-}}\n\\
&\le\Wpoly'\pax{-\pax{1-\frac{1}{n}}x^-}\frac{x^-}{n}+\Wpoly'(X_n)\pax{X_n+\pax{1-\frac{1}{n}}x^-}\n\\
&\qquad\qquad\pax{\mbox{by $f(b)-f(a)\le f'(b)(b-a)$ for $a,b\in\bbR$ and convex $f$}}\n\\
&=\Wpoly'\pax{-\pax{1-\frac{1}{n}}x^-}\frac{x^-}{n}+\Wpoly'(X_n)\frac{\dhl_n}{n}\qquad\pax{\mbox{by \eqref{gw_minus_rec}}}\n\\
&=-r\pax{\gap/2+\pax{1-\frac{1}{n}}x^-}^\varepsilon\frac{x^-}{n}+\Wpoly'(X_n)\frac{\dhl_n}{n}\n\\
&\le -r(\gap/2+x^-)^\varepsilon\pax{1-\frac{1}{n}}^\varepsilon\frac{x^-}{n}+\Wpoly'(X_n)\frac{\dhl_n}{n}\n\\
&\qquad\qquad\pax{\mbox{by $\gap/2+\pax{1-\frac{1}{n}}x^-=\pax{1-\frac{1}{n}}(\gap/2+x^-)+\frac{\gap}{2n}$}}\n\\
&\le -r(\gap/2+x^-)^\varepsilon\pax{1-\frac{1}{n}}\frac{x^-}{n}+\Wpoly'(X_n)\frac{\dhl_n}{n}
\qquad\pax{\mbox{by $\pax{1-\frac{1}{n}}^\varepsilon\ge 1-\frac{1}{n}$}}.\label{gw_minus_two_step}
\end{align}
We bound the last term depending on the chosen arm $I_n$.
\begin{itemize}
\item If $I_n=2$, then $\dhl_n=\ell_{n,2}/p_n\ge 0$, and hence
\begin{align}
\Wpoly'(X_n)\frac{\dhl_n}{n}
&=-r(\gap/2+X_n^-)^\varepsilon\,\frac{\dhl_n}{n}\n\\
&\le -r(\gap/2+x^-)^\varepsilon\pax{1-\frac{C_{\gap}}{n}}\frac{\dhl_n}{n}
\qquad\pax{\mbox{by \eqref{gw_minus_shift} and }\varepsilon\le 1}.\label{gw_minus_case2}
\end{align}
\item If $I_n=1$, then $\dhl_n=-\ell_{n,1}/(1-p_n)\le 0$, which satisfies
\begin{align}
-\frac{\dhl_n}{n}=\frac{\ell_{n,1}}{n(1-p_n)}\le 6c(x^-)^2\qquad\pax{\mbox{by \eqref{gw_minus_p} and }\ell_{n,1}\le 1}.\label{gw_minus_a1}
\end{align}
Hence
\begin{align}
\gap/2+X_n^-
&=\gap/2+\pax{1-\frac{1}{n}}x^--\frac{\dhl_n}{n}\qquad\pax{\mbox{by \eqref{gw_minus_gapX}}}\n\\
&\le\gap/2+x^-+6c(x^-)^2\qquad\pax{\mbox{by \eqref{gw_minus_a1}}}\n\\
&\le\gap/2+x^-+6c(x^-)^2+3c\gap x^-\n\\
&=(\gap/2+x^-)(1+6cx^-),\n
\end{align}
and therefore
\begin{align}
\Wpoly'(X_n)\frac{\dhl_n}{n}
&=r(\gap/2+X_n^-)^\varepsilon\pax{-\frac{\dhl_n}{n}}\n\\
&\le r(\gap/2+x^-)^\varepsilon(1+6cx^-)^\varepsilon\pax{-\frac{\dhl_n}{n}}.\label{gw_minus_case1}
\end{align}
\end{itemize}
Note that
\begin{align}
\E[\dhl_n\id[I_n=2]\,|\,\calF_{n-1}]=\mu_2,\qquad\E[\dhl_n\id[I_n=1]\,|\,\calF_{n-1}]=-\mu_1.\label{gw_minus_means}
\end{align}
Taking the conditional expectation of \eqref{gw_minus_two_step}, we obtain
\begin{align}
\lefteqn{n\pax{\E[\Wpoly(X_n)\,|\,\calF_{n-1}]-\Wpoly(x)}}\n\\
&\le r(\gap/2+x^-)^\varepsilon\Bigg[-\pax{1-\frac{1}{n}}x^-
-\pax{1-\frac{C_{\gap}}{n}}\E[\dhl_n\id[I_n=2]\,|\,\calF_{n-1}]\n\\
&\qquad\qquad\qquad\qquad-(1+6cx^-)^\varepsilon\,\E[\dhl_n\id[I_n=1]\,|\,\calF_{n-1}]\Bigg]
\qquad\pax{\mbox{by \eqref{gw_minus_case2} and \eqref{gw_minus_case1}}}\n\\
&=-\Wpoly(x)\,\frac{r}{\gap/2+x^-}\sqx{\pax{1-\frac{1}{n}}x^-+\pax{1-\frac{C_{\gap}}{n}}\mu_2-\mu_1(1+6cx^-)^\varepsilon}\n\\
&\qquad\qquad\pax{\mbox{by \eqref{gw_minus_means} and }\Wpoly(x)=(\gap/2+x^-)^{1+\varepsilon}}.\n
\end{align}
Thus it suffices to show that
\begin{align}
r\sqx{\pax{1-\frac{1}{n}}x^-+\pax{1-\frac{C_{\gap}}{n}}\mu_2-\mu_1(1+6cx^-)^\varepsilon}\ge\pax{1+\frac{\varepsilon}{4}}(\gap/2+x^-)\label{gw_minus_goal}
\end{align}
to prove $n\pax{\E[\Wpoly(X_n)\,|\,\calF_{n-1}]-\Wpoly(x)}\le-(1+\varepsilon/4)\Wpoly(x)$.
We have
\begin{align}
\lefteqn{r\sqx{\pax{1-\frac{1}{n}}x^-+\pax{1-\frac{C_{\gap}}{n}}\mu_2-\mu_1(1+6cx^-)^\varepsilon}-\pax{1+\frac{\varepsilon}{4}}(\gap/2+x^-)}\n\\
&\ge r\sqx{\pax{1-\frac{C_{\gap}}{n}}(x^-+\mu_2)-\mu_1(1+6cx^-)^\varepsilon}-\pax{1+\frac{\varepsilon}{4}}(\gap/2+x^-)
\qquad\pax{\mbox{by }C_{\gap}\ge 1}\n\\
&=r\gap-(1+\varepsilon/4)\frac{\gap}{2}+\frac{3\varepsilon}{4}x^--r\mu_1\pax{(1+6cx^-)^\varepsilon-1}-\frac{rC_{\gap}(x^-+\mu_2)}{n}\n\\
&\qquad\qquad\pax{\mbox{by }\mu_2-\mu_1=\gap\mbox{ and }r-(1+\varepsilon/4)=3\varepsilon/4}\n\\
&\ge\frac{3\gap}{8}+\frac{3\varepsilon}{4}x^--2\mu_1\pax{(1+6cx^-)^\varepsilon-1}-\frac{rC_{\gap}(x^-+\mu_2)}{n}\n\\
&\qquad\qquad\pax{\mbox{by }r\gap-(1+\varepsilon/4)\gap/2\ge 3\gap/8\mbox{ and }r\le 2}\n\\
&=\underbrace{\frac{\gap}{4}+\frac{\varepsilon x^-}{2}-2\mu_1\pax{(1+6cx^-)^\varepsilon-1}}_{(A)}
+\pax{\frac{\gap}{8}-\frac{rC_{\gap}\mu_2}{n}}
+\pax{\frac{\varepsilon}{4}-\frac{rC_{\gap}}{n}}x^-.\label{gw_minus_reduce}
\end{align}
Here, $(A)\ge 0$ by Proposition~\ref{t9_prop_elementary}(iii) with $a:=2/\gap$, $b:=8\mu_1/\gap$, $c:=6c$ and $x:=x^-$,
since we took $\varepsilon=\varepsilon_{2/\gap,\,8\mu_1/\gap,\,6c}$.
The remaining terms in \eqref{gw_minus_reduce} are positive for sufficiently large $n$ since $x^->0$,
which proves (i).

(ii) Since $|Y_n|<1$, Lemma~\ref{lem_g_basic}(i) gives $p_n\ge(1+\sqrt{2})^{-2}$ and $1-p_n\ge(1+\sqrt{2})^{-2}$,
so that $|\dhl_n|\le(1+\sqrt{2})^2\le 6$, and $|X_{n-1}|=\frac{\sqrt{n}\,|Y_n|}{\sqrt{c}\,(n-1)}\le\frac{2}{\sqrt{cn}}$ for $n\ge 2$.
Therefore, for sufficiently large $n$,
\begin{align}
\Wpoly(X_n)
&=\pax{\gap/2+\pax{X_{n-1}+\frac{\dhl_n-X_{n-1}}{n}}^-}^{1+\varepsilon}
\qquad\pax{\mbox{by \eqref{gc_recursion}}}\n\\
&\le\pax{\gap/2+X_{n-1}^-+\frac{|\dhl_n-X_{n-1}|}{n}}^{1+\varepsilon}
\qquad\pax{\mbox{by the $1$-Lipschitzness of }x\mapsto x^-}\n\\
&\le\pax{\gap/2+X_{n-1}^-+\frac{7}{n}}^{1+\varepsilon}
\qquad\pax{\mbox{by }|\dhl_n|\le 6\mbox{ and }|X_{n-1}|\le 2/\sqrt{cn}}\n\\
&=\Wpoly(X_{n-1})\pax{1+\frac{7}{n(\gap/2+X_{n-1}^-)}}^{1+\varepsilon}\n\\
&\le\Wpoly(X_{n-1})\pax{1+\frac{14}{\gap n}}^{3/2}
\qquad\pax{\mbox{by }X_{n-1}^-\ge 0\mbox{ and }\varepsilon\le 1/2}\n\\
&\le\Wpoly(X_{n-1})\pax{1+\frac{42}{\gap n}}
\qquad\pax{\mbox{by $(1+u)^{3/2}\le 1+3u$ for $u\in[0,1]$}}.\n
\end{align}

(iii) On $\{Y_n\ge 1\}$, we have $X_{n-1}>0$ by \eqref{gc_notation},
and $X_n\ge X_{n-1}/2>0$ for $n\ge n_1$ by Lemma~\ref{lem_g_basic}(ii).
Hence $X_{n-1}^-=X_n^-=0$.
\end{proof}

The second lemma shows that $\Wexp$ decreases near zero and in the positive region, and does not increase in the negative region.

\begin{lemma}\label{lem_gw_plus}
There exists $n_+$ such that the following hold for all $n\ge n_+$.
\begin{enumerate}
\item[(i)] On $\{Y_n\le -1\}$, $\Wexp(Y_{n+1})\le 1=\Wexp(Y_n)$.
\item[(ii)] On $\{-1<Y_n\le n^{1/4}\}$, $\E[\Wexp(Y_{n+1})\,|\,\calF_{n-1}]\le\pax{1-\frac{\omega\sqrt{c}\,\gap}{2\sqrt{n}}}\Wexp(Y_n)$.
\item[(iii)] On $\{Y_n>n^{1/4}\}$, $\Wexp(Y_{n+1})\le\e^{-\omega n^{1/4}/2}$.
\end{enumerate}
\end{lemma}
\begin{proof}
(i) This is immediate from the definition of $\Wexp$.

(ii) Since $Y_n>-1$, we have $\Wexp(Y_n)=\e^{-\omega(Y_n+1)}$, and hence
\begin{align}
\Wexp(Y_{n+1})\le\Wexp(Y_n)\,\e^{-\omega(Y_{n+1}-Y_n)}.\label{gw_plus_factor}
\end{align}
Now we evaluate $Y_{n+1}-Y_n$.
Since $|Y_n|\le n^{1/4}$, Lemma~\ref{lem_g_basic}(iii) gives
\begin{align}
\frac{\sqrt{c}\,\dhl_n}{\sqrt{n+1}}-\frac{1}{2n^{3/4}}
\le Y_{n+1}-Y_n
\le\frac{\sqrt{c}\,\dhl_n}{\sqrt{n+1}}+\frac{1}{2n^{3/4}}.\label{gw_plus_two_sided}
\end{align}
Taking the conditional expectation of the lower bound, we obtain
\begin{align}
\E[Y_{n+1}-Y_n\,|\,\calF_{n-1}]
&\ge\frac{\sqrt{c}\,\E[\dhl_n\,|\,\calF_{n-1}]}{\sqrt{n+1}}-\frac{1}{2n^{3/4}}
\qquad\pax{\mbox{by \eqref{gw_plus_two_sided}}}\n\\
&=\frac{\sqrt{c}\,\gap}{\sqrt{n+1}}-\frac{1}{2n^{3/4}}
\qquad\pax{\mbox{by \eqref{gc_xi_mean}}}.\label{gw_plus_mean}
\end{align}

For the second moment,
\begin{align}
\lefteqn{\E[(Y_{n+1}-Y_n)^2\,|\,\calF_{n-1}]}\n\\
&\le\frac{2c}{n+1}\,\E[(\dhl_n)^2\,|\,\calF_{n-1}]+2\pax{\frac{1}{2n^{3/4}}}^2
\qquad\pax{\mbox{by \eqref{gw_plus_two_sided} and }(a+b)^2\le 2a^2+2b^2}\n\\
&\le\frac{2c}{n}\pax{\mu_2(Y_n^++\sqrt{2})^2+\mu_1(Y_n^-+\sqrt{2})^2}+\frac{1}{2n^{3/2}}
\qquad\pax{\mbox{by \eqref{gc_xi2} of Lemma~\ref{lem_g_basic}(iv)}}\n\\
&\le\frac{2c}{n}\cdot 2\mu_2(n^{1/4}+\sqrt{2})^2+\frac{1}{2n^{3/2}}
\qquad\pax{\mbox{by }Y_n^\pm\le|Y_n|\le n^{1/4}\mbox{ and }\mu_1<\mu_2}\n\\
&\le\frac{24c\mu_2+1}{\sqrt{n}}\qquad\pax{\mbox{by }(n^{1/4}+\sqrt{2})^2\le 6n^{1/2}\mbox{ and }n\ge 1}\n\\
&=\frac{C_\sigma}{\sqrt{n}}\qquad\pax{\mbox{by the definition of $C_\sigma$ in \eqref{gw_omega}}}.\label{gw_plus_second}
\end{align}
We also have an almost-sure lower bound.
Since $Y_n^-<1$, \eqref{gc_p_both} of Lemma~\ref{lem_g_basic}(i) gives $1-p_n\ge(1+\sqrt{2})^{-2}$,
and hence $\dhl_n\ge -\ell_{n,1}/(1-p_n)\ge -(1+\sqrt{2})^2\ge -6$.
Therefore
\begin{align}
Y_{n+1}-Y_n&\ge -\frac{6\sqrt{c}}{\sqrt{n+1}}-\frac{1}{2n^{3/4}}
\qquad\pax{\mbox{by \eqref{gw_plus_two_sided} and }\dhl_n\ge -6}\n\\
&\ge -\frac{6\sqrt{c}+1}{\sqrt{n}}\n\\
&\ge -\frac{1}{\omega}\qquad\mbox{for sufficiently large }n.\label{gw_plus_lower}
\end{align}
By this bound, we can apply Proposition~\ref{t9_prop_elementary}(i),
which states $\e^{-z}\le 1-z+\frac{z^2}{2}\e^{c}$ for $c\ge 0$ and $z\ge -c$.
Applying this
with $c:=1$ and $z:=\omega(Y_{n+1}-Y_n)$ we obtain
\begin{align}
\E\sqx{\e^{-\omega(Y_{n+1}-Y_n)}\,\middle|\,\calF_{n-1}}
&\le 1-\omega\E[Y_{n+1}-Y_n\,|\,\calF_{n-1}]+\frac{\e\omega^2}{2}\E[(Y_{n+1}-Y_n)^2\,|\,\calF_{n-1}]\n\\
&\le 1-\frac{\omega\sqrt{c}\,\gap}{\sqrt{n+1}}+\frac{\omega}{2n^{3/4}}+\frac{\e\omega^2C_\sigma}{2\sqrt{n}}
\qquad\pax{\mbox{by \eqref{gw_plus_mean} and \eqref{gw_plus_second}}}\n\\
&=1-\frac{\omega\sqrt{c}\,\gap}{\sqrt{n+1}}+\frac{\omega}{2n^{3/4}}+\frac{\omega\sqrt{c}\,\gap}{8\sqrt{n}}\n\\
&\qquad\qquad\pax{\mbox{by the definition of $\omega$ in \eqref{gw_omega}}}\n\\
&\le 1-\frac{\omega\sqrt{c}\,\gap}{2\sqrt{n}}\n
\end{align}
for sufficiently large $n$.
Combining this with \eqref{gw_plus_factor} gives (ii).

(iii) Since $Y_n>0$, we have $p_n\le 1/2$ and hence $\dhl_n\ge -2$.
Therefore, for sufficiently large $n$,
\begin{align}
Y_{n+1}&\ge Y_n+\frac{\sqrt{c}\,\dhl_n}{\sqrt{n+1}}-\frac{|Y_n|}{2n}\qquad\pax{\mbox{by Lemma~\ref{lem_g_basic}(iii)}}\n\\
&\ge Y_n\pax{1-\frac{1}{2n}}-\frac{2\sqrt{c}}{\sqrt{n+1}}\qquad\pax{\mbox{by }Y_n>0\mbox{ and }\dhl_n\ge -2}\n\\
&\ge n^{1/4}\pax{1-\frac{1}{2n}}-\frac{2\sqrt{c}}{\sqrt{n+1}}\qquad\pax{\mbox{by }Y_n>n^{1/4}}\n\\
&\ge\frac{n^{1/4}}{2},\n
\end{align}
and hence $\Wexp(Y_{n+1})\le\e^{-\omega(Y_{n+1}+1)}\le\e^{-\omega n^{1/4}/2}$.
\end{proof}

Combining the two lemmas, we obtain the drift inequality for $W$ on the whole real line.

\begin{lemma}\label{lem_gw_global_drift}
Let $\varepsilon$ be as in Lemma~\ref{lem_gw_minus} and $\omega$ as in \eqref{gw_omega}.
There exists $n_C$ such that, for all $n\ge n_C$,
\begin{align}
\E[W_n(X_n)\,|\,\calF_{n-1}]\le\pax{1-\frac{\omega\sqrt{c}\,\gap}{4\sqrt{n}}}W_{n-1}(X_{n-1})\label{gw_strong}
\end{align}
on $\{-1<Y_n\le n^{1/4}\}$, and generally
\begin{align}
\E[W_n(X_n)\,|\,\calF_{n-1}]\le\pax{1-\frac{1+\varepsilon/4}{n}}W_{n-1}(X_{n-1})+(\gap/2)^{1+\varepsilon}\e^{-\omega n^{1/4}/2}.\label{gw_global}
\end{align}
\end{lemma}
\begin{proof}
Let $n_C\ge\max\{n_-,n_+\}$ be sufficiently large so that the conditions ``for sufficiently large $n$'' below hold for all $n\ge n_C$.
By \eqref{gw_W_Y}, we have $W_n(X_n)=\Wpoly(X_n)\Wexp(Y_{n+1})$ and $W_{n-1}(X_{n-1})=\Wpoly(X_{n-1})\Wexp(Y_n)$,
where $\Wpoly(X_{n-1})$ and $\Wexp(Y_n)$ are $\calF_{n-1}$-measurable.

We first show \eqref{gw_strong} on $\{-1<Y_n\le n^{1/4}\}$ in the following two cases.
\begin{itemize}
\item If $-1<Y_n<1$, then Lemma~\ref{lem_gw_minus}(ii), whose bound is deterministic, and Lemma~\ref{lem_gw_plus}(ii) give
\begin{align}
\E[W_n(X_n)\,|\,\calF_{n-1}]&\le\pax{1+\frac{42}{\gap n}}\pax{1-\frac{\omega\sqrt{c}\,\gap}{2\sqrt{n}}}W_{n-1}(X_{n-1})\n\\
&\le\pax{1-\frac{\omega\sqrt{c}\,\gap}{4\sqrt{n}}}W_{n-1}(X_{n-1})\n
\end{align}
for sufficiently large $n$.
\item If $1\le Y_n\le n^{1/4}$, then Lemmas~\ref{lem_gw_minus}(iii) and \ref{lem_gw_plus}(ii) give \eqref{gw_strong}.
\end{itemize}

Next we show \eqref{gw_global}.
On $\{-1<Y_n\le n^{1/4}\}$, \eqref{gw_global} follows from \eqref{gw_strong},
since the coefficient in \eqref{gw_strong} is at most $1-(1+\varepsilon/4)/n$ for sufficiently large $n$.
We obtain \eqref{gw_global} for the other case as follows.
\begin{itemize}
\item If $Y_n\le -1$, then Lemmas~\ref{lem_gw_minus}(i) and \ref{lem_gw_plus}(i) give
$\E[W_n(X_n)\,|\,\calF_{n-1}]\le\E[\Wpoly(X_n)\,|\,\calF_{n-1}]\le(1-(1+\varepsilon/4)/n)W_{n-1}(X_{n-1})$.
\item If $Y_n>n^{1/4}$, then Lemmas~\ref{lem_gw_minus}(iii) and \ref{lem_gw_plus}(iii) give
$W_n(X_n)\le (\gap/2)^{1+\varepsilon}\e^{-\omega n^{1/4}/2}$, which implies \eqref{gw_global}.
\end{itemize}
\end{proof}

\subsection{Consequences of the Global Lyapunov Function}\label{sec_gzero_consequences}
In this subsection we derive from Lemma~\ref{lem_gw_global_drift} the bounds outlined in Section~\ref{sec_gzero_overview}:
the tail bound on $Y_{n+1}$ for Theorem~\ref{thm_zero}(i) (Lemma~\ref{lem_gz_tail}),
and the bounds on the time spent near the level $Y_n=1$ and on the upward crossings of this level (Lemmas~\ref{lem_gz_near_one} and \ref{lem_gz_crossing}),
which are combined with the one-step bound of Lemma~\ref{lem_gz_neg_step} for Theorem~\ref{thm_zero}(ii).
In the rest of this section, we fix $\varepsilon$ as in Lemma~\ref{lem_gw_minus} and $\omega$ as in \eqref{gw_omega}.

\begin{lemma}\label{lem_gz_tail}
There exists $C$ such that
\begin{align}
\E[W_n(X_n)]\le Cn^{-1-\varepsilon/4},\qquad\forall n\ge 1,\label{gz_W}
\end{align}
and
\begin{align}
\Pr[Y_{n+1}<M]\le\frac{C\e^{\omega(M+1)}}{(\gap/2)^{1+\varepsilon}}n^{-1-\varepsilon/4},\qquad\forall n\ge 1,\ M\ge -1.\label{gz_tail}
\end{align}
\end{lemma}
\begin{proof}
If $|X_{n-1}|\le C_{n-1}$ a.s.\ for some constant $C_{n-1}$,
then, by the construction of $X_n$, there clearly exists a constant $C_n$ such that $|X_n|\le C_n$ a.s.
Therefore,
\begin{align}
W_n(X_n)&\le\Wpoly(X_n)\qquad\pax{\mbox{by }\Wexp\le 1}\n\\
&=(\gap/2+X_n^-)^{1+\varepsilon}\n
\end{align}
is uniformly bounded almost surely for all $n\le n_C$ as far as $n_C$ is a fixed finite constant.
For $n>n_C$, taking the expectation of \eqref{gw_global} of Lemma~\ref{lem_gw_global_drift} gives
\begin{align}
\E[W_n(X_n)]\le\pax{1-\frac{1+\varepsilon/4}{n}}\E[W_{n-1}(X_{n-1})]+(\gap/2)^{1+\varepsilon}\e^{-\omega n^{1/4}/2}.\n
\end{align}
Hence, for $n>n_C$,
\begin{align}
\E[W_n(X_n)]
&\le\pax{1-\frac{1}{n}}^{1+\varepsilon/4}\E[W_{n-1}(X_{n-1})]+(\gap/2)^{1+\varepsilon}\e^{-\omega n^{1/4}/2}\n\\
&\qquad\qquad\pax{\mbox{by Bernoulli's inequality }(1-x)^\lambda\ge 1-\lambda x\mbox{ for }\lambda\ge 1,\ x\in[0,1]}\n\\
&=\pax{\frac{n-1}{n}}^{1+\varepsilon/4}\E[W_{n-1}(X_{n-1})]+(\gap/2)^{1+\varepsilon}\e^{-\omega n^{1/4}/2}.\label{gz_W_mult}
\end{align}
Therefore, for $n>n_C$,
\begin{align}
\E[W_n(X_n)]
&\le\pax{\frac{n_C}{n}}^{1+\varepsilon/4}\E[W_{n_C}(X_{n_C})]+(\gap/2)^{1+\varepsilon}\sum_{k=n_C+1}^n\pax{\frac{k}{n}}^{1+\varepsilon/4}\e^{-\omega k^{1/4}/2}\n\\
&\qquad\qquad\pax{\mbox{by applying \eqref{gz_W_mult} with }n:=n,n-1,\dots,n_C+1}\n\\
&\le n^{-1-\varepsilon/4}\pax{n_C^{1+\varepsilon/4}\E[W_{n_C}(X_{n_C})]+(\gap/2)^{1+\varepsilon}\sum_{k=1}^\infty k^{1+\varepsilon/4}\e^{-\omega k^{1/4}/2}},\n
\end{align}
where the factor multiplied by $n^{-1-\varepsilon/4}$ is a finite constant independent of $n$.
Combined with the boundedness for $n\le n_C$, this gives \eqref{gz_W}.

For \eqref{gz_tail}, note that $\Wpoly\ge(\gap/2)^{1+\varepsilon}$ and $\Wexp(y)\ge\e^{-\omega(M+1)}$ for $y<M$ when $M\ge -1$,
so that, by \eqref{gw_W_Y}, $W_n(X_n)=\Wpoly(X_n)\Wexp(Y_{n+1})\ge(\gap/2)^{1+\varepsilon}\e^{-\omega(M+1)}$ on $\{Y_{n+1}<M\}$.
Therefore
\begin{align}
\Pr[Y_{n+1}<M]
&\le\Pr\sqx{W_n(X_n)\ge(\gap/2)^{1+\varepsilon}\e^{-\omega(M+1)}}\n\\
&\le\frac{\e^{\omega(M+1)}}{(\gap/2)^{1+\varepsilon}}\E[W_n(X_n)]
\qquad\pax{\mbox{by Markov's inequality}}\n\\
&\le\frac{C\e^{\omega(M+1)}}{(\gap/2)^{1+\varepsilon}}n^{-1-\varepsilon/4}\qquad\pax{\mbox{by }\eqref{gz_W}}.\n
\end{align}

\end{proof}

\begin{lemma}\label{lem_gz_negative_part}
$\sup_{n\ge 1}\E[X_n^-]<\infty$.
\end{lemma}
\begin{proof}
If $X_n<0$ and $Y_{n+1}>-1$, then
\begin{align}
X_n^-&=\frac{\sqrt{n+1}}{\sqrt{c}\,n}|Y_{n+1}|\nn
&<\frac{\sqrt{n+1}}{\sqrt{c}\,n}\le\frac{2}{\sqrt{c}}.\n
\end{align}
If $Y_{n+1}\le -1$, then $\Wexp(Y_{n+1})=1$, and hence
\begin{align}
X_n^-&\le 1+(\gap/2+X_n^-)^{1+\varepsilon}\nn
&=1+\Wpoly(X_n)\nn
&=1+W_n(X_n)\qquad\pax{\mbox{by \eqref{gw_W_Y}}}.\n
\end{align}
Hence $\E[X_n^-]\le 2/\sqrt{c}+1+\E[W_n(X_n)]$, which is bounded by Lemma~\ref{lem_gz_tail}.
\end{proof}

The next lemma bounds the time spent near the level $Y_n=1$.

\begin{lemma}\label{lem_gz_near_one}
There exists $C$ such that, for all $N\ge 1$,
\begin{align}
\sum_{n=N}^{2N-1}\Pr[Y_n\in(-1,1)]\le CN^{-1/2-\varepsilon/4}.\label{gz_U}
\end{align}
\end{lemma}
\begin{proof}
By Lemma~\ref{lem_gw_global_drift}, for $n\ge n_C$,
\begin{align}
\lefteqn{\E[W_n(X_n)\,|\,\calF_{n-1}]}\n\\
&\le\begin{cases}
\pax{1-\frac{\omega\sqrt{c}\,\gap}{4\sqrt{n}}}W_{n-1}(X_{n-1})&\mbox{if $Y_n\in(-1,1)$, by \eqref{gw_strong}},\\
\pax{1-\frac{1+\varepsilon/4}{n}}W_{n-1}(X_{n-1})+(\gap/2)^{1+\varepsilon}\e^{-\omega n^{1/4}/2}&\mbox{otherwise, by \eqref{gw_global}}
\end{cases}\n\\
&\le W_{n-1}(X_{n-1})-\frac{\omega\sqrt{c}\,\gap}{4\sqrt{n}}W_{n-1}(X_{n-1})\id[Y_n\in(-1,1)]+(\gap/2)^{1+\varepsilon}\e^{-\omega n^{1/4}/2}.\n
\end{align}
Taking expectations and summing over $n\in\{N,\dots,2N-1\}$, we obtain
\begin{align}
\lefteqn{\sum_{n=N}^{2N-1}\frac{\omega\sqrt{c}\,\gap}{4\sqrt{n}}\E\sqx{W_{n-1}(X_{n-1})\id[Y_n\in(-1,1)]}}\n\\
&\le\sum_{n=N}^{2N-1}\pax{\E[W_{n-1}(X_{n-1})]-\E[W_n(X_n)]+(\gap/2)^{1+\varepsilon}\e^{-\omega n^{1/4}/2}}\n\\
&=\E[W_{N-1}(X_{N-1})]-\E[W_{2N-1}(X_{2N-1})]+\sum_{n=N}^{2N-1}(\gap/2)^{1+\varepsilon}\e^{-\omega n^{1/4}/2}\n\\
&\le\E[W_{N-1}(X_{N-1})]+\sum_{n=N}^\infty(\gap/2)^{1+\varepsilon}\e^{-\omega n^{1/4}/2}\n\\
&\le C(N-1)^{-1-\varepsilon/4}+\sum_{n=N}^\infty(\gap/2)^{1+\varepsilon}\e^{-\omega n^{1/4}/2}\qquad\pax{\mbox{by \eqref{gz_W} of Lemma~\ref{lem_gz_tail}}}\n\\
&\le C'N^{-1-\varepsilon/4}\label{gz_U_sum}
\end{align}
for some constant $C'$,
since $\sum_{n=N}^\infty\e^{-\omega n^{1/4}/2}$ decays faster than any power of $N$.
On the other hand, if $Y_n\in(-1,1)$, then
\begin{align}
W_{n-1}(X_{n-1})&=\Wpoly(X_{n-1})\Wexp(Y_n)\qquad\pax{\mbox{by \eqref{gw_W_Y}}}\n\\
&\ge(\gap/2)^{1+\varepsilon}\e^{-\omega(Y_n+1)}\qquad\pax{\mbox{by }\Wpoly\ge(\gap/2)^{1+\varepsilon}\mbox{ and }Y_n>-1}\n\\
&\ge(\gap/2)^{1+\varepsilon}\e^{-2\omega}\qquad\pax{\mbox{by }Y_n<1},\n
\end{align}
which implies
\begin{align}
\id[Y_n\in(-1,1)]\le\frac{\e^{2\omega}W_{n-1}(X_{n-1})\id[Y_n\in(-1,1)]}{(\gap/2)^{1+\varepsilon}}.\label{gz_U_lower}
\end{align}
Therefore
\begin{align}
\lefteqn{\sum_{n=N}^{2N-1}\Pr[Y_n\in(-1,1)]}\n\\
&\le\sum_{n=N}^{2N-1}\frac{\e^{2\omega}\E\sqx{W_{n-1}(X_{n-1})\id[Y_n\in(-1,1)]}}{(\gap/2)^{1+\varepsilon}}
\qquad\pax{\mbox{by \eqref{gz_U_lower}}}\n\\
&\le\frac{\e^{2\omega}}{(\gap/2)^{1+\varepsilon}}\frac{4\sqrt{2N}}{\omega\sqrt{c}\,\gap}
\sum_{n=N}^{2N-1}\frac{\omega\sqrt{c}\,\gap}{4\sqrt{n}}\E\sqx{W_{n-1}(X_{n-1})\id[Y_n\in(-1,1)]}
\qquad\pax{\mbox{by }\sqrt{n}<\sqrt{2N}}\n\\
&\le\frac{\e^{2\omega}}{(\gap/2)^{1+\varepsilon}}\frac{4\sqrt{2N}}{\omega\sqrt{c}\,\gap}\,C'N^{-1-\varepsilon/4}
\qquad\pax{\mbox{by \eqref{gz_U_sum}}}\n\\
&=\frac{4\sqrt{2}\,\e^{2\omega}C'}{\omega\sqrt{c}\,\gap\,(\gap/2)^{1+\varepsilon}}N^{-1/2-\varepsilon/4},\n
\end{align}
which gives \eqref{gz_U}.
\end{proof}

Using Lemma~\ref{lem_gz_near_one}, the next lemma bounds the number of upward crossings of the level $Y_n=1$.

\begin{lemma}\label{lem_gz_crossing}
For all $q\in(0,1+\varepsilon/2)$,
\begin{align}
\sum_{n=1}^\infty(cn)^{q/2}\Pr[Y_n<1\le Y_{n+1}]<\infty\label{gz_crossing_sum}
\end{align}
and
\begin{align}
\sum_{n=1}^Nn(cn)^{q/2}\Pr[Y_n<1\le Y_{n+1}]=O(N).\label{gz_crossing_lin}
\end{align}
\end{lemma}
\begin{proof}
If $Y_n\le -1$, then $p_n\ge 1/2$ and hence $\dhl_n\le 2$.
Therefore, for sufficiently large $n$,
\begin{align}
Y_{n+1}&\le Y_n+\frac{\sqrt{c}\,\dhl_n}{\sqrt{n+1}}+\frac{|Y_n|}{2n}\qquad\pax{\mbox{by Lemma~\ref{lem_g_basic}(iii)}}\n\\
&\le -1+\frac{2\sqrt{c}}{\sqrt{n+1}}+\frac{1}{2n}\qquad\pax{\mbox{by }Y_n\le -1\mbox{ and }\dhl_n\le 2}\n\\
&<0<1.\n
\end{align}
Therefore $\{Y_n<1\le Y_{n+1}\}\subset\{Y_n\in(-1,1)\}$ for sufficiently large $n$.
Let $\kappa:=1/2+\varepsilon/4-q/2$, which is positive since $q<1+\varepsilon/2$.
Then
\begin{align}
\sum_{n=N}^{2N-1}(cn)^{q/2}\Pr[Y_n<1\le Y_{n+1}]
&\le(2cN)^{q/2}\sum_{n=N}^{2N-1}\Pr[Y_n\in(-1,1)]\qquad\pax{\mbox{by the inclusion above}}\n\\
&\le(2cN)^{q/2}CN^{-1/2-\varepsilon/4}\qquad\pax{\mbox{by Lemma~\ref{lem_gz_near_one}}}\n\\
&=(2c)^{q/2}CN^{-\kappa}\qquad\mbox{for sufficiently large }N.\n
\end{align}
Since only finitely many $N$ are not covered by the above bound
and each of them gives a finite left-hand side, there exists $C''$ such that
\begin{align}
\sum_{n=N}^{2N-1}(cn)^{q/2}\Pr[Y_n<1\le Y_{n+1}]\le C''N^{-\kappa},\qquad\forall N\ge 1.\label{gz_crossing_block}
\end{align}
Dividing the sums into the dyadic blocks $\{2^j,\dots,2^{j+1}-1\}$, we obtain
\begin{align}
\sum_{n=1}^\infty(cn)^{q/2}\Pr[Y_n<1\le Y_{n+1}]
&=\sum_{j=0}^\infty\sum_{n=2^j}^{2^{j+1}-1}(cn)^{q/2}\Pr[Y_n<1\le Y_{n+1}]\n\\
&\le\sum_{j=0}^\infty C''(2^j)^{-\kappa}\qquad\pax{\mbox{by \eqref{gz_crossing_block}}}\n\\
&=\frac{C''}{1-2^{-\kappa}}<\infty\n
\end{align}
and similarly
\begin{align}
\lefteqn{\sum_{n=1}^Nn(cn)^{q/2}\Pr[Y_n<1\le Y_{n+1}]}\n\\
&\le\sum_{j:\,2^j\le N}\sum_{n=2^j}^{2^{j+1}-1}n(cn)^{q/2}\Pr[Y_n<1\le Y_{n+1}]\n\\
&\le\sum_{j:\,2^j\le N}2^{j+1}\sum_{n=2^j}^{2^{j+1}-1}(cn)^{q/2}\Pr[Y_n<1\le Y_{n+1}]\qquad\pax{\mbox{by }n<2^{j+1}}\n\\
&\le\sum_{j:\,2^j\le N}2^{j+1}C''(2^j)^{-\kappa}\qquad\pax{\mbox{by \eqref{gz_crossing_block}}}\n\\
&=2C''\sum_{j:\,2^j\le N}2^{(1-\kappa)j}\n\\
&=2C''\frac{2^{(1-\kappa)(\lfloor\log_2N\rfloor+1)}-1}{2^{1-\kappa}-1}\qquad\pax{\mbox{by }1-\kappa=1/2-\varepsilon/4+q/2\in(0,1)}\n\\
&=O(N).\n
\end{align}
\end{proof}

The next lemma gives the common one-step bound on a negative moment of $X_n$,
which is used for Theorem~\ref{thm_zero}(ii) below
and also for Lemma~\ref{lem_g_pointwise_moment} in the proof of Theorem~\ref{thm_conv}.

\begin{lemma}\label{lem_gz_neg_step}
Fix $q>0$.
\begin{enumerate}
\item[(i)] $\E[X_n^{-q}\id[Y_{n+1}\ge 1]]\le(cn)^{q/2}<\infty$ for every $n\ge 1$.
\item[(ii)] For $n>n_1$,
\begin{align}
\lefteqn{\E\sqx{X_n^{-q}\id[Y_{n+1}\ge 1]}}\n\\
&\le\E\sqx{\pax{X_{n-1}^{-q}+\frac{1}{n}\pax{-q\gap X_{n-1}^{-q-1}+C_qX_{n-1}^{-q}}}\id[Y_n\ge 1]}+(cn)^{q/2}\Pr[Y_n<1\le Y_{n+1}],\label{gz_step}
\end{align}
where $n_1$ and $C_q$ are defined in Lemmas~\ref{lem_g_basic}(ii) and \ref{lem_g_drift_q}, respectively.
\end{enumerate}
\end{lemma}
\begin{proof}
(i) If $Y_{n+1}\ge 1$, then $X_n=\sqrt{n+1}\,Y_{n+1}/(\sqrt{c}\,n)\ge 1/\sqrt{cn}>0$, and hence $X_n^{-q}\id[Y_{n+1}\ge 1]\le(cn)^{q/2}$.

(ii) Let $n>n_1$.
If $Y_n\ge 1$, then $X_{n-1}=\sqrt{n}\,Y_n/(\sqrt{c}\,(n-1))>0$, and hence $X_n\ge X_{n-1}/2>0$ by Lemma~\ref{lem_g_basic}(ii).
Since $\id[Y_{n+1}\ge 1]\le\id[Y_n\ge 1]+\id[Y_n<1\le Y_{n+1}]$ and $Y_n$ is $\calF_{n-1}$-measurable, we have
\begin{align}
\lefteqn{\E\sqx{X_n^{-q}\id[Y_{n+1}\ge 1]}}\n\\
&\le\E\sqx{X_n^{-q}\id[Y_n\ge 1]}+\E\sqx{X_n^{-q}\id[Y_n<1\le Y_{n+1}]}\n\\
&\le\E\sqx{\E[X_n^{-q}\,|\,\calF_{n-1}]\id[Y_n\ge 1]}+(cn)^{q/2}\Pr[Y_n<1\le Y_{n+1}]
\qquad\pax{\mbox{by (i)}}\n\\
&\le\E\sqx{\pax{X_{n-1}^{-q}+\frac{1}{n}\pax{-q\gap X_{n-1}^{-q-1}+C_qX_{n-1}^{-q}}}\id[Y_n\ge 1]}+(cn)^{q/2}\Pr[Y_n<1\le Y_{n+1}]\n\\
&\qquad\qquad\pax{\mbox{by Lemma~\ref{lem_g_drift_q}}}.\n
\end{align}
\end{proof}

\subsection{Proof of Theorem~\ref{thm_zero}}\label{sec_gzero_proof}
In this subsection we complete the proof of Theorem~\ref{thm_zero} along the lines of Section~\ref{sec_gzero_overview}.

\paragraph{Proof of Theorem~\ref{thm_zero}(i).}
We have
\begin{align}
\Pr\sqx{X_n<\frac{2}{\sqrt{cn}}}
&\le\Pr[Y_{n+1}<2]\qquad\pax{\mbox{by }X_n=\frac{\sqrt{n+1}\,Y_{n+1}}{\sqrt{c}\,n}}\n\\
&\le\frac{C\e^{3\omega}}{(\gap/2)^{1+\varepsilon}}n^{-1-\varepsilon/4}\qquad\pax{\mbox{by \eqref{gz_tail} of Lemma~\ref{lem_gz_tail} with }M=2}\n\\
&=O(n^{-1-\varepsilon/4}),\n
\end{align}
which is summable.
\hfill\BlackBox

\paragraph{Proof of Theorem~\ref{thm_zero}(ii).}
Take $q\in(1,1+\varepsilon/2)$, and let $r:=q+1>2$.
We first show that
\begin{align}
\sum_{n=1}^N\frac{1}{n}\E\sqx{X_{n-1}^{-q-1}\id[Y_n\ge 1]}=O(\log N).\label{gz_log_moment}
\end{align}
Let $C_q':=C_q(2C_q/(q\gap))^q$.
Since $X_{n-1}>0$ on $\{Y_n\ge 1\}$, we obtain, for $n>n_1$,
\begin{align}
\lefteqn{\E\sqx{X_n^{-q}\id[Y_{n+1}\ge 1]}}\n\\
&\le\E\sqx{\pax{X_{n-1}^{-q}+\frac{1}{n}\pax{-q\gap X_{n-1}^{-q-1}+C_qX_{n-1}^{-q}}}\id[Y_n\ge 1]}\n\\
&\qquad+(cn)^{q/2}\Pr[Y_n<1\le Y_{n+1}]\qquad\pax{\mbox{Lemma~\ref{lem_gz_neg_step}(ii)}}\n\\
&\le\E\sqx{\pax{X_{n-1}^{-q}+\frac{1}{n}\pax{-q\gap X_{n-1}^{-q-1}+\frac{q\gap}{2}X_{n-1}^{-q-1}+C_q'}}\id[Y_n\ge 1]}\n\\
&\qquad+(cn)^{q/2}\Pr[Y_n<1\le Y_{n+1}]\n\\
&\qquad\qquad\pax{\mbox{by Proposition~\ref{t9_prop_elementary}(ii) with }C:=C_q\mbox{ and }z:=X_{n-1}}\n\\
&\le\E\sqx{X_{n-1}^{-q}\id[Y_n\ge 1]}-\frac{q\gap}{2n}\E\sqx{X_{n-1}^{-q-1}\id[Y_n\ge 1]}\n\\
&\qquad+\frac{C_q'}{n}+(cn)^{q/2}\Pr[Y_n<1\le Y_{n+1}].\label{gz_log_step}
\end{align}
Therefore
\begin{align}
\lefteqn{\frac{q\gap}{2}\sum_{n=n_1+1}^N\frac{1}{n}\E\sqx{X_{n-1}^{-q-1}\id[Y_n\ge 1]}}\n\\
&\le\sum_{n=n_1+1}^N\pax{\E\sqx{X_{n-1}^{-q}\id[Y_n\ge 1]}-\E\sqx{X_n^{-q}\id[Y_{n+1}\ge 1]}}\n\\
&\qquad+C_q'\sum_{n=n_1+1}^N\frac{1}{n}+\sum_{n=n_1+1}^N(cn)^{q/2}\Pr[Y_n<1\le Y_{n+1}]
\qquad\pax{\mbox{by \eqref{gz_log_step}}}\n\\
&=\E\sqx{X_{n_1}^{-q}\id[Y_{n_1+1}\ge 1]}-\E\sqx{X_N^{-q}\id[Y_{N+1}\ge 1]}\n\\
&\qquad+C_q'\sum_{n=n_1+1}^N\frac{1}{n}+\sum_{n=n_1+1}^N(cn)^{q/2}\Pr[Y_n<1\le Y_{n+1}]\n\\
&\le\E\sqx{X_{n_1}^{-q}\id[Y_{n_1+1}\ge 1]}-0+C_q'(1+\log N)+\sum_{n=1}^\infty(cn)^{q/2}\Pr[Y_n<1\le Y_{n+1}]\n\\
&\le(cn_1)^{q/2}+C_q'(1+\log N)+\sum_{n=1}^\infty(cn)^{q/2}\Pr[Y_n<1\le Y_{n+1}]\n\\
&\qquad\qquad\pax{\mbox{by Lemma~\ref{lem_gz_neg_step}(i)}}\n\\
&=(cn_1)^{q/2}+C_q'(1+\log N)+O(1)\qquad\pax{\mbox{by \eqref{gz_crossing_sum} of Lemma~\ref{lem_gz_crossing}}}\n\\
&=O(\log N).\n
\end{align}
Since the terms for $n\le n_1$ are finite,
we obtain \eqref{gz_log_moment}.

Finally, on $\{X_n\ge 2/\sqrt{cn}\}$, we have
\begin{align}
Y_{n+1}&=\frac{\sqrt{c}\,nX_n}{\sqrt{n+1}}\n\\
&\ge 2\sqrt{\frac{n}{n+1}}\n\\
&\ge 1,\n
\end{align}
that is, $\{X_n\ge 2/\sqrt{cn}\}\subset\{Y_{n+1}\ge 1\}$. Therefore
\begin{align}
\sum_{n=1}^N\frac{1}{n}\E\sqx{X_n^{-r}\id\sqx{X_n\ge\frac{2}{\sqrt{cn}}}}
&\le\sum_{n=1}^N\frac{1}{n}\E\sqx{X_n^{-r}\id[Y_{n+1}\ge 1]}\n\\
&\le\sum_{n=1}^N\frac{2}{n+1}\E\sqx{X_n^{-r}\id[Y_{n+1}\ge 1]}\qquad\pax{\mbox{by }\frac{1}{n}\le\frac{2}{n+1}}\n\\
&=2\sum_{n=2}^{N+1}\frac{1}{n}\E\sqx{X_{n-1}^{-r}\id[Y_n\ge 1]}\n\\
&=O(\log N)\qquad\pax{\mbox{by }\eqref{gz_log_moment}},\n
\end{align}
which proves Theorem~\ref{thm_zero}(ii) with this $r$.
\hfill\BlackBox

%% file: 5_1_convergence_general_c.tex
\section{Proof of Theorem~\ref{thm_conv}}\label{sec_convergence_general}
In this section we prove Theorem~\ref{thm_conv} for the learning rate $\eta_n=2\sqrt{c/n}$ and losses in $[0,1]$.
We use the notation in Section~\ref{sec_gconv_notation} and the basic estimates in Section~\ref{sec_gconv_basic}.
The proof of the tightness also uses the estimates near zero in Section~\ref{sec_zero_general},
and the tools from the theory of stochastic processes used here are summarized in Appendix~\ref{append_markov}.

\begin{lemma2}{Theorem~\ref{thm_conv} (restated)}
Consider the setting of Section~\ref{sec_setting}.
\begin{enumerate}
\item[(i)] (Convergence on the logarithmic time scale)
For any bounded Lipschitz function $f$, $0<a<b$ and $S>0$,
\begin{align}
\lim_{m\to\infty}\sup_{x\in[a,b]}\sup_{n:\,0\le\log(n/m)\le S}
\abx{\E\sqx{f(X_n)\,|\,X_m=x}-\E\sqx{f(Z^x_{\log(n/m)})}}=0,\n
\end{align}
where $\E[\,\cdot\,|\,X_m=x]$ denotes the expectation for the process $(X_n)_{n\ge m}$ started from $X_m=x$ at round $m$.
\item[(ii)] (Convergence in distribution)
Let $\Zinf$ be a random variable following the limit distribution $\pi$ in Theorem~\ref{thm_limit}.
Then $X_n\dto\Zinf$ as $n\to\infty$.
\end{enumerate}
\end{lemma2}

In addition, recall that the limit process $Z$ has the jump rate $1/(cz^2)$ and the jumps $z\mapsto z+c\,\ell z^2$ with $\ell\sim F_2$ on $[0,1]$.
For $x>0$, let $Z^x$ denote the limit process started from $x$,
and for $m\le n$ and $x\in\bbR$, let $\E[\,\cdot\,|\,X_m=x]$ denote the expectation for the process $(X_k)_{k\ge m}$ started from $X_m=x$ at round $m$.

\subsection{Proof of Theorem~\ref{thm_conv}(i)}\label{sec_gconv_i}
We couple the process $X_n$ with the limit process $Z$ step by step on a compact interval,
and bound the probability of leaving the interval separately.
For $k\ge 2$, define the time step size $\delta_k$ by
\begin{align}
\delta_k:=\log\frac{k}{k-1},\label{gc_deltak}
\end{align}
since we will approximate $X_k-X_{k-1}$ by $Z_{t+\delta_k}-Z_t$ for $t=\log(k-1)$.

\paragraph{Exit probabilities.}
The first lemma bounds the probability that $X_k$ leaves a compact interval.
The corresponding probability for $Z$ is $p^{\mathrm{exit}}_Z$ in Corollary~\ref{cor_z_exit}.

\begin{lemma}\label{lem_g_exit}
Fix $0<a<b$ and $S>0$. For $m\in\bbN$ and $0<a'<b'$, let
\begin{align}
p^{\mathrm{exit}}_{X,m}(a',b'):=\sup_{x\in[a,b]}\sup_{n\le\e^Sm}\Pr[\exists k\in[m,n]: X_k\notin[a',b']\,|\,X_m=x].\label{gc_pexit_X}
\end{align}
Then $\limsup_{m\to\infty}p^{\mathrm{exit}}_{X,m}(a',b')\to 0$ as $a'\downarrow 0$ and $b'\uparrow\infty$.
\end{lemma}
\begin{proof}
Fix $q>0$, and let $b_q:=\sup_{z>0}\{-q\gap z^{-q-1}+C_qz^{-q}\}<\infty$ with $C_q$ in \eqref{gc_Cq} of Lemma~\ref{lem_g_drift_q}.
Let $0<a'<a$ and $b'>b$, and fix $m$, $x\in[a,b]$ and $n\le\e^Sm$.

Let $\tau_+$ and $\tau_-$ be the first times $k>m$ at which $X_k>b'$ and $X_k<a'$, respectively, and we define the stopping time $\tau$ by $\tau:=\tau_+\wedge\tau_-\wedge n$.
Then $X_{k-1}\in[a',b']$ holds when $m<k\le\tau$.
This also implies that there exists $m_{\mathrm{exit}}$ depending only on $a'$ and $c$ such that,
for $m\ge m_{\mathrm{exit}}$, $Y_k=\sqrt{c/k}\,(k-1)X_{k-1}\ge 1$ holds when $m<k\le\tau$.
For such $k$,
\begin{align}
\E[X_k^{-q}\,|\,\calF_{k-1}]
&\le X_{k-1}^{-q}+\frac{1}{k}\pax{-q\gap X_{k-1}^{-q-1}+C_qX_{k-1}^{-q}}
\qquad\pax{\mbox{by Lemma~\ref{lem_g_drift_q}}}\n\\
&\le X_{k-1}^{-q}+\frac{b_q}{k}\qquad\pax{\mbox{by the definition of }b_q},\n
\end{align}
and Lemma~\ref{lem_g_basic}(ii) gives $X_k\ge X_{k-1}/2>0$.
Hence $X_{k\wedge\tau}^{-q}-b_q\sum_{j=m+1}^{k\wedge\tau}1/j$ is a supermartingale,
and $X_\tau^{-q}>(a')^{-q}$ on $\{\tau=\tau_-\}$.
Note also that, for $n\le\e^Sm$,
\begin{align}
\sum_{j=m+1}^n\frac{1}{j}\le\log\frac{n}{m}+1\le S+1.\label{gc_exit_harmonic}
\end{align}
Therefore
\begin{align}
\Pr[\tau=\tau_-]
&\le\Pr\sqx{X_\tau^{-q}>(a')^{-q}}\n\\
&\le (a')^q\E[X_\tau^{-q}]\qquad\pax{\mbox{by Markov's inequality}}\n\\
&\le (a')^q\pax{X_m^{-q}+b_q\E\sqx{\sum_{j=m+1}^\tau\frac{1}{j}}}\n\\
&\qquad\qquad\pax{\mbox{by the optional stopping theorem (Proposition~\ref{t7_prop_optional})}}\n\\
&\le (a')^q\pax{a^{-q}+b_q(S+1)}\qquad\pax{\mbox{by $X_m=x\in[a,b]$ and \eqref{gc_exit_harmonic}}}.\label{gc_exit_minus}
\end{align}
Similarly, when $k-1<\tau$ (which is an $\calF_{k-1}$-measurable event),
\begin{align}
\E[X_k\,|\,\calF_{k-1}]&=\pax{1-\frac{1}{k}}X_{k-1}+\frac{\gap}{k}\qquad\pax{\mbox{by \eqref{gc_recursion} and \eqref{gc_xi_mean}}}\n\\
&\le X_{k-1}+\frac{\gap}{k}\qquad\pax{\mbox{by }X_{k-1}\ge a'>0},\n
\end{align}
so that $X_{k\wedge\tau}-\gap\sum_{j=m+1}^{k\wedge\tau}1/j$ is a supermartingale.
Therefore, in the same way as \eqref{gc_exit_minus},
\begin{align}
\Pr[\tau=\tau_+]
&\le\frac{\E[X_\tau]}{b'}\qquad\pax{\mbox{by }X_\tau\ge 0\mbox{ and }X_\tau>b'\mbox{ on }\{\tau=\tau_+\}}\n\\
&\le\frac{1}{b'}\pax{x+\gap\E\sqx{\sum_{j=m+1}^\tau\frac{1}{j}}}
\qquad\pax{\mbox{by the optional stopping theorem}}\n\\
&\le\frac{b+\gap(S+1)}{b'}\qquad\pax{\mbox{by }x\le b\mbox{ and \eqref{gc_exit_harmonic}}}.\label{gc_exit_plus}
\end{align}
Combining \eqref{gc_exit_minus} and \eqref{gc_exit_plus}, we obtain, for all $m\ge m_{\mathrm{exit}}$,
\begin{align}
p^{\mathrm{exit}}_{X,m}(a',b')\le(a')^q\pax{a^{-q}+b_q(S+1)}+\frac{b+\gap(S+1)}{b'},\n
\end{align}
where $m_{\mathrm{exit}}$ depends on $a'$ and $b'$ but the right-hand side does not depend on $m$.
Since the right-hand side tends to $0$ as $a'\downarrow 0$ and $b'\uparrow\infty$, we obtain the claim.
\end{proof}

\paragraph{One-step coupling.}
The next lemma couples one step of $X_k$ with the limit process $Z$ over the time interval of length $\delta_k$.

\begin{lemma}\label{lem_g_coupling}
Fix a compact interval $I=[a',b']\subset(0,\infty)$.
There exist constants $k_I$ and $C_I$ such that, for all $k\ge k_I$,
there is a coupling of $X_k$ and $Z_{\delta_k}$ given $X_{k-1}$ and $Z_0$ such that $X_{k-1},Z_0\in I$,
and an event $F_k$ such that the following hold.
\begin{enumerate}
\item[(i)] $\Pr[F_k\,|\,X_{k-1},Z_0]\le\frac{C_I}{k}(|X_{k-1}-Z_0|+k^{-1/2})$.
\item[(ii)] On $F_k^c$, $X_k-Z_{\delta_k}=(1-\frac{1}{k})(X_{k-1}-Z_0)+\xi_k+R_k$,
where $\E[\xi_k\,|\,X_{k-1},Z_0]=0$, $|\xi_k|\le 1/k$,
and $\E[|R_k|\,|\,X_{k-1},Z_0]\le\frac{C_I}{k}(|X_{k-1}-Z_0|+k^{-1/2})$.
\end{enumerate}
\end{lemma}
Here, $\xi_k$ is a zero-mean noise corresponding to the randomness of the loss of the optimal arm, and $R_k$ is the small residual term.
$F_k$ corresponds to the failure of the coupling, which is specified in the proof.

\begin{proof}
We work conditionally on $X_{k-1}$ and $Z_0$ with $X_{k-1},Z_0\in I$,
and write $x:=X_{k-1}$ and $z:=Z_0$.

\emph{Construction.}
Let $U$ be a uniform random variable on $[0,1]$ shared by the two processes.
The process $X_k$ pulls the suboptimal arm, which we call a jump of $X$, if and only if $U\le p_k$.
The process $Z$ makes its first jump in $t\in[0,\delta_k]$ if and only if $U\le p^{\mathrm{jump}}_Z:=1-\e^{-\Lambda_{\delta_k}(z)}$,
where $\Lambda_{\delta_k}(z)=\int_0^{\delta_k}(c\,\gamma_r(z)^2)^{-1}\rd r$ as in \eqref{Lambda},
and in this case the jump time is determined from $U$ by the inverse transform of the distribution of the first jump time.
When jumps occur for both $X$ and $Z$, the same loss $\ell\sim F_2$ is used for
$\ell_{k,2}$ for $X$ and for the jump $z\mapsto z+c\,\ell z^2$ of $Z$,
and the evolution of $Z$ from its first jump up to time $\delta_k$ is generated by independent randomness.

By this construction, the marginal distributions of $X_k$ and $(Z_t)_{t\in[0,\delta_k]}$
coincide with their conditional distributions given $X_{k-1}=x$ and $Z_0=z$, respectively.
Let $F_k$ be the event that exactly one of $X$ and $Z$ jumps, or $Z$ jumps more than once in $t\in[0,\delta_k]$.

In this proof, we use $O(\cdot)$ to express the order with respect to $k$,
while allowing the dependence on $I$ (and the global parameters $c$ and $\mu_1$).
More formally, we write $f(k)=O(g(k))$ if there exists a constant $C$ depending only on $I$, $c$ and $\mu_1$
such that $|f(k)|\le C\,g(k)$ for all $x,z\in I$.

(i)
Let $k':=k-1$, so that $Y_k=\sqrt{c/(k'+1)}\,k'x$ and $\delta_k=\log\frac{k'+1}{k'}\in[1/(k'+1),1/k']$.
Since $\psi(p_k)=Y_k\ge 0$, Lemma~\ref{lem_g_basic}(i) gives
\begin{align}
p_k&\le(\psi(p_k)+1)^{-2}\n\\
&=(Y_k+1)^{-2}\qquad\pax{\mbox{by }p_k=\psi^{-1}(Y_k)}\n\\
&\le Y_k^{-2}\n\\
&=\frac{k'+1}{ck'^2x^2}\qquad\pax{\mbox{by }Y_k=\sqrt{c/(k'+1)}\,k'x}\n\\
&=\frac{1}{ck'x^2}\pax{1+\frac{1}{k'}}.\label{gcp_p_upper}
\end{align}
Similarly,
\begin{align}
p_k&\ge(\psi(p_k)+\sqrt{2})^{-2}\n\\
&=(Y_k+\sqrt{2})^{-2}\qquad\pax{\mbox{by }p_k=\psi^{-1}(Y_k)}\n\\
&\ge(\sqrt{ck'}\,x+\sqrt{2})^{-2}\qquad\pax{\mbox{by }Y_k=\sqrt{c/(k'+1)}\,k'x\le\sqrt{ck'}\,x}\n\\
&=\frac{1}{ck'x^2}\pax{1+\frac{\sqrt{2}}{\sqrt{ck'}\,x}}^{-2}\n\\
&\ge\frac{1}{ck'x^2}\pax{1-\frac{2\sqrt{2}}{\sqrt{ck'}\,x}}\qquad\pax{\mbox{by }(1+u)^{-2}\ge 1-2u\mbox{ for }u\ge 0}.\label{gcp_p_lower}
\end{align}
Next we evaluate $p^{\mathrm{jump}}_Z$.
Note that $\gamma_r(z)\in[z-(z+\mu_1)/k',\,z]$ for $r\le\delta_k$,
and $z-(z+\mu_1)/k'>0$ for sufficiently large $k$ since $z\in I$.
Then
\begin{align}
\Lambda_{\delta_k}(z)
&=\int_0^{\delta_k}\frac{\rd r}{c\,\gamma_r(z)^2}\n\\
&\ge\frac{\delta_k}{cz^2}\qquad\pax{\mbox{by }\gamma_r(z)\le z}\n\\
&\ge\frac{1}{c(k'+1)z^2}\qquad\pax{\mbox{by }\delta_k\ge 1/(k'+1)}\n\\
&\ge\frac{1}{ck'z^2}-\frac{1}{ck'^2z^2}\qquad\pax{\mbox{by }\frac{1}{k'+1}=\frac{1}{k'}-\frac{1}{k'(k'+1)}}\label{gcp_Lambda_lower}
\end{align}
and, for sufficiently large $k$,
\begin{align}
\Lambda_{\delta_k}(z)
&\le\frac{\delta_k}{c(z-(z+\mu_1)/k')^2}\qquad\pax{\mbox{by }\gamma_r(z)\ge z-(z+\mu_1)/k'>0}\n\\
&\le\frac{1}{ck'(z-(z+\mu_1)/k')^2}\qquad\pax{\mbox{by }\delta_k\le 1/k'}\n\\
&=\frac{1}{ck'z^2}\pax{1-\frac{1+\mu_1/z}{k'}}^{-2}\n\\
&\le\frac{1}{ck'z^2}\pax{1+O\pax{\frac{1}{k'}}}\qquad\pax{\mbox{by }z\ge a'}\n\\
&\le\frac{1}{ck'z^2}+O\pax{\frac{1}{k'^2}}\qquad\pax{\mbox{by }z\ge a'}.\label{gcp_Lambda_upper}
\end{align}
Therefore, since $p^{\mathrm{jump}}_Z=1-\e^{-\Lambda_{\delta_k}(z)}$,
\begin{align}
p^{\mathrm{jump}}_Z
&\le\Lambda_{\delta_k}(z)\qquad\pax{\mbox{by }1-\e^{-y}\le y}\n\\
&\le\frac{1}{ck'z^2}+O\pax{\frac{1}{k'^2}}\qquad\pax{\mbox{by \eqref{gcp_Lambda_upper}}}\n
\end{align}
and
\begin{align}
p^{\mathrm{jump}}_Z
&\ge\Lambda_{\delta_k}(z)-\frac{\Lambda_{\delta_k}(z)^2}{2}\qquad\pax{\mbox{by }1-\e^{-y}\ge y-\frac{y^2}{2}\mbox{ for }y\ge 0}\n\\
&\ge\frac{1}{ck'z^2}-\frac{1}{ck'^2z^2}-\frac{1}{2}\pax{\frac{1}{ck'z^2}+O\pax{\frac{1}{k'^2}}}^2\qquad\pax{\mbox{by \eqref{gcp_Lambda_lower} and \eqref{gcp_Lambda_upper}}}\n\\
&\ge\frac{1}{ck'z^2}-O\pax{\frac{1}{k'^2}}\qquad\pax{\mbox{by }z\ge a'}.\n
\end{align}
Combining these bounds, we obtain
\begin{align}
p^{\mathrm{jump}}_Z-\frac{1}{ck'z^2}=O\pax{\frac{1}{k'^2}}.\label{gcp_pi}
\end{align}
Therefore
\begin{align}
\lefteqn{\Pr[\mbox{exactly one of $X$ and $Z$ jumps}]}\n\\
&=\Pr\sqx{U\in\left(\min\{p_k,p^{\mathrm{jump}}_Z\},\,\max\{p_k,p^{\mathrm{jump}}_Z\}\right]}\n\\
&=|p_k-p^{\mathrm{jump}}_Z|\n\\
&\le\abx{p_k-\frac{1}{ck'x^2}}+\frac{1}{k'}\abx{\frac{1}{cx^2}-\frac{1}{cz^2}}+\abx{\frac{1}{ck'z^2}-p^{\mathrm{jump}}_Z}\n\\
&\le\frac{1}{ck'x^2}\max\brx{\frac{2\sqrt{2}}{\sqrt{ck'}\,x},\frac{1}{k'}}+\frac{1}{k'}\abx{\frac{1}{cx^2}-\frac{1}{cz^2}}+O\pax{\frac{1}{k'^2}}\n\\
&\qquad\qquad\pax{\mbox{by \eqref{gcp_p_upper}, \eqref{gcp_p_lower} and \eqref{gcp_pi}}}\n\\
&\le\frac{1}{ck'x^2}\max\brx{\frac{2\sqrt{2}}{\sqrt{ck'}\,x},\frac{1}{k'}}+\frac{2b'|x-z|}{ck'(a')^4}+O\pax{\frac{1}{k'^2}}\n\\
&\qquad\qquad\pax{\mbox{by an elementary calculation}}\n\\
&=O\pax{\frac{1}{k'}\pax{|x-z|+k'^{-1/2}}}\qquad\pax{\mbox{by }x\ge a'}\n\\
&=O\pax{\frac{1}{k}\pax{|x-z|+k^{-1/2}}}\qquad\pax{\mbox{by }k\le 2k'}.\n
\end{align}
For sufficiently large $k$, $Z$ stays above $a'/2$ on $[0,\delta_k]$,
since $Z$ starts from $Z_0=z\ge a'$ and a jump never decreases $Z_t$,
so that its jump rate is at most $4/(c(a')^2)$ there.
Hence the first jump of $Z$, and the second jump given the first,
each occur within time $\delta_k$ with probability at most $1-\e^{-4\delta_k/(c(a')^2)}\le 4\delta_k/(c(a')^2)$.
Therefore
\begin{align}
\Pr[\mbox{$Z$ jumps more than once in $t\in[0,\delta_k]$}]
&\le\pax{\frac{4\delta_k}{c(a')^2}}^2\n\\
&\le\frac{16}{c^2(a')^4k'^2}\qquad\pax{\mbox{by }\delta_k\le 1/k'}\n\\
&=O\pax{\frac{1}{k^2}}\qquad\pax{\mbox{by }k\le 2k'}.\n
\end{align}
Since $F_k$ is the union of the two events bounded above,
(i) holds for a constant $C_I$ depending only on $I$.

(ii)
We decompose the event $F_k^c$ into the two events
\begin{align}
G_{k,1}&:=\{\mbox{neither of $X$ and $Z$ jumps}\},\n\\
G_{k,2}&:=\{\mbox{$X$ jumps and $Z$ jumps exactly once in $t\in[0,\delta_k]$}\}.\n
\end{align}
On $F_k$, we set $R_k:=0$.
On $G_{k,1}$, we have $X_k=x(1-\frac{1}{k})-\frac{\ell_{k,1}}{k(1-p_k)}$ by \eqref{gc_recursion},
and $Z_{\delta_k}=\gamma_{\delta_k}(z)=z(1-\frac{1}{k})-\frac{\mu_1}{k}$ by the flow $\gamma_s(z)=-\mu_1+(z+\mu_1)\e^{-s}$ and $\e^{-\delta_k}=1-\frac{1}{k}$.
Then, on $G_{k,1}$,
\begin{align}
X_k-Z_{\delta_k}=\pax{1-\frac{1}{k}}(x-z)-\frac{\ell_{k,1}-\mu_1}{k}-\frac{\ell_{k,1}p_k}{k(1-p_k)}.\n
\end{align}
Let $\xi_k:=-\id[G_{k,1}](\ell_{k,1}-\mu_1)/k$, which has conditional mean zero
since $\ell_{k,1}$ is independent of $U$ (and hence independent of $G_{k,1}$),
and let $R_k:=-\frac{\ell_{k,1}p_k}{k(1-p_k)}$ on $G_{k,1}$.
Recalling that $p_k\le 1/2$ since $Y_k\ge 0$ by $X_{k-1}=x\ge a'>0$, we have, on $G_{k,1}$,
\begin{align}
|R_k|&=\frac{\ell_{k,1}p_k}{k(1-p_k)}\n\\
&\le\frac{2p_k}{k}\qquad\pax{\mbox{by }\ell_{k,1}\le 1\mbox{ and }p_k\le 1/2}\n\\
&\le\frac{2}{ckk'x^2}\pax{1+\frac{1}{k'}}\qquad\pax{\mbox{by \eqref{gcp_p_upper}}}\n\\
&\le\frac{8}{ck^2(a')^2}\qquad\pax{\mbox{by }x\ge a',\ k'\ge 1\mbox{ and }k\le 2k'}.\label{gcp_iota1}
\end{align}
On $G_{k,2}=\{\mbox{$X$ jumps and $Z$ jumps exactly once in $t\in[0,\delta_k]$}\}$, let $\xi_k:=0$ and $R_k:=X_k-Z_{\delta_k}-(1-\frac{1}{k})(x-z)$.
Since $X_k=(1-\frac{1}{k})x+\frac{\ell}{kp_k}$ on $G_{k,2}$ by \eqref{gc_recursion}, we have, on $G_{k,2}$,
\begin{align}
\abx{X_k-(x+c\,\ell x^2)}
&\le\frac{x}{k}+\ell\abx{\frac{1}{kp_k}-cx^2}\n\\
&\le\frac{x}{k}+\ell\max\brx{cx^2-\frac{ck'x^2}{k(1+1/k')},\ \frac{ck'x^2}{k}\pax{1-\frac{2\sqrt{2}}{\sqrt{ck'}\,x}}^{-1}-cx^2}\n\\
&\qquad\qquad\pax{\mbox{by \eqref{gcp_p_upper} and \eqref{gcp_p_lower}}}\n\\
&=\frac{x}{k}+\ell\max\brx{O\pax{\frac{1}{k}},\ O\pax{\frac{1}{\sqrt{k}}}}\n\\
&=O(k^{-1/2})\qquad\pax{\mbox{by }\ell\le 1\mbox{ and }x\in I}.\label{gcp_X_jump}
\end{align}
Let $\tau\in[0,\delta_k]$ be the jump time of $Z$ on $G_{k,2}$, so that $Z_{\delta_k}=\gamma_{\delta_k-\tau}(\gamma_\tau(z)+c\,\ell\gamma_\tau(z)^2)$.
By the same argument as \eqref{dG} in the proof of Theorem~\ref{thm_limit}, this is decreasing in $\tau$.
Hence
\begin{align}
Z_{\delta_k}&\ge\gamma_0\pax{\gamma_{\delta_k}(z)+c\,\ell\gamma_{\delta_k}(z)^2}=\gamma_{\delta_k}(z)+c\,\ell\gamma_{\delta_k}(z)^2,\n\\
Z_{\delta_k}&\le\gamma_{\delta_k}\pax{\gamma_0(z)+c\,\ell\gamma_0(z)^2}=\gamma_{\delta_k}(z+c\,\ell z^2)\n\\
&\le z+c\,\ell z^2.\label{gcp_Z_range}
\end{align}
Therefore, on $G_{k,2}$,
\begin{align}
\abx{Z_{\delta_k}-(z+c\,\ell z^2)}
&\le z+c\,\ell z^2-\gamma_{\delta_k}(z)-c\,\ell\gamma_{\delta_k}(z)^2\qquad\pax{\mbox{by \eqref{gcp_Z_range}}}\n\\
&=\pax{z-\gamma_{\delta_k}(z)}+c\,\ell\pax{z^2-\gamma_{\delta_k}(z)^2}\n\\
&=\pax{z-\gamma_{\delta_k}(z)}\pax{1+c\,\ell\pax{z+\gamma_{\delta_k}(z)}}\n\\
&=\frac{z+\mu_1}{k}\pax{1+c\,\ell\pax{2z-\frac{z+\mu_1}{k}}}\qquad\pax{\mbox{by }\gamma_{\delta_k}(z)=z\pax{1-\frac{1}{k}}-\frac{\mu_1}{k}}\n\\
&=O\pax{\frac{1}{k}}\qquad\pax{\mbox{by }\ell\le 1\mbox{ and }z\in I}.\label{gcp_Z_jump}
\end{align}
Hence, on $G_{k,2}$,
\begin{align}
|R_k|
&=\abx{\pax{X_k-(x+c\,\ell x^2)}-\pax{Z_{\delta_k}-(z+c\,\ell z^2)}+\frac{x-z}{k}+c\,\ell\pax{x^2-z^2}}\n\\
&\le\abx{X_k-(x+c\,\ell x^2)}+\abx{Z_{\delta_k}-(z+c\,\ell z^2)}+\frac{|x-z|}{k}+c\,\ell\abx{x^2-z^2}\n\\
&\le O(k^{-1/2})+O\pax{\frac{1}{k}}+\frac{|x-z|}{k}+2cb'|x-z|\n\\
&\qquad\qquad\pax{\mbox{by \eqref{gcp_X_jump}, \eqref{gcp_Z_jump} and }x,z\le b'}\n\\
&=O\pax{|x-z|+k^{-1/2}}.\label{gcp_iota2}
\end{align}
Since $G_{k,2}=\{\mbox{$X$ jumps and $Z$ jumps exactly once in $t\in[0,\delta_k]$}\}\subset\{U\le p_k\}$, we have
\begin{align}
\Pr[G_{k,2}\,|\,X_{k-1},Z_0]
&\le p_k\n\\
&\le\frac{1}{ck'x^2}\pax{1+\frac{1}{k'}}\qquad\pax{\mbox{by \eqref{gcp_p_upper}}}\n\\
&\le\frac{4}{ck(a')^2}\qquad\pax{\mbox{by }x\ge a',\ k'\ge 1\mbox{ and }k\le 2k'}.\label{gcp_both}
\end{align}
Therefore
\begin{align}
\E[|R_k|\,|\,X_{k-1},Z_0]
&=\E[|R_k|\id[G_{k,1}]\,|\,X_{k-1},Z_0]+\E[|R_k|\id[G_{k,2}]\,|\,X_{k-1},Z_0]\n\\
&\le\frac{8}{ck^2(a')^2}+\frac{4}{ck(a')^2}\cdot O\pax{|x-z|+k^{-1/2}}
\qquad\pax{\mbox{by \eqref{gcp_iota1}, \eqref{gcp_iota2} and \eqref{gcp_both}}}\n\\
&=O\pax{\frac{1}{k}\pax{|x-z|+k^{-1/2}}},\n
\end{align}
so that (ii) holds for a constant $C_I$ depending only on $I$.
Taking the larger of the constants $C_I$ for (i) and (ii), we obtain the claim.
\end{proof}

\paragraph{Proof of Theorem~\ref{thm_conv}(i).}
Fix $0<a<b$, $S>0$ and a bounded function $f$ with Lipschitz constant $L_f$, and take $0<a'<a$, $b'>b$ and $I:=[a',b']$.
Let $k_I$ and $C_I$ be the constants in Lemma~\ref{lem_g_coupling} for this $I$.
For $m\ge k_I$, $x\in[a,b]$ and $n$ with $0\le\log(n/m)\le S$,
start both processes from $X_m=Z_0=x$ and
apply the coupling of Lemma~\ref{lem_g_coupling} for $k=m+1,\dots,n$
to $X_k$ and $\tilde Z_k:=Z_{\log(k/m)}$, using the Markov property of $Z$ and $\log(k/m)-\log((k-1)/m)=\delta_k$.
Let $\tau$ be the first $k$ at which the coupling fails or $X_k\notin I$ or $\tilde Z_k\notin I$.
For $k<\tau$, recursively applying Lemma~\ref{lem_g_coupling}(ii) with $X_m-\tilde Z_m=0$ gives
\begin{align}
k(X_k-\tilde Z_k)=N_k+\sum_{j=m+1}^kjR_j\id[\tau\ge j],\qquad N_k:=\sum_{j=m+1}^kj\xi_j\id[\tau\ge j].\label{gc_decomp}
\end{align}
Since $\id[\tau\ge j]$ is determined before step $j$ and $|\xi_j|\le 1/j$, $(N_k)$ is a martingale with increments bounded by $1$, and hence
\begin{align}
\E\sqx{\max_{m\le k\le n}|N_k|}
&\le 2\sqrt{n-m}\qquad\pax{\mbox{by Doob's inequality (Proposition~\ref{t7_prop_doob})}}\n\\
&\le 2\e^{S/2}\sqrt{m}\qquad\pax{\mbox{by }n\le\e^Sm}.\label{gc_doob}
\end{align}
Let $D_k:=\E[\max_{m\le j\le k}|X_j-\tilde Z_j|\id[\tau>j]]$ and $\alpha_m:=(2\e^{S/2}+C_I\e^S)m^{-1/2}$.
Then
\begin{align}
D_k&\le\frac{1}{m}\pax{\E\sqx{\max_{m\le j\le k}|N_j|}+\sum_{j=m+1}^kj\,\E\sqx{|R_j|\id[\tau\ge j]}}\n\\
&\qquad\qquad\pax{\mbox{by \eqref{gc_decomp} and }1/j\le 1/m\mbox{ for }j\ge m}\n\\
&\le\frac{1}{m}\pax{2\e^{S/2}\sqrt{m}+\sum_{j=m+1}^kj\,\E\sqx{|R_j|\id[\tau\ge j]}}\qquad\pax{\mbox{by \eqref{gc_doob}}}\n\\
&\le\frac{1}{m}\pax{2\e^{S/2}\sqrt{m}+\sum_{j=m+1}^kC_I\,\E\sqx{\pax{|X_{j-1}-\tilde Z_{j-1}|+j^{-1/2}}\id[\tau\ge j]}}\n\\
&\qquad\qquad\pax{\mbox{by Lemma~\ref{lem_g_coupling}(ii)}}\n\\
&\le\frac{1}{m}\pax{2\e^{S/2}\sqrt{m}+\sum_{j=m+1}^kC_I\pax{D_{j-1}+j^{-1/2}}}\qquad\pax{\mbox{by the definition of }D_{j-1}}\n\\
&\le\frac{1}{m}\pax{2\e^{S/2}\sqrt{m}+C_I\e^S\sqrt{m}+C_I\sum_{j=m+1}^kD_{j-1}}\n\\
&\qquad\qquad\pax{\mbox{by }\sum_{j=m+1}^nj^{-1/2}\le(n-m)m^{-1/2}\le\e^S\sqrt{m}}\n\\
&=\alpha_m+\frac{C_I}{m}\sum_{j=m+1}^kD_{j-1}\qquad\pax{\mbox{by the definition of }\alpha_m}.\n
\end{align}
Therefore
\begin{align}
D_n&\le\alpha_m\pax{1+\frac{C_I}{m}}^{n-m}\n\\
&\qquad\qquad\pax{\mbox{by the discrete Gronwall inequality (Proposition~\ref{t7_prop_gronwall})}}\n\\
&\le\alpha_m\e^{C_I\e^S}\qquad\pax{\mbox{by }1+y\le\e^y\mbox{ and }n-m\le\e^Sm}\n\\
&=O(m^{-1/2}).\label{gc_Dn}
\end{align}
The probability that the coupling fails before $\tau$ is evaluated as
\begin{align}
\Pr\sqx{\bigcup_{k=m+1}^n\pax{F_k\cap\{\tau\ge k\}}}
&\le\sum_{k=m+1}^n\Pr\sqx{F_k\cap\{\tau\ge k\}}\qquad\pax{\mbox{by the union bound}}\n\\
&\le\sum_{k=m+1}^n\frac{C_I}{k}\E\sqx{\pax{|X_{k-1}-\tilde Z_{k-1}|+k^{-1/2}}\id[\tau\ge k]}\n\\
&\qquad\qquad\pax{\mbox{by Lemma~\ref{lem_g_coupling}(i)}}\n\\
&\le\sum_{k=m+1}^n\frac{C_I}{k}\pax{D_n+m^{-1/2}}\n\\
&\qquad\qquad\pax{\mbox{by the definition of $D_n$ and }k>m}\n\\
&\le C_I\e^S\pax{D_n+m^{-1/2}}\qquad\pax{\mbox{by }\sum_{k=m+1}^n\frac{1}{k}\le\e^S}\n\\
&=O(m^{-1/2})\qquad\pax{\mbox{by \eqref{gc_Dn}}}.\label{gc_fail}
\end{align}
Moreover, the probabilities that $X_k$ and $\tilde Z_k$ leave $I$ are at most $p^{\mathrm{exit}}_{X,m}(a',b')$ in \eqref{gc_pexit_X} of Lemma~\ref{lem_g_exit}
and $p^{\mathrm{exit}}_Z(a',b')$ in \eqref{p_exit} of Corollary~\ref{cor_z_exit}, respectively.
Since $\tilde Z_n$ has the same distribution as $Z^x_{\log(n/m)}$, \eqref{gc_Dn} and \eqref{gc_fail} give
\begin{align}
\lefteqn{\abx{\E[f(X_n)\,|\,X_m=x]-\E[f(Z^x_{\log(n/m)})]}}\nn
&\le L_fD_n+2\normx{f}_\infty\pax{O(m^{-1/2})+p^{\mathrm{exit}}_{X,m}(a',b')+p^{\mathrm{exit}}_Z(a',b')}.\n
\end{align}
The right-hand side does not depend on $x\in[a,b]$ and $n$.
Letting $m\to\infty$ and then $a'\downarrow 0$ and $b'\uparrow\infty$,
for which $\limsup_{m\to\infty}p^{\mathrm{exit}}_{X,m}(a',b')\to 0$ by Lemma~\ref{lem_g_exit} and $p^{\mathrm{exit}}_Z(a',b')\to 0$ by Corollary~\ref{cor_z_exit},
we obtain Theorem~\ref{thm_conv}(i).
\hfill\BlackBox

\subsection{Proof of Theorem~\ref{thm_conv}(ii)}\label{sec_gconv_ii}
In this subsection we prove Theorem~\ref{thm_conv}(ii), that is, $X_n\dto\pi$.
We compare $X_n$ with the limit process started from $X_m$ at an earlier round $m\approx n\e^{-S}$,
using Theorem~\ref{thm_conv}(i) and the convergence of the limit process to $\pi$.
For this comparison, we first show that $(X_n)$ is tight on $(0,\infty)$.
For the lower side, we use the following pointwise bound on a negative moment.

\begin{lemma}\label{lem_g_pointwise_moment}
Fix $q\in(0,1]$. Then $\sup_{n\ge 1}\E[X_n^{-q}\id[Y_{n+1}\ge 1]]<\infty$.
\end{lemma}
\begin{proof}
We apply Lemmas~\ref{lem_gz_crossing} and \ref{lem_gz_neg_step} in Section~\ref{sec_zero_general} with this $q$;
the former is applicable since $q\le 1<1+\varepsilon/2$,
where $\varepsilon\in(0,1/2]$ is fixed in Section~\ref{sec_gzero_consequences}.
Since $q\gap z^{-q-1}$ dominates $(C_q+1)z^{-q}$ as $z\downarrow 0$ and both vanish as $z\to\infty$,
\begin{align}
b_q':=\sup_{z>0}\brx{(C_q+1)z^{-q}-q\gap z^{-q-1}}\in[0,\infty),\label{gpm_bq}
\end{align}
where $C_q$ is defined in \eqref{gc_Cq} of Lemma~\ref{lem_g_drift_q}.
Let
\begin{align}
K:=\max\left\{\E\sqx{X_{n_1}^{-q}\id[Y_{n_1+1}\ge 1]},\,b_q'\right\},\qquad
S_n:=\sum_{s=n_1+1}^n(cs)^{q/2}\Pr[Y_s<1\le Y_{s+1}],\n
\end{align}
We show by induction that
\begin{align}
\E\sqx{X_n^{-q}\id[Y_{n+1}\ge 1]}\le K+S_n\qquad\forall n\ge n_1.\label{gpm_induction}
\end{align}
For $n=n_1$, this holds since $S_{n_1}=0$.
Suppose that \eqref{gpm_induction} holds for $n-1\ge n_1$.
Then
\begin{align}
\lefteqn{\E\sqx{X_n^{-q}\id[Y_{n+1}\ge 1]}}\n\\
&\le\E\sqx{\pax{X_{n-1}^{-q}+\frac{1}{n}\pax{-q\gap X_{n-1}^{-q-1}+C_qX_{n-1}^{-q}}}\id[Y_n\ge 1]}\n\\
&\qquad+(cn)^{q/2}\Pr[Y_n<1\le Y_{n+1}]\qquad\pax{\mbox{by \eqref{gz_step} of Lemma~\ref{lem_gz_neg_step}}}\n\\
&\le\pax{1-\frac{1}{n}}\E\sqx{X_{n-1}^{-q}\id[Y_n\ge 1]}+\frac{b_q'}{n}+(cn)^{q/2}\Pr[Y_n<1\le Y_{n+1}]
\qquad\pax{\mbox{by }\eqref{gpm_bq}}\n\\
&\le\pax{1-\frac{1}{n}}(K+S_{n-1})+\frac{K}{n}+(cn)^{q/2}\Pr[Y_n<1\le Y_{n+1}]\n\\
&\qquad\qquad\pax{\mbox{by the induction hypothesis and }b_q'\le K}\n\\
&\le K+S_n\qquad\pax{\mbox{by }S_n=S_{n-1}+(cn)^{q/2}\Pr[Y_n<1\le Y_{n+1}]}.\n
\end{align}
By Lemma~\ref{lem_gz_neg_step}(i), $\E[X_n^{-q}\id[Y_{n+1}\ge 1]]\le(cn)^{q/2}$ for $n\le n_1$, and in particular $K<\infty$.
Since $S_n\le\sum_{s=1}^\infty(cs)^{q/2}\Pr[Y_s<1\le Y_{s+1}]<\infty$ by \eqref{gz_crossing_sum} of Lemma~\ref{lem_gz_crossing},
\eqref{gpm_induction} gives the bound for $n\ge n_1$.
\end{proof}

Using this lemma, we show the tightness of $(X_n)$ on $(0,\infty)$ in the following form.

\begin{lemma}\label{lem_g_tight}
For every $\epsilon>0$, there exist $0<a<b<\infty$ and $n_\epsilon$ such that $\Pr[X_n\in[a,b]]\ge 1-\epsilon$ for all $n\ge n_\epsilon$.
\end{lemma}
\begin{proof}
For the upper side,
\begin{align}
\Pr[X_n>b]&\le\frac{\E[X_n^+]}{b}\qquad\pax{\mbox{by Markov's inequality}}\n\\
&=\frac{\gap+\E[X_n^-]}{b}\qquad\pax{\mbox{by }\E[X_n]=\gap}\n\\
&\le\frac{1}{b}\pax{\gap+\sup_{s\ge 1}\E[X_s^-]},\n
\end{align}
which is at most $\epsilon/3$ for sufficiently large $b$
since $\sup_s\E[X_s^-]<\infty$ by Lemma~\ref{lem_gz_negative_part} in Section~\ref{sec_zero_general}.
For the lower side,
\begin{align}
\Pr[X_n<a]&\le\Pr[Y_{n+1}<1]+\Pr[Y_{n+1}\ge 1,\,X_n<a]\n\\
&=\Pr[Y_{n+1}<1]+\Pr\sqx{X_n^{-1}\id[Y_{n+1}\ge 1]>a^{-1}}\qquad\pax{\mbox{by }X_n>0\mbox{ on }\{Y_{n+1}\ge 1\}}\n\\
&\le\Pr[Y_{n+1}<1]+a\E\sqx{X_n^{-1}\id[Y_{n+1}\ge 1]}\qquad\pax{\mbox{by Markov's inequality}}\n\\
&\le\Pr[Y_{n+1}<1]+a\sup_{s\ge 1}\E\sqx{X_s^{-1}\id[Y_{s+1}\ge 1]}.\n
\end{align}
Here $\Pr[Y_{n+1}<1]\to 0$ by \eqref{gz_tail} of Lemma~\ref{lem_gz_tail} in Section~\ref{sec_zero_general},
and the supremum is finite by Lemma~\ref{lem_g_pointwise_moment} with $q=1$.
Hence $\Pr[X_n<a]\le 2\epsilon/3$ for sufficiently small $a$ and sufficiently large $n$.
\end{proof}

Using Lemma~\ref{lem_g_tight}, we now prove Theorem~\ref{thm_conv}(ii).

\begin{proofof}{Proof of Theorem~\ref{thm_conv}(ii)}
By the portmanteau theorem (Proposition~\ref{t7_prop_portmanteau}), it suffices to show that
\begin{align}
\lim_{n\to\infty}\E[f(X_n)]=\int f\,\rd\pi\qquad\forall f\mbox{ bounded and Lipschitz}.\label{gc2_goal}
\end{align}
Fix a bounded Lipschitz function $f$ with $\normx{f}_\infty>0$ (the case $f\equiv 0$ is trivial), and write $\pi(f):=\int f\,\rd\pi$.
Fix $\epsilon>0$, and take $a,b$ and $n_\epsilon$ as in Lemma~\ref{lem_g_tight}.

We first bound the distance between $\E[f(Z^x_t)]$ and $\pi(f)$ uniformly over $x\in[a,b]$.
Let $\rho\in(0,1)$ and $C(\cdot)$ be as in Theorem~\ref{thm_limit}(i).
Then, for all $t\ge 0$,
\begin{align}
\sup_{x\in[a,b]}\abx{\E[f(Z^x_t)]-\pi(f)}
&=\normx{f}_\infty\sup_{x\in[a,b]}\abx{\E\sqx{\frac{f(Z^x_t)}{\normx{f}_\infty}}-\pi\pax{\frac{f}{\normx{f}_\infty}}}\n\\
&\le\normx{f}_\infty\sup_{x\in[a,b]}\normx{\Pr[Z^x_t\in\cdot\,]-\pi}_1\n\\
&\qquad\qquad\pax{\mbox{by Proposition~\ref{prop_tv}(ii) with $\abx{f/\normx{f}_\infty}\le 1$}}\n\\
&=2\normx{f}_\infty\sup_{x\in[a,b]}\normx{\Pr[Z^x_t\in\cdot\,]-\pi}_{\mathrm{TV}}\n\\
&\qquad\qquad\pax{\mbox{by $\normx{\cdot}_{\mathrm{TV}}=\frac{1}{2}\normx{\cdot}_1$ for probability measures (Appendix~\ref{append_markov})}}\n\\
&\le 2\normx{f}_\infty\sup_{x\in[a,b]}C(x)\,\rho^t\qquad\pax{\mbox{by Theorem~\ref{thm_limit}(i)}}\n\\
&=\normx{f}_\infty C_{a,b}\rho^t,\label{gc2_Z_pi}
\end{align}
where $C_{a,b}:=2\sup_{x\in[a,b]}C(x)$, which is finite since $C(\cdot)$ is continuous on $(0,\infty)$.

Next, fix $S>0$, and, for $n\in\bbN$, let
\begin{align}
m_n:=\ceiling{n\e^{-S}},\qquad t_n:=\log\frac{n}{m_n}.\n
\end{align}
Since $n\e^{-S}\le m_n\le n$ and $m_n<n\e^{-S}+1$, we have $t_n\in[0,S]$ for all $n\in\bbN$, $t_n\to S$ and $m_n\to\infty$ as $n\to\infty$.
The Markov property gives $\E[f(X_n)]=\E[g_n(X_{m_n})]$ with $g_n(x):=\E[f(X_n)\,|\,X_{m_n}=x]$,
which satisfies $|g_n|\le\normx{f}_\infty$.
Then, for all $n$ with $m_n\ge n_\epsilon$,
\begin{align}
\lefteqn{\abx{\E[f(X_n)]-\pi(f)}}\n\\
&\le\E\sqx{\abx{g_n(X_{m_n})-\pi(f)}\id[X_{m_n}\in[a,b]]}+\E\sqx{\abx{g_n(X_{m_n})-\pi(f)}\id[X_{m_n}\notin[a,b]]}\n\\
&\le\sup_{x\in[a,b]}\abx{g_n(x)-\pi(f)}+2\normx{f}_\infty\Pr[X_{m_n}\notin[a,b]]\n\\
&\qquad\qquad\pax{\mbox{by $|g_n|\le\normx{f}_\infty$ and $|\pi(f)|\le\normx{f}_\infty$}}\n\\
&\le\sup_{x\in[a,b]}\abx{g_n(x)-\E[f(Z^x_{t_n})]}+\sup_{x\in[a,b]}\abx{\E[f(Z^x_{t_n})]-\pi(f)}+2\normx{f}_\infty\Pr[X_{m_n}\notin[a,b]]\n\\
&\le\sup_{x\in[a,b]}\abx{g_n(x)-\E[f(Z^x_{t_n})]}+\normx{f}_\infty C_{a,b}\rho^{t_n}+2\normx{f}_\infty\epsilon\n\\
&\qquad\qquad\pax{\mbox{by \eqref{gc2_Z_pi} and Lemma~\ref{lem_g_tight} with $m_n\ge n_\epsilon$}}.\label{gc2_split}
\end{align}
Here the first term tends to $0$ as $n\to\infty$ by Theorem~\ref{thm_conv}(i) with $m:=m_n$,
since $\log(n/m_n)=t_n\in[0,S]$ and $m_n\to\infty$,
and $\rho^{t_n}\to\rho^S$ since $t_n\to S$.
Therefore, by \eqref{gc2_split},
\begin{align}
\limsup_{n\to\infty}\abx{\E[f(X_n)]-\pi(f)}\le\normx{f}_\infty\pax{C_{a,b}\rho^S+2\epsilon}.\n
\end{align}
Since $a$ and $b$ depend only on $\epsilon$, letting $S\to\infty$ and then $\epsilon\to 0$ gives \eqref{gc2_goal}.
\end{proofof}

%% file: 6_regret.tex
\section{Proof of Theorem~\ref{thm_regret}}\label{sec_regret}
In this section we prove Theorem~\ref{thm_regret}, the asymptotic form of the regret.
By \eqref{regret_p}, it suffices to evaluate $\sum_{n=1}^N\E[p_{n+1}]$.
We split each term according to whether $X_n\ge 2/\sqrt{cn}$.
On this event, $n\,p_{n+1}$ is close to $1/(cX_n^2)$,
and Theorem~\ref{thm_conv}(ii) and Theorem~\ref{thm_zero}(ii) show that its logarithmic average converges to $\E[1/(c\Zinf^2)]$.
The remaining rounds contribute only $O(1)$ by Theorem~\ref{thm_zero}(i).

\paragraph{Proof of Theorem~\ref{thm_regret}.}
Let
\begin{align}
A_n:=\brx{X_n\ge\frac{2}{\sqrt{cn}}}.\n
\end{align}
Recall that $p_{n+1}=\psi^{-1}(Y_{n+1})$ with $Y_{n+1}=\sqrt{c/(n+1)}\,nX_n$ by \eqref{gc_notation}.
Since $n/\sqrt{n+1}\ge\sqrt{n/2}$, we have, on $A_n$,
\begin{align}
Y_{n+1}\ge\sqrt{\frac{cn}{2}}\,X_n\ge\sqrt{2}.\label{gr_Y_lower}
\end{align}

We first show that $p_{n+1}$ is close to $1/(cnX_n^2)$ on $A_n$.
Since $Y_{n+1}\ge 0$ on $A_n$, Lemma~\ref{lem_g_basic}(i) gives $(Y_{n+1}+\sqrt{2})^{-2}\le p_{n+1}\le(Y_{n+1}+1)^{-2}$ there.
Therefore, on $A_n$,
\begin{align}
p_{n+1}
&\le\frac{1}{Y_{n+1}^2}\n\\
&=\frac{n+1}{cn^2X_n^2}\qquad\pax{\mbox{by }Y_{n+1}=\sqrt{c/(n+1)}\,nX_n}\n\\
&=\pax{1+\frac{1}{n}}\frac{1}{cnX_n^2},\label{gr_p_upper}
\end{align}
and
\begin{align}
p_{n+1}
&\ge\frac{1}{(Y_{n+1}+\sqrt{2})^2}\n\\
&=\frac{1}{Y_{n+1}^2}\pax{1+\frac{\sqrt{2}}{Y_{n+1}}}^{-2}\n\\
&\ge\frac{1}{cnX_n^2}\pax{1+\frac{\sqrt{2}}{Y_{n+1}}}^{-2}\qquad\pax{\mbox{by }Y_{n+1}=\sqrt{c/(n+1)}\,nX_n}\n\\
&\ge\frac{1}{cnX_n^2}\pax{1-\frac{2\sqrt{2}}{Y_{n+1}}}\n\\
&\ge\frac{1}{cnX_n^2}\pax{1-\frac{4}{\sqrt{cn}\,X_n}}\qquad\pax{\mbox{by \eqref{gr_Y_lower}}}.\label{gr_p_lower}
\end{align}
Combining \eqref{gr_p_upper} and \eqref{gr_p_lower}, we obtain, on $A_n$,
\begin{align}
\abx{p_{n+1}-\frac{1}{cnX_n^2}}\le\frac{1}{cnX_n^2}\max\brx{\frac{1}{n},\,\frac{4}{\sqrt{cn}\,X_n}}.\label{gr_p_diff}
\end{align}

Next, let $W_n:=n\,p_{n+1}\id[A_n]$. We show that
\begin{align}
W_n\dto\frac{1}{c\Zinf^2},\label{gr_W_conv}
\end{align}
where $\Zinf>0$ a.s.\ since $\Zinf$ follows the limit distribution $\pi$ on $(0,\infty)$ in Theorem~\ref{thm_limit}(i).
By the portmanteau theorem (Proposition~\ref{t7_prop_portmanteau}(b)),
to show \eqref{gr_W_conv}, it suffices to show
\begin{align}
\lim_{n\to\infty}\E[\varphi(W_n)]=\E\sqx{\varphi\pax{\frac{1}{c\Zinf^2}}}\label{gr_W_lip}
\end{align}
for every bounded Lipschitz function $\varphi$ with Lipschitz constant $L_\varphi$.
Fix $a>0$, and let $G_a(x):=1/(c\max\allowbreak\{x,a\}^2)$, which is a bounded continuous function on $\bbR$.
For $n\ge 4/(ca^2)$, we have $\{X_n\ge a\}\subset A_n$,
and hence, on $\{X_n\ge a\}$,
\begin{align}
\abx{W_n-G_a(X_n)}
&=\abx{n\,p_{n+1}-\frac{1}{cX_n^2}}\n\\
&\le\frac{1}{cX_n^2}\max\brx{\frac{1}{n},\,\frac{4}{\sqrt{cn}\,X_n}}\qquad\pax{\mbox{by \eqref{gr_p_diff}}}\n\\
&\le\frac{1}{ca^2}\max\brx{\frac{1}{n},\,\frac{4}{\sqrt{cn}\,a}}=:\eta_n(a)\qquad\pax{\mbox{by }X_n\ge a}.\label{gr_eta}
\end{align}
Therefore, for $n\ge 4/(ca^2)$,
\begin{align}
\lefteqn{\abx{\E[\varphi(W_n)]-\E\sqx{\varphi\pax{\frac{1}{c\Zinf^2}}}}}\n\\
&\le\E\sqx{\abx{\varphi(W_n)-\varphi(G_a(X_n))}}+\abx{\E[\varphi(G_a(X_n))]-\E[\varphi(G_a(\Zinf))]}\n\\
&\qquad+\E\sqx{\abx{\varphi(G_a(\Zinf))-\varphi\pax{\frac{1}{c\Zinf^2}}}}\n\\
&\le\pax{L_\varphi\eta_n(a)+2\normx{\varphi}_\infty\Pr[X_n<a]}+\abx{\E[\varphi(G_a(X_n))]-\E[\varphi(G_a(\Zinf))]}\qquad\pax{\mbox{by \eqref{gr_eta}}}\n\\
&\qquad+2\normx{\varphi}_\infty\Pr[\Zinf<a]\qquad\pax{\mbox{by }G_a(x)=1/(cx^2)\mbox{ for }x\ge a}.\n
\end{align}
As $n\to\infty$, we have $\eta_n(a)\to 0$,
$\limsup_n\Pr[X_n<a]\le\Pr[\Zinf\le a]$ by Theorem~\ref{thm_conv}(ii) and the portmanteau theorem (Proposition~\ref{t7_prop_portmanteau}(c)) with $F=(-\infty,a]$,
and $\E[\varphi(G_a(X_n))]\to\E[\varphi(G_a(\Zinf))]$ by Theorem~\ref{thm_conv}(ii) since $\varphi\circ G_a$ is bounded and continuous.
Therefore
\begin{align}
\limsup_{n\to\infty}\abx{\E[\varphi(W_n)]-\E\sqx{\varphi\pax{\frac{1}{c\Zinf^2}}}}\le 4\normx{\varphi}_\infty\Pr[\Zinf\le a],\n
\end{align}
which tends to $0$ as $a\downarrow 0$ since $\Zinf>0$ a.s.
This proves \eqref{gr_W_lip}, and hence \eqref{gr_W_conv}.

Next, we bound the upper tail of $W_n=n\,p_{n+1}\id[A_n]$.
Let $r>2$ be the constant in Theorem~\ref{thm_zero}(ii).
Then, for $M>0$,
\begin{align}
\E\sqx{W_n\id[W_n>M]}
&\le M^{1-r/2}\E\sqx{W_n^{r/2}}\qquad\pax{\mbox{by }W_n\le M^{1-r/2}W_n^{r/2}\mbox{ on }\{W_n>M\}}\n\\
&=M^{1-r/2}\E\sqx{(n\,p_{n+1})^{r/2}\id[A_n]}\n\\
&\le M^{1-r/2}\E\sqx{\pax{\pax{1+\frac{1}{n}}\frac{1}{cX_n^2}}^{r/2}\id[A_n]}\qquad\pax{\mbox{by \eqref{gr_p_upper}}}\n\\
&\le M^{1-r/2}\pax{\frac{2}{c}}^{r/2}\E\sqx{X_n^{-r}\id[A_n]}.\label{gr_W_tail}
\end{align}

We now evaluate the regret.
By \eqref{regret_p},
\begin{align}
\Regret{N+1}
&=\gap\pax{\E[p_1]+\sum_{n=1}^N\E[p_{n+1}]}\n\\
&=\gap\pax{\E[p_1]+\sum_{n=1}^N\E\sqx{p_{n+1}\id[A_n^c]}}
+\gap\log N\cdot\underbrace{\frac{1}{\log N}\sum_{n=1}^N\frac{1}{n}\E[W_n]}_{=:\alpha_N}\n\\
&\qquad\qquad\pax{\mbox{by }p_{n+1}=p_{n+1}\id[A_n^c]+W_n/n}\n\\
&\le\gap\pax{1+\sum_{n=1}^\infty\Pr\sqx{X_n<\frac{2}{\sqrt{cn}}}}+\gap\,\alpha_N\log N\qquad\pax{\mbox{by }p_n\le 1}\n\\
&=\gap\,\alpha_N\log N+O(1)\qquad\pax{\mbox{by Theorem~\ref{thm_zero}(i)}}.\label{gr_decomp}
\end{align}

We next evaluate $\alpha_N$. Fix $M>0$.
Since $\E[\min\{W_n,M\}]\to\E[\min\{1/(c\Zinf^2),M\}]$ by \eqref{gr_W_conv},
and since $\lim_{N\to\infty}\frac{1}{\log N}\sum_{n=1}^N\frac{a_n}{n}=\lim_{n\to\infty}a_n$ for every convergent sequence $(a_n)$,
we have
\begin{align}
\liminf_{N\to\infty}\alpha_N
&\ge\lim_{N\to\infty}\frac{1}{\log N}\sum_{n=1}^N\frac{1}{n}\E[\min\{W_n,M\}]\qquad\pax{\mbox{by }W_n\ge\min\{W_n,M\}}\n\\
&=\E\sqx{\min\brx{\frac{1}{c\Zinf^2},M}},\label{gr_liminf}
\end{align}
and
\begin{align}
\limsup_{N\to\infty}\alpha_N
&\le\lim_{N\to\infty}\frac{1}{\log N}\sum_{n=1}^N\frac{1}{n}\E[\min\{W_n,M\}]
+\limsup_{N\to\infty}\frac{1}{\log N}\sum_{n=1}^N\frac{1}{n}\E\sqx{W_n\id[W_n>M]}\n\\
&\qquad\qquad\pax{\mbox{by }W_n\le\min\{W_n,M\}+W_n\id[W_n>M]}\n\\
&\le\E\sqx{\min\brx{\frac{1}{c\Zinf^2},M}}+M^{1-r/2}\pax{\frac{2}{c}}^{r/2}\limsup_{N\to\infty}\frac{1}{\log N}\sum_{n=1}^N\frac{1}{n}\E\sqx{X_n^{-r}\id[A_n]}\n\\
&\qquad\qquad\pax{\mbox{by \eqref{gr_W_tail}}}.\label{gr_limsup}
\end{align}
The last $\limsup$ is finite by Theorem~\ref{thm_zero}(ii), and $M^{1-r/2}\to 0$ as $M\to\infty$ since $r>2$.
Therefore, letting $M\to\infty$, we obtain
\begin{align}
\lim_{N\to\infty}\alpha_N
&=\lim_{M\to\infty}\E\sqx{\min\brx{\frac{1}{c\Zinf^2},M}}\qquad\pax{\mbox{by \eqref{gr_liminf} and \eqref{gr_limsup}}}\n\\
&=\frac{1}{c}\E\sqx{\frac{1}{\Zinf^2}}\qquad\pax{\mbox{by the monotone convergence theorem}},\label{gr_alpha}
\end{align}
where $\E[\Zinf^{-2}]<\infty$ by Theorem~\ref{thm_limit}(ii).

Finally, since the first term on the second line of \eqref{gr_decomp} is nonnegative, we obtain
\begin{align}
\Regret{N+1}
&=\gap\,\alpha_N\log N+O(1)\qquad\pax{\mbox{by \eqref{gr_decomp}}}\n\\
&=\frac{\gap}{c}\E\sqx{\frac{1}{\Zinf^2}}\log N+\so(\log N)\qquad\pax{\mbox{by \eqref{gr_alpha}}},\n
\end{align}
which gives the first claim.
The inequality $(\gap/c)\E[\Zinf^{-2}]>1/(c\gap)$ follows from $\E[\Zinf^{-2}]>\gap^{-2}$ in Theorem~\ref{thm_limit}(ii).
\hfill\BlackBox

%% file: 9_multiarm.tex
\section{Conjecture for More Than Two Arms}\label{sec_multiarm}

In this section we describe a conjecture on the limit process for $K\ge 3$ arms, based on the same heuristics as in Section~\ref{sec_sde}.
The arguments in this section are heuristic and are not intended to be rigorous.

\paragraph{Setting.}
Consider $K$ arms with means $\mu_1<\mu_i$ for $i=2,\dots,K$, so that arm $1$ is the unique optimal arm,
and let $\Delta_i:=\mu_i-\mu_1>0$ and $F_i$ be the distribution of the loss of arm $i$ on $[0,1]$.
Tsallis-INF with the IW estimator chooses
\begin{align}
p_n=\argmin_{p\in\calP_K}\brx{\linner p,\hloss_{n-1}\rinner-\frac{4}{\eta_n}\sum_{i=1}^K\sqrt{p_i}},\qquad \eta_n=2\sqrt{\frac{c}{n}},\n
\end{align}
where $\calP_K$ is the probability simplex in $\bbR^K$.
We consider the $(K-1)$-dimensional process
\begin{align}
X_n=(X_{n,2},\dots,X_{n,K}),\qquad X_{n,i}:=\frac{\hloss_{n,i}-\hloss_{n,1}}{n}.\n
\end{align}

\paragraph{Arm-selection probabilities.}
As in Section~\ref{sec_reduction}, the optimality condition gives
\begin{align}
\frac{1}{\sqrt{p_{n,i}}}-\frac{1}{\sqrt{p_{n,1}}}=\frac{\sqrt{c}\,(n-1)}{\sqrt{n}}X_{n-1,i},\qquad i=2,\dots,K,\label{ma_opt}
\end{align}
which, together with $\sum_{i=1}^Kp_{n,i}=1$, determines $p_n$ as an implicit function of $X_{n-1}$.
For $K\ge 3$, this does not have a closed form.
However, when all $X_{n-1,i}$ are positive and of constant order, the right-hand side of \eqref{ma_opt} is of order $\sqrt{n}$,
so that $p_{n,1}=1-O(1/n)$ and
\begin{align}
p_{n,i}=\frac{1}{c\,nX_{n-1,i}^2}\,(1+\so(1)),\qquad i=2,\dots,K.\label{ma_pi}
\end{align}
That is, although $p_n$ is implicit, its leading term is explicit,
and $p_{n,i}$ depends only on the coordinate $X_{n-1,i}$ to the first order.

\paragraph{Dynamics.}
The process follows the recursion
$X_{n,i}=(1-1/n)X_{n-1,i}+(\hl_{n,i}-\hl_{n,1})/n$, which has the following two cases.
\begin{itemize}
\item If the optimal arm is pulled ($I_n=1$), which occurs with probability $1-O(1/n)$,
each coordinate $i$ decreases by $(X_{n-1,i}+\ell_{n,1}/p_{n,1})/n\approx(X_{n-1,i}+\ell_{n,1})/n$,
where the noise $\ell_{n,1}$ is common to all coordinates.
\item If a suboptimal arm $i$ is pulled ($I_n=i$), which occurs with probability $p_{n,i}\approx 1/(c\,nX_{n-1,i}^2)$,
only the coordinate $i$ jumps upward by $\ell_{n,i}/(np_{n,i})\approx c\,\ell_{n,i}X_{n-1,i}^2$,
and the other coordinates decrease by $X_{n-1,j}/n$ only.
\end{itemize}
On the logarithmic time scale $t=\log n$, the common noise $\ell_{n,1}$ in the first case is expected to be averaged out by the law of large numbers,
as in the two-armed case.
Therefore, we can expect that all coordinates decrease deterministically at speed $X_i+\mu_1$,
and each coordinate $i$ jumps by $c\,\ell X_i^2$ with $\ell\sim F_i$ at rate $1/(cX_i^2)$, independently of the other coordinates.

\paragraph{Conjectured limit process.}
The above discussion suggests that, on the logarithmic time scale, $X_n$ is approximated by a process $Z=(Z_2,\dots,Z_K)$ on $(0,\infty)^{K-1}$
whose coordinates $Z_2,\dots,Z_K$ are independent,
where each $Z_i$ is the two-armed limit process in Section~\ref{sec_sde} for the pair of arms $1$ and $i$,
that is, the process in Section~\ref{sec_sde} with $F_2$ replaced by $F_i$.
In particular, the stationary distribution of $Z$ is the product $\pi_2\otimes\cdots\otimes\pi_K$,
where $\pi_i$ is the limit distribution in Theorem~\ref{thm_limit} for the losses $F_1$ and $F_i$.
We summarize the above discussion in the following conjecture.\footnote{%
An AI tool used by the authors produced a proof of this conjecture.
However, the proof is much longer than that for $K=2$,
and the authors have not been able to verify it within the scope of this paper;
the result is therefore stated as a conjecture.}
\begin{conjecture}\label{conj_multiarm}
For $K\ge 3$ arms with a unique optimal arm, $X_n$ converges in distribution to $\pi_2\otimes\cdots\otimes\pi_K$ as $n\to\infty$.
Consequently, with independent $Z_{\infty,i}\sim\pi_i$,
\begin{align}
\Regret{N}=\sum_{i=2}^K\frac{\Delta_i}{c}\,\E\sqx{\frac{1}{Z_{\infty,i}^2}}\log N+\so(\log N),\n
\end{align}
that is, the leading constant of the regret is the sum of those for the two-armed problems between the optimal arm and each suboptimal arm.
\end{conjecture}

%% file: 8_appendix.tex
\newpage
\appendix

\allowdisplaybreaks[3]

\input{8_1_tools_merged}

%% file: 8_1_tools_merged.tex
\section{Preliminaries on Probability and Stochastic Processes}\label{append_markov}
In this appendix we summarize the notions and results on probability and stochastic processes used in this paper,
for readers who are not familiar with stochastic processes,
together with some elementary inequalities.
Throughout, $\calX$ denotes a locally compact and separable metric space with the Borel $\sigma$-field $\calB(\calX)$.
In this paper, $\calX$ is $(0,\infty)$ for the limit process $Z$ and $\bbR$ for the process $X_n$.

\subsection{Distances and Convergence of Probability Distributions}

In this subsection we review basic notions on probability distributions,
namely the total variation distance, convergence in distribution, tightness and coupling
\citep[see, e.g.,][]{billingsley1999convergence,durrett2019probability}.

\begin{definition}[Total variation distance]\label{t7_def_tv}
For probability measures $\mu$ and $\nu$ on $\calX$, the total variation distance is
\begin{align}
\normx{\mu-\nu}_{\mathrm{TV}}:=\sup_{A\in\calB(\calX)}\abx{\mu(A)-\nu(A)}.\n
\end{align}
\end{definition}
Besides convergence in the total variation distance,
convergence in distribution is also commonly used as a weaker notion of convergence.

\begin{definition}[Convergence in distribution and tightness]\label{t7_def_conv}
A sequence of random variables $(Y_n)_{n\in\bbN}$ on $\calX$ converges in distribution to a probability measure $\mu$ on $\calX$,
written $Y_n\dto\mu$, if $\E[g(Y_n)]\to\int g\,\rd\mu$ for every bounded continuous function $g:\calX\to\bbR$.
The sequence is tight if, for every $\epsilon>0$, there exists a compact set $K\subset\calX$
such that $\Pr[Y_n\in K]\ge 1-\epsilon$ for all $n$.
\end{definition}
Note that tightness depends on the space $\calX$:
for $\calX=(0,\infty)$, the compact sets are the closed intervals $[a,b]$ with $0<a<b<\infty$,
and the tightness requires that the probability mass escapes neither to $\infty$ nor to $0$.

\begin{proposition}[Portmanteau theorem]\label{t7_prop_portmanteau}
For random variables $(Y_n)$ and a probability measure $\mu$ on $\calX$, the following are equivalent.
\begin{enumerate}
\item[(a)] $Y_n\dto\mu$.
\item[(b)] $\E[g(Y_n)]\to\int g\,\rd\mu$ for every bounded Lipschitz function $g$.
\item[(c)] $\limsup_n\Pr[Y_n\in F]\le\mu(F)$ for every closed set $F$.
\end{enumerate}
In particular, two probability measures $\mu$ and $\nu$ coincide if $\int g\,\rd\mu=\int g\,\rd\nu$ for every bounded Lipschitz function $g$.
\end{proposition}

\begin{definition}[Coupling]\label{t7_def_coupling}
A coupling of two probability measures $\mu$ and $\nu$ is a pair of random variables $(Y,Y')$ on a common probability space
such that $Y$ follows $\mu$ and $Y'$ follows $\nu$.
\end{definition}

\subsection{Martingales}

In this subsection we review martingales and two basic results on them
\citep[see, e.g.,][Chapter~4]{durrett2019probability}.

\begin{definition}[Martingale and supermartingale]\label{t7_def_martingale}
Let $(\calF_n)_{n\in\bbN}$ be a filtration.
A stopping time is a random variable $\tau$ with values in $\bbN\cup\{\infty\}$ such that $\{\tau\le n\}\in\calF_n$ for all $n$.
A sequence of integrable random variables $(M_n)_{n\in\bbN}$ adapted to $(\calF_n)$
is a martingale if $\E[M_n\,|\,\calF_{n-1}]=M_{n-1}$ for all $n\ge 1$,
and a supermartingale if $\E[M_n\,|\,\calF_{n-1}]\le M_{n-1}$ for all $n\ge 1$.
\end{definition}

\begin{proposition}[Optional stopping theorem]\label{t7_prop_optional}
If $(M_n)$ is a supermartingale and $\tau$ is a stopping time bounded by a constant, then $\E[M_\tau]\le\E[M_0]$.
In addition, the stopped sequence $(M_{n\wedge\tau})_n$ is a supermartingale for any stopping time $\tau$.
\end{proposition}

\begin{proposition}[Doob's maximal inequality]\label{t7_prop_doob}
If $(M_n)$ is a martingale with $\E[M_m^2]<\infty$, then we have $\E[\max_{n\le m}M_n^2]\le 4\E[M_m^2]$.
If, in addition, $M_0=0$ and $|M_n-M_{n-1}|\le B$ for all $n$, then we have $\E[\max_{n\le m}|M_n|]\le 2B\sqrt{m}$.
\end{proposition}
The second statement follows from the first one, since
\begin{align}
\E\sqx{\max_{n\le m}|M_n|}
&\le\sqrt{\E\sqx{\max_{n\le m}M_n^2}}\qquad\pax{\mbox{by the Cauchy--Schwarz inequality}}\n\\
&\le 2\sqrt{\E[M_m^2]}\qquad\pax{\mbox{by the first statement}}\n\\
&=2\sqrt{\sum_{n=1}^m\E[(M_n-M_{n-1})^2]}\n\\
&\qquad\qquad\pax{\mbox{by }M_0=0\mbox{ and the orthogonality of the increments}}\n\\
&\le 2B\sqrt{m}\qquad\pax{\mbox{by }|M_n-M_{n-1}|\le B}.\n
\end{align}

\subsection{Markov Chains and Markov Processes}

In this subsection we review Markov chains and Markov processes;
see, for example, \citet[Chapter~5]{durrett2019probability} for Markov chains.
Some of the definitions for continuous-time processes follow \citet{meyn1993stability} (hereafter \citetalias{meyn1993stability}),
since they appear in the requirements of Proposition~\ref{prop_fl}.
Such definitions are marked with the corresponding pages of \citetalias{meyn1993stability}.

\begin{definition}[Markov kernel]\label{t7_def_kernel}
A Markov kernel on $\calX$ is a map $P:\calX\times\calB(\calX)\to[0,1]$
such that $P(x,\cdot)$ is a probability measure for each $x\in\calX$
and $P(\cdot,A)$ is measurable for each $A\in\calB(\calX)$.
For a bounded measurable function $f$ and a probability measure $\mu$, we write
$Pf(x):=\int f(y)P(x,\rd y)$ and $\mu P(A):=\int P(x,A)\mu(\rd x)$.
The composition of Markov kernels $P$ and $P'$ is the Markov kernel $PP'(x,A):=\int P(x,\rd y)P'(y,A)$.
\end{definition}

\begin{definition}[Markov chain]\label{t7_def_chain}
A (time-inhomogeneous) Markov chain on $\calX$ with Markov kernels $(P_n)_{n\ge 1}$
is a sequence of random variables $(\Phi_n)_{n\in\bbN}$ on $\calX$ adapted to a filtration $(\calF_n)_{n\in\bbN}$ such that
$\Pr[\Phi_n\in A\,|\,\calF_{n-1}]=P_n(\Phi_{n-1},A)$ for all $n\ge 1$ and $A\in\calB(\calX)$.
It is time-homogeneous if $P_n$ does not depend on $n$.
For $m\le n$, let $P_{m,n}:=P_{m+1}P_{m+2}\cdots P_n$ (the identity if $m=n$).
For $x\in\calX$ and a bounded measurable function $f$, we write
$\E[f(\Phi_n)\,|\,\Phi_m=x]:=\int f(y)P_{m,n}(x,\rd y)$ for the expectation for the chain started from $\Phi_m=x$ at time $m$.
\end{definition}
The process $X_n$ of Tsallis-INF is a time-inhomogeneous Markov chain on $\bbR$ (Section~\ref{sec_reduction}).

\begin{proposition}[Markov property]\label{t7_prop_markov}
For a Markov chain $(\Phi_n)$ with Markov kernels $(P_n)$, $m\le n$ and a bounded measurable function $f$,
$\E[f(\Phi_n)\,|\,\calF_m]=g(\Phi_m)$ a.s., where $g(x):=\E[f(\Phi_n)\,|\,\Phi_m=x]$.
\end{proposition}

\begin{definition}[Markov process]\label{t7_def_process}
A time-homogeneous Markov process on $\calX$ with Markov kernels $(P^t)_{t\ge 0}$
is a continuous-time process $\Phi=(\Phi_t)_{t\ge 0}$ on $\calX$ adapted to a filtration $(\calF_t)_{t\ge 0}$ such that
$\Pr[\Phi_{r+t}\in A\,|\,\calF_r]=P^t(\Phi_r,A)$ for all $r,t\ge 0$ and $A\in\calB(\calX)$.
The Markov kernel $P^t$ is called the transition kernel of $\Phi$ for time $t$.
We write $\Pr_x$ and $\E_x$ for the probability and the expectation when $\Phi_0=x$.
\end{definition}
Some of the results used in this paper require the Markov process to be a \emph{right process},
which is a Markov process with right-continuous sample paths satisfying several technical conditions \citep{sharpe1988general}.
Still, we only use the fact that a piecewise-deterministic Markov process (Appendix~\ref{append_pdmp}) without explosion is a right process
(see Corollary~\ref{cor_wellposed}),
and as in \citetalias{meyn1993stability} (p.~520) we do not go into the details of the definition.

\begin{definition}[Stationary distribution]
A stationary distribution (or invariant distribution) of $\Phi$
is a probability measure $\pi$ on $\calX$ such that $\pi P^t=\pi$ for all $t\ge 0$.
\end{definition}

\begin{definition}[{Non-explosivity and stopped processes; \citetalias[pp.~520--521]{meyn1993stability}}]\label{def_nonexplosive}
Let $(O_m)_{m\in\bbN}$ be an increasing sequence of open sets with compact closures such that $\bigcup_mO_m=\calX$,
and let $T_m$ be the first exit time of the process $\Phi$ from $O_m$.
The process is non-explosive if $\lim_{m\to\infty}T_m=\infty$ a.s.\ for every initial state.
For each $m\in\bbN$, the stopped process $\Phi^m$ is defined by $\Phi^m_t:=\Phi_{t\wedge T_m}$, $t\ge 0$.
\end{definition}
For $\calX=(0,\infty)$ and $O_m=(1/m,m)$, non-explosivity means that the process reaches neither $0$ nor $\infty$ in finite time.

\begin{definition}[Generator]\label{def_gen}
The generator $\gen$ of $\Phi$ is the operator that maps $f$ to $\gen f$ given by
\begin{align}
\gen f(x):=\lim_{h\downarrow 0}\frac{\E_x[f(\Phi_h)]-f(x)}{h},\n
\end{align}
where the domain of $\gen$ is the set of functions $f$ for which the limit exists for every $x\in\calX$.
\end{definition}
The value $\gen f(x)$ is the expected rate of change of $f(\Phi_t)$ at the state $x$.
For unbounded functions such as $f(z)=z^{-q}$, the following weaker notion is more convenient.

\begin{definition}[{Extended generator; \citetalias[p.~521]{meyn1993stability}}]\label{def_extgen}
The extended generator $\gen$ of $\Phi$ is the operator that maps $f$ to $\gen f:=g$,
where the domain of $\gen$ is the set of measurable functions $f$ for which there exists a measurable function $g$ such that,
for all $x\in\calX$ and $t\ge 0$,
\begin{align}
\E_x[f(\Phi_t)]=f(x)+\E_x\sqx{\int_0^tg(\Phi_r)\rd r},\qquad
\int_0^t\E_x\sqx{|g(\Phi_r)|}\rd r<\infty.\n
\end{align}
The extended generator of the stopped process $\Phi^m$ in Definition~\ref{def_nonexplosive} is denoted by $\gen_m$.
\end{definition}
The first condition states that $f(\Phi_t)-f(\Phi_0)-\int_0^t\gen f(\Phi_r)\rd r$ is a martingale.
Restricting to the stopped processes $\Phi^m$ avoids the integrability issues of unbounded functions:
since $\Phi^m$ stays in a compact set before stopping, $\gen_mf=\gen f$ holds on $O_m$ for smooth $f$ in typical cases.

\subsection{Norms and Conditions for the Convergence of Markov Processes}

In this subsection we introduce the notions used to prove the convergence of a Markov process
to its stationary distribution in \citetalias{meyn1993stability}.
To measure the convergence of a Markov process to its stationary distribution,
including the convergence of the expectations of unbounded functions,
the following weighted version of the total variation distance is used.

\begin{definition}[$f$-norm]
For a measurable function $f\ge 1$ and a signed measure $\mu$ on $\calX$,
\begin{align}
\normx{\mu}_f:=\sup_{g:\,|g|\le f}\abx{\int g\,\rd\mu}.\n
\end{align}
\end{definition}
As noted by \citet[p.~559]{meyn1992stability}, the total variation distance corresponds to the special case $f\equiv 1$
(to be more specific, $\normx{\mu-\nu}_{\mathrm{TV}}=\frac{1}{2}\normx{\mu-\nu}_1$
when Definition~\ref{t7_def_tv} is adopted for the total variation distance).

\begin{proposition}\label{prop_tv}\label{t7_prop_tv}
Let $\mu$ and $\nu$ be probability measures on $\calX$, and let $f\ge 1$ be a measurable function. Then
\begin{enumerate}
\item[(i)] $\normx{\mu-\nu}_{\mathrm{TV}}\le\frac{1}{2}\normx{\mu-\nu}_f$, and
\item[(ii)] $\abx{\int g\,\rd\mu-\int g\,\rd\nu}\le\normx{\mu-\nu}_f$ for every measurable function $g$ with $|g|\le f$.
\end{enumerate}
\end{proposition}
\begin{proof}
(i) follows from $\normx{\mu-\nu}_{\mathrm{TV}}=\frac{1}{2}\normx{\mu-\nu}_1$, since $|g|\le 1$ implies $|g|\le f$.
(ii) is immediate from the definition of $\normx{\cdot}_f$.
\end{proof}
Part (ii) is used to show the convergence of the expectations of unbounded functions such as $g(z)=z$.

\begin{definition}[{Sampled kernel and petite set; \citetalias[p.~528]{meyn1993stability}}]
For a probability measure $\alpha$ on $[0,\infty)$, the sampled kernel is $K_\alpha(x,A):=\int_0^\infty P^t(x,A)\alpha(\rd t)$.
A petite set is a non-empty set $C\in\calB(\calX)$ for which there exist a probability measure $\alpha$ on $[0,\infty)$
and a non-zero measure $\varphi$ on $\calX$ such that
\begin{align}
K_\alpha(x,A)\ge\varphi(A),\qquad \forall x\in C,\ A\in\calB(\calX).\n
\end{align}
\end{definition}
Intuitively, $C$ is petite if, observed at a random time following $\alpha$,
the processes started from different points of $C$ share a common component $\varphi$.
This allows us to couple two copies of the process started in $C$ with positive probability,
which is the key to the convergence to the stationary distribution.
A particularly simple sufficient condition is the minorization at a fixed time:
if $P^{t_0}(x,\cdot)\ge\varphi(\cdot)$ for all $x\in C$ for some $t_0>0$, then $C$ is petite with $\alpha=\delta_{t_0}$.

\begin{definition}[Skeleton chain]
For $\delta>0$, the $\delta$-skeleton chain of $\Phi$ is the time-homogeneous Markov chain $(\Phi_{m\delta})_{m\in\bbN}$ with Markov kernel $P^\delta$.
A petite set for the $\delta$-skeleton chain is a petite set for which $\alpha$ in the above definition
can be taken as a probability measure with support in $\{m\delta: m\in\bbN\}$.
\end{definition}
Condition (a) of Proposition~\ref{prop_fl} requires that all compact sets are petite for some skeleton chain.
In particular, if every compact set $C$ satisfies the minorization $P^{t_0}(x,\cdot)\ge\varphi_C(\cdot)$, $x\in C$,
at a time $t_0=m_C\delta$ on a common grid $\{m\delta\}$, then the condition holds.

\subsection{Poisson Random Measures and Piecewise-Deterministic Markov Processes}\label{append_pdmp}

In this subsection we review Poisson random measures and piecewise-deterministic Markov processes
(see, e.g., \citealp[Section~I.8]{ikeda1981stochastic} and \citealp[Section~3]{davis1984piecewise}).

\begin{definition}[Poisson random measure]\label{def_prm}\label{t7_def_prm}
Let $E$ be a measurable space and $\lambda$ a $\sigma$-finite measure on $E$.\footnote{Here $\lambda(A)$ denotes the measure of a set $A\subset E$ for a general measure $\lambda$.
In the definition of piecewise-deterministic Markov processes below and in Section~\ref{sec_limit},
$\lambda(x)$ instead denotes the jump rate at a state $x$:
a jump occurs in a short time interval $\rd r$ with probability $\lambda(\Phi_{r-})\,\rd r$,
that is, $\lambda(x)$ is the density of the intensity of jumps with respect to time.}
A Poisson random measure on $E$ with intensity measure $\lambda$ is a random measure $\calM$ on $E$ such that
(i) $\calM(A)$ follows the Poisson distribution with mean $\lambda(A)$ for every $A$ with $\lambda(A)<\infty$, and
(ii) $\calM(A_1),\dots,\calM(A_k)$ are independent for disjoint sets $A_1,\dots,A_k$.
\end{definition}
A Poisson random measure can be regarded as a random countable set of points in $E$,
and $\calM(A)$ is the number of points in $A$.
In \eqref{sde_prm}, $E=[0,\infty)\times[0,\infty)\times[0,1]$ with intensity measure $\rd t\,\rd v\,F_2(\rd\ell)$,
and each point $(t_i,v_i,\ell_i)$ is a candidate of a jump at time $t_i$ with loss $\ell_i$
(with a slight abuse of notation, the subscript $i$ here is the index of the point, not of the arm).
The candidate is accepted if $v_i\le 1/(cZ_{t_i-}^2)$.
Since the points in a time interval $[t,t+h]$ with $v\le 1/(cz^2)$ have the expected number $h/(cz^2)$,
this thinning realizes jumps at the state-dependent rate $1/(cZ_t^2)$,
and the losses $\ell_i$ are independent and follow $F_2$.

\begin{definition}[Piecewise-deterministic Markov process]\label{def_pdmp}\label{t7_def_pdmp}
A piecewise-deterministic Markov process (PDMP) on $\calX\subset\bbR$ is a Markov process specified by
a vector field $\beta:\calX\to\bbR$, a jump rate $\lambda:\calX\to[0,\infty)$ and a jump kernel $Q$ on $\calX$,
which is constructed as follows.
Starting from $\Phi_0=x$, the process follows the flow, $\Phi_t=\gamma_t(x)$, until the first jump time $\tau_1$,
where $\gamma_r(x)$ is the solution at time $r$ of the ordinary differential equation $\rd y/\rd r=\beta(y)$ with $y(0)=x$.
The distribution of $\tau_1$ is given by $\Pr[\tau_1>t]=\exp(-\int_0^t\lambda(\gamma_r(x))\rd r)$.
At time $\tau_1$, the process jumps to a state drawn from $Q(\gamma_{\tau_1}(x),\cdot)$,
and then restarts from this state in the same way, independently of the past.
\end{definition}

For example, the limit process $Z$ in Section~\ref{sec_sde} is a PDMP on $(0,\infty)$
with $\beta(z)=-(z+\mu_1)$, $\lambda(z)=1/(cz^2)$,
and $Q(z,\cdot)$ being the distribution of $z+c\,\ell z^2$ for $\ell\sim F_2$.

\subsection{Elementary Inequalities}\label{append_elementary}

\begin{proposition}[Elementary inequalities]\label{t9_prop_elementary}
\begin{enumerate}
\item[(i)] For $c\ge 0$ and $z\ge -c$, $\e^{-z}\le 1-z+\frac{z^2}{2}\e^{c}$.
\item[(ii)] For $q>0$, $\gap>0$, $C>0$ and $z>0$, $Cz^{-q}\le\frac{q\gap}{2}z^{-q-1}+C\pax{\frac{2C}{q\gap}}^q$.
\item[(iii)] For $a,c>0$ and $b\ge 0$, let
\begin{align}
\varepsilon_{a,b,c}:=\min\brx{\frac{1}{2},\ \frac{c}{2a},\ \frac{\log(1+1/(2b))}{2\log(bc/a)}},\n
\end{align}
where the last term is interpreted as $+\infty$ if $bc\le a$.
Then, for $\varepsilon=\varepsilon_{a,b,c}$,
\begin{align}
1+a\varepsilon x-b\pax{(1+cx)^\varepsilon-1}\ge 0
\qquad\forall x\ge 0.\n
\end{align}
\end{enumerate}
\end{proposition}
\begin{proof}
(i) By Taylor's theorem, $\e^{-z}=1-z+\frac{z^2}{2}\e^{-\zeta}$ for some $\zeta$ between $0$ and $z$, and $\e^{-\zeta}\le\e^{c}$.
(ii) If $z\le q\gap/(2C)$, then $Cz^{-q}=Cz\cdot z^{-q-1}\le\frac{q\gap}{2}z^{-q-1}$.
Otherwise $z^{-q}<(2C/(q\gap))^q$.

(iii) Let $d:=\max\{bc/a,1\}$.
By the weighted AM--GM inequality $y^\varepsilon z^{1-\varepsilon}\le\varepsilon y+(1-\varepsilon)z$
with $y=(1+cx)/d$ and $z=d^{\varepsilon/(1-\varepsilon)}$, we have
\begin{align}
(1+cx)^\varepsilon\le\frac{\varepsilon(1+cx)}{d}+(1-\varepsilon)d^{\varepsilon/(1-\varepsilon)}.\label{t9_elem_amgm}
\end{align}
If $d>1$, then $d=bc/a$, and $\varepsilon\le\log(1+1/(2b))/(2\log d)$ by the definition of $\varepsilon_{a,b,c}$, which gives
\begin{align}
d^{2\varepsilon}&=\e^{2\varepsilon\log d}\n\\
&\le\e^{\log(1+1/(2b))}\n\\
&=1+\frac{1}{2b}.\label{t9_elem_d}
\end{align}
This also holds trivially if $d=1$.
Therefore, for $d=\max\{bc/a,1\}\ge 1$,
\begin{align}
b\pax{(1+cx)^\varepsilon-1}
&\le b\pax{\frac{\varepsilon(1+cx)}{d}+(1-\varepsilon)d^{\varepsilon/(1-\varepsilon)}-1}
\qquad\pax{\mbox{by \eqref{t9_elem_amgm}}}\n\\
&\le\frac{a\varepsilon(1+cx)}{c}+b\pax{d^{2\varepsilon}-1}
\qquad\pax{\mbox{by }\frac{b}{d}\le\frac{a}{c},\ \varepsilon\le\frac{1}{2}}\n\\
&\le\frac{1}{2}+a\varepsilon x+\frac{1}{2}
\qquad\pax{\mbox{by }\varepsilon\le\frac{c}{2a}\mbox{ and \eqref{t9_elem_d}}}\n\\
&=1+a\varepsilon x.\n
\end{align}
\end{proof}

\begin{proposition}[Discrete Gronwall inequality]\label{t7_prop_gronwall}
Let $\alpha,\beta\ge 0$, and let $(D_k)_{k=m}^n$ be non-negative numbers with $D_m\le\alpha$ and
$D_k\le\alpha+\beta\sum_{j=m+1}^kD_{j-1}$ for $m<k\le n$.
Then $D_n\le\alpha(1+\beta)^{n-m}$.
\end{proposition}
This follows by induction, since the right-hand side of the recursion with equality is $\alpha(1+\beta)^{k-m}$.